\documentclass[preprint,10pt,authoryear]{elsarticle}

\usepackage[a4paper,textwidth=468.33pt,textheight=637.34pt,centering]{geometry}
\usepackage{amssymb}
\usepackage{amsmath}
\usepackage[T1]{fontenc}
\usepackage{stix}

\usepackage[hidelinks]{hyperref}
\usepackage{orcidlink}
\usepackage{subcaption}
\usepackage{tablefootnote}
\usepackage{booktabs}
\usepackage{makecell}
\usepackage{diagbox}
\usepackage{pdflscape}
\usepackage{xcolor}
\usepackage{placeins}

\definecolor{gBlue}{HTML}{0171BA}
\definecolor{gGreen}{HTML}{78B01C}
\definecolor{gYellow}{HTML}{F6AE2D}
\definecolor{gRed}{HTML}{F23535}
\definecolor{gPurple}{HTML}{A66497}
\definecolor{gGrey}{HTML}{769393}
\definecolor{gDarkGrey}{HTML}{2A2B2E}
\usepackage{tikz}
\usetikzlibrary{arrows.meta}
\tikzset{
  archblock/.style={draw=gDarkGrey, thick, rounded corners=2pt, minimum width=1.95cm,
                    minimum height=0.62cm, font=\scriptsize, align=center, inner sep=2pt},
  visblock/.style={archblock, fill=gBlue!30},
  thblock/.style={archblock, fill=gRed!25},
  fusblock/.style={archblock, fill=gGreen!35},
  inblock/.style={archblock, fill=gGrey!30, minimum width=0.92cm},
  auxblock/.style={archblock, fill=gGrey!30},
  ctrlblock/.style={archblock, fill=gYellow!45},
  storeblock/.style={archblock, dashed, fill=white},
  gateblock/.style={draw=gDarkGrey, thick, circle, fill=gYellow!45, inner sep=0.6pt,
                    font=\scriptsize, minimum size=0.42cm},
  archflow/.style={-{Stealth[length=2mm]}, thick, draw=gDarkGrey},
  ctrlflow/.style={archflow, dashed},
  archlbl/.style={font=\scriptsize, text=gDarkGrey, inner sep=1.5pt}
}

\begin{document}

\begin{frontmatter}

\title{Training Variability as a Threat to Conclusion Validity:
A Variance-Aware Evaluation Methodology Illustrated on the CPC18 Choice Prediction Benchmark}

\author[umh]{Enrique Heredia-Aguado\corref{cor1}\orcidlink{0009-0001-7717-1428}}
\ead{e.heredia@umh.es}
\cortext[cor1]{Corresponding author.}
\author[uned]{Alejandro Rujano\orcidlink{0009-0000-7581-2378}}
\author[umh]{David Valiente\orcidlink{0000-0002-2245-0542}}
\author[umh]{Arturo Gil\orcidlink{0000-0001-7811-8955}}
\author[umh]{Luis Payá\orcidlink{0000-0002-3045-4316}}

\affiliation[umh]{organization={Instituto de Investigación en Ingeniería de Elche (I3E), Universidad Miguel Hernández},
            addressline={Avda. de la Universidad s/n},
            city={Elche},
            postcode={03202},
            state={Alicante},
            country={Spain}}

\affiliation[uned]{organization={Universidad Nacional de Educación a Distancia (UNED)},
            addressline={Bravo Murillo, 38},
            city={Madrid},
            postcode={28015},
            state={Madrid},
            country={Spain}}

\begin{abstract}
Training variability threatens the validity of single-run evaluation, model comparison and ablation conclusions. This study applies a variance-aware evaluation protocol, validated in previous work on computer-vision benchmarks, to the Choice Prediction Competition 2018. Six model families, including four neural networks, are evaluated with $N = 800$ shared-seed trials each, and a factorial design separates initialization, data-order and interaction variance. As in the previous study, a single-run six-model leaderboard is misranked $83\%$ of the time, mostly within two nearly tied pairs, and a one-pass greedy search on the ablation grids reaches the best cell in $16$ to $43\%$ of searches. Beyond the previous study, data order carries $4$ to $45\%$ of the seed variance, depending on the model, and the sampling of the test problems contributes more uncertainty than the seed in all six models. A poor initialization can create heavy tails and hardware sensitivity with an almost unchanged median, and the proposed checks flag them. The threshold reached by the best $10\%$ of trials (the 10th percentile of the error, $P_{10}$, or the 90th for a higher-is-better metric) describes a realistic best result, accounts for the dispersion, unlike the mean, depends less than the best run on the number of trials, and generally moves across machines less than its sampling noise. It can be estimated from few trials, choosing the distribution family by where the metric lies within its bounds. Models are better ranked, ablations decided and replications compared on the distribution of results than on a single run.
{}
\end{abstract}


\end{frontmatter}

\section{Introduction}
\label{sec:introduction}
The evaluation of a neural network can be understood as a measurement process. A single training run can be conceived as a single value of a wide array of possibilities, an observation sampled from a distribution shaped by random initialization, stochastic optimization, data shuffling, and other software or hardware factors. Reporting that single value as the network's performance hides the uncertainty of the measurement~\citep{baguley2012serious, willink2013measurement, possolo2013five, krzywinski2013points, shadish2002experimental, heredia2026variance} and, as a consequence, can bias model comparisons, distort ablation conclusions, and complicate replication. Run-to-run variability and its consequences for reporting have been documented in natural language processing~\citep{reimers2017reporting, dodge2019show}, reinforcement learning~\citep{henderson2018deep, agarwal2021deep}, computer vision~\citep{picard2021torch} and across benchmarks~\citep{bouthillier2021accounting}, and part of it originates in the training tooling and hardware~\citep{zhuang2022randomness} or in the instability of the optimization itself~\citep{summers2021nondeterminism}.

A previous study addresses this problem on image-classification and object-detection benchmarks. As \citet{heredia2026variance} show, changes in the random seed alone cause a non-negligible variance in the evaluation metrics, which can impact the conclusions extracted from different studies. In that manuscript, some guidelines are proposed based on the argument that variance description should not be optional. It is the difference between reporting a property of the model and reporting a property of one specific run of the training pipeline. This allows not only a better comparison and replicability of the results between different studies, but also a fairer comparison between research groups, based not only on the obtained results but also on a common-ground statistic such as the 90th percentile ($P_{90}$). This way, even with smaller sample sizes, the results are still comparable.

In that study, training a small convolutional network on MNIST~\citep{lecun1998mnist} takes several minutes, which makes hundreds of repetitions per condition affordable and allows the variance phenomena to be shown at scale. In contrast, the use case based on multispectral image fusion with YOLOv8 takes hours, making it unfeasible to achieve such large sample sizes. Even so, the previous study shows that the same methodological approach can be applied and that the validity of the conclusions extracted can benefit from it. In the terms of experimental methodology, what the approach mainly strengthens is conclusion validity, that is, whether an observed difference between two models can be told apart from the variation of the training itself. It is one of the four types of validity of that framework, together with internal, construct and external validity~\citep[pp.~129--130]{wohlin2024experimentation}. The methodological gaps that manuscript addresses (single-run reporting, ablation conclusions sensitive to interactions, and model comparisons over overlapping distributions) are not unique to computer vision. Behavioral and social-science research increasingly uses neural networks and other machine-learning models to describe human decision-making, generalization and judgment~\citep{bourgin2019cognitive, peterson2021science, plonsky2024beastgb, thomas2024datasetbias}. This area overlaps with experimental psychology, where effect-size statistics and pre-registration are common. The leaderboard of the Choice Prediction Competition 2018 (CPC18)~\citep{plonsky2018cpc18, plonsky2024beastgb}, like most computer-vision benchmarks, summarizes each model with a single value, and we are not aware of a published run-to-run distribution for its entries (Section~\ref{subsec:replication_comparison}).

This manuscript applies the variance-aware evaluation methodology of \citet{heredia2026variance} to CPC18, a benchmark for predicting human risky choice, to test whether its conclusions and approach generalize to a different domain, in which different disciplines meet. Within behavioral machine learning, CPC18 satisfies the structural requirements that the analysis assumes. It has a fixed public train/test split (210/60 binary-choice problems). The metric is a continuous mean squared error on aggregated B-rate, where a lower value indicates a better model. The competition has a public ranking of its entries, and the literature around it covers models from several distinct families: random forests with psychological-insight features~\citep{plonsky2017psychforest}, gradient-boosted trees with BEAST-derived features~\citep{plonsky2024beastgb}, dense and sparse multilayer perceptrons with and without cognitive priors~\citep{bourgin2019cognitive}, and decision-noise neural networks~\citep{thomas2024datasetbias}. These properties make it ideal for this kind of analysis and let us focus on the methodological approach taking advantage of the numerous contributions already made to this field.

In the cited manuscript, the seed was treated as a single source of randomness, which sets the initialization and the data order in its main runs and only the initialization in its ablation runs. As a continuation of the previous work, this manuscript separates those two sources, initialization and data shuffling, allowing us to study both the effect of each source on the variance and their interaction. A factorial grid of $N_{\text{init}} \times N_{\text{order}}$ (number of initialization seeds $\times$ number of data-order seeds) trials is run. As Section~\ref{subsec:variance_decomposition} shows, the split of the variance between the two sources is model-dependent.

\begin{figure}[tb]
\centering
\begin{subfigure}{0.49\textwidth}
  \centering
  \includegraphics[width=1\textwidth]{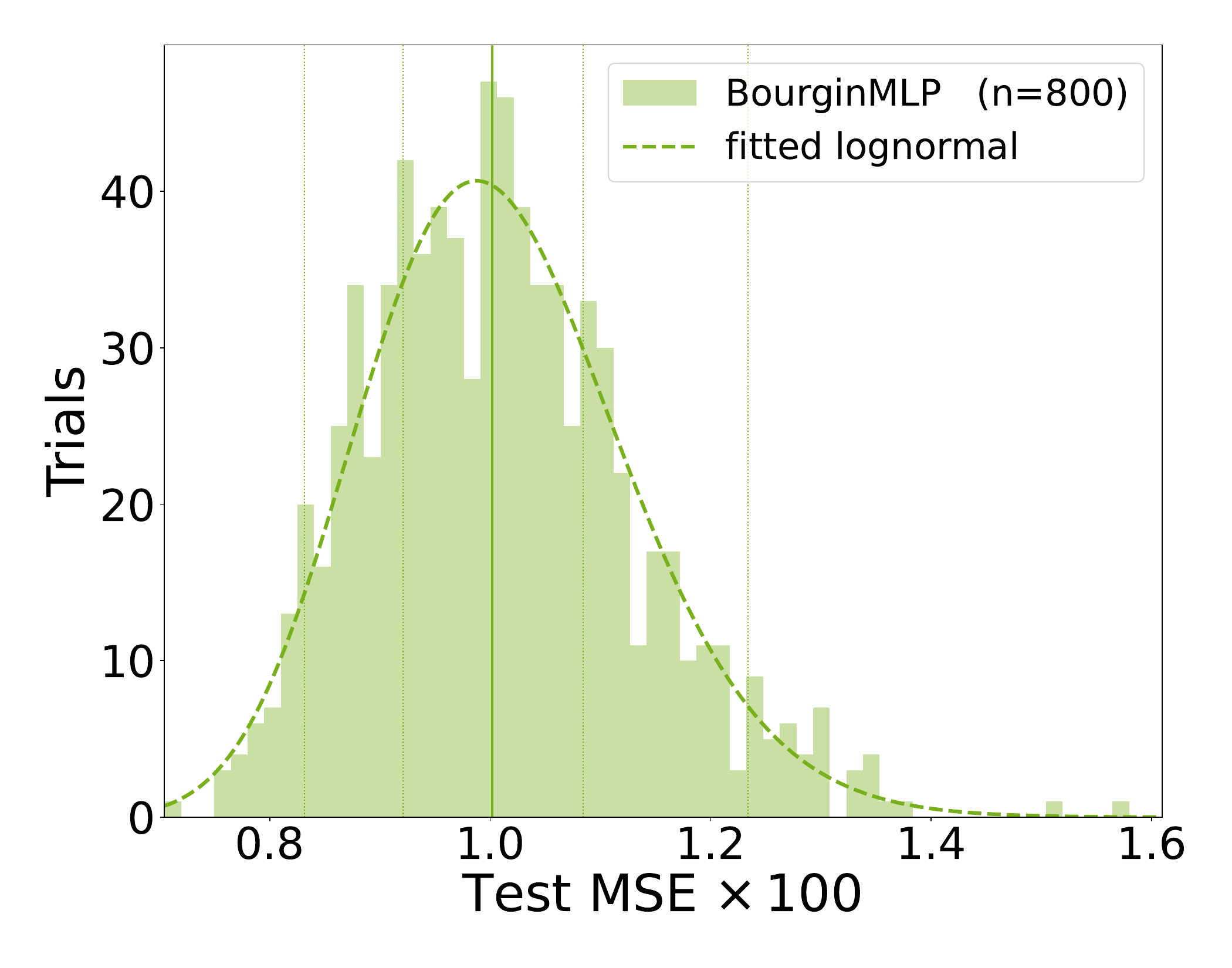}
  \subcaption{}
  \label{fig:introduction:bourginmlp-variance-mse}
\end{subfigure}
\begin{subfigure}{0.49\textwidth}
  \centering
  \includegraphics[width=1\textwidth]{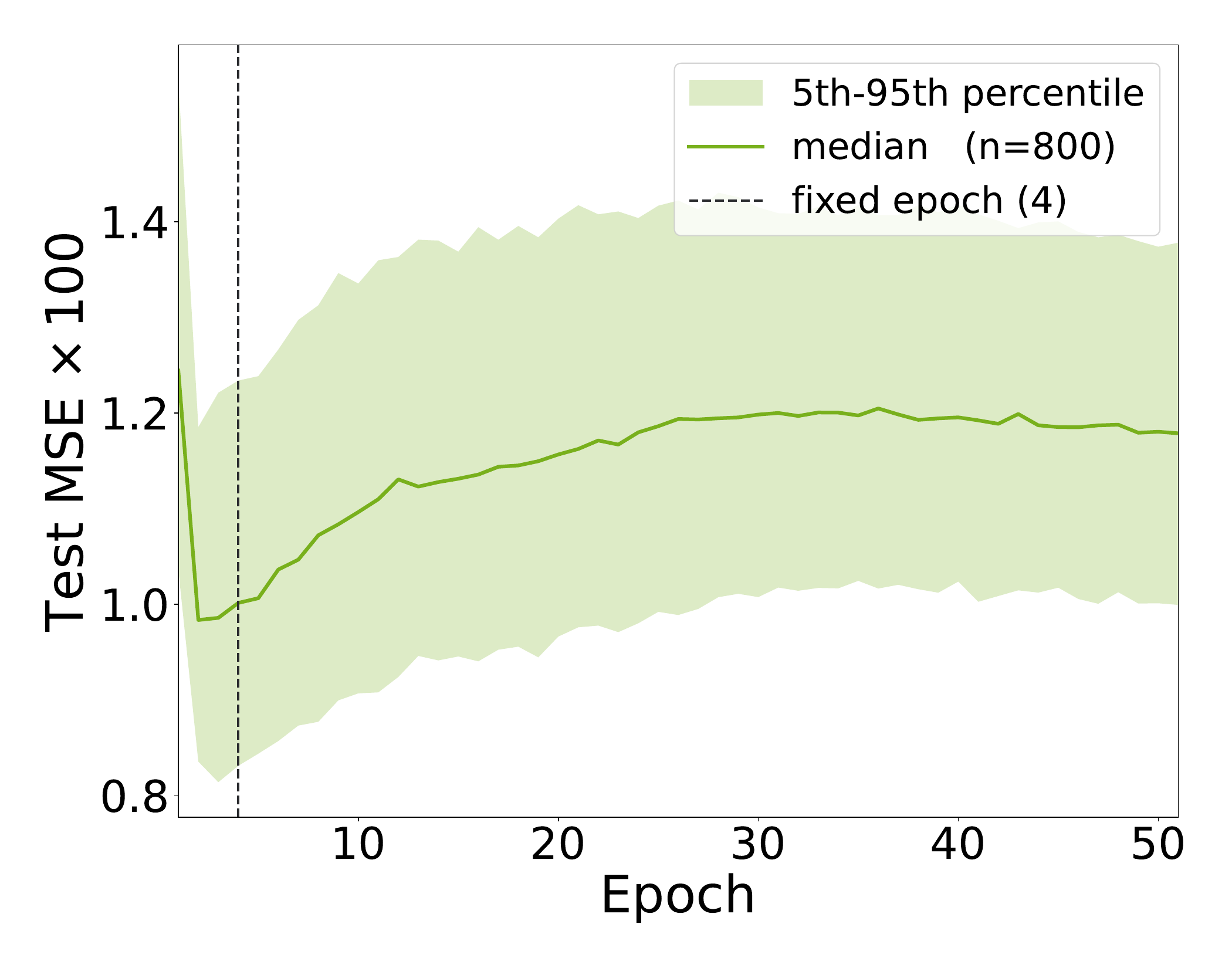}
  \subcaption{}
  \label{fig:introduction:bourginmlp-variance-traintime}
\end{subfigure}
\caption{Distribution of training results for the dense BourginMLP architecture~\citep{bourgin2019cognitive} on the CPC18 dataset~\citep{plonsky2018cpc18} with BEAST-derived features~\citep{erev2017anomalies, plonsky2024beastgb}. The results correspond to $N = 800$ independent training trials that differ only in the training seed, which jointly drives the weight initialization and the data order (Section~\ref{subsec:variance_decomposition}).
\textbf{(a)} Histogram of MSE\,$\times\,100$ on the canonical 60-problem test split, read at the fixed epoch of this model, with the fitted lognormal (dashed curve); the solid vertical line marks the median and the dotted lines mark the 5th, 25th, 75th and 95th percentiles of the trials.
\textbf{(b)} Test MSE\,$\times\,100$ per training epoch across the same trials: median (solid curve) and band between the 5th and 95th percentiles. The vertical line marks the fixed epoch read for this model, chosen by cross-validation on the training problems (Section~\ref{methodology:data_generation}). From the second epoch on, the band is $0.35$ to $0.45$ units wide, so the spread between seeds does not depend on the epoch read. The median is lowest after two epochs and rises as training continues, which is why the number of epochs is fixed in advance and not left to the stopping rule.}
\label{fig:introduction:bourginmlp-variance}
\end{figure}

\label{subsec:introduction:cpc18_variance}
As in \citet{heredia2026variance}, the variance phenomenon can also be observed in the CPC18 setting as shown in Figure~\ref{fig:introduction:bourginmlp-variance}. The architecture, the hyperparameters and the canonical 210/60 train/test split are kept fixed. Only the training seed varies across trials. The test MSE\,$\times\,100$ spreads over an amplitude of about $0.86$ units (from $0.719$ to $1.578$), and the spread between seeds is of similar size at each epoch of training. The CPC18 competition was won by a model with a reported MSE\,$\times\,100 = 0.57$~\citep{plonsky2024beastgb}. The best published post-competition result we are aware of lowers it to $0.48$, an improvement of about one tenth of an MSE\,$\times\,100$ unit~\citep{bourgin2019cognitive}. This means that, for a single architecture, the middle half of the trials already spans $0.16$, nearly twice the published post-competition improvement, and the full range of the $800$ trials is far wider. With an initialization less suited to these models, the same seeds also produce a long upper tail that reaches $6.0$ (Section~\ref{subsec:fragile_configuration}). Point-estimate reporting seems to be riskier here than in the image classification case, where single-run variance is on the order of one accuracy point and the leaderboard spans several. In CPC18 the within-model spread and the leaderboard span are of the same order.

\begin{figure}[tb]
\centering
\begin{subfigure}{0.8\textwidth}
  \centering
  \includegraphics[width=1\textwidth]{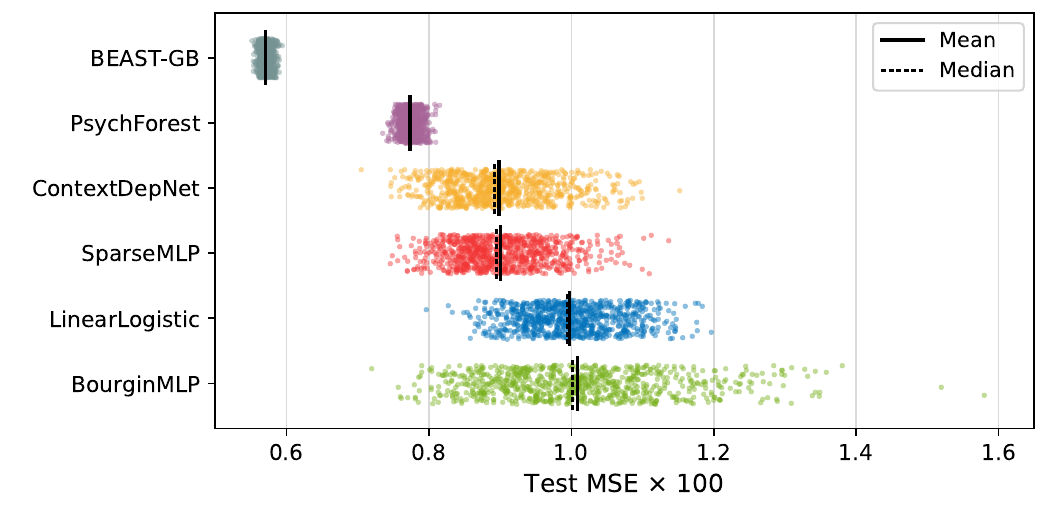}
  \subcaption{}
  \label{fig:introduction:six_model_overlap}
\end{subfigure}

\begin{subfigure}{0.8\textwidth}
  \centering
  \includegraphics[width=1\textwidth]{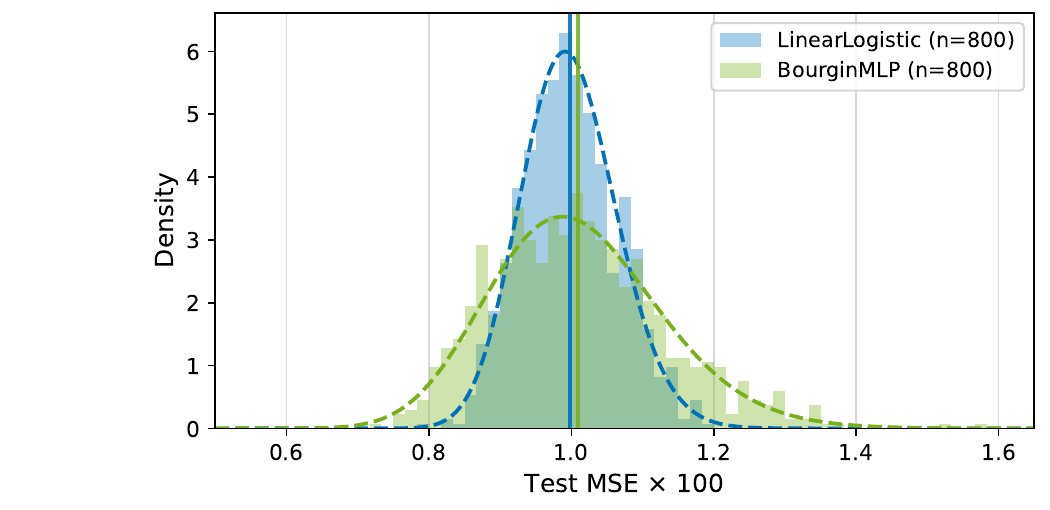}
  \subcaption{}
  \label{fig:introduction:two_model_overlap}
\end{subfigure}
\caption{Overlap of MSE\,$\times\,100$ distributions across CPC18 models trained with BEAST-derived features.
\textbf{(a)} Full six-model pool considered in this study (LinearLogistic, BourginMLP, ContextDepNet, SparseMLP, PsychForest, BEAST-GB). One dot per trial and one row per model, sorted by mean. The vertical position of a dot within its row only separates the dots. Solid lines mark the means and dashed lines the medians. BEAST-GB~\citep{plonsky2024beastgb}, the competition winner, sits clearly apart at the low-MSE end, whereas the remaining five distributions overlap to varying degrees.
\textbf{(b)} LinearLogistic and BourginMLP, two models with nearly the same mean and a different spread, whose distributions overlap and whose best runs differ. Dashed curves are per-model lognormal fits; solid vertical lines mark the means.}
\label{fig:introduction:model_overlap}
\end{figure}

The same problem can be observed at the model-comparison level as shown in Figure~\ref{fig:introduction:model_overlap}. Because these distributions overlap, a single-run report can rank a weaker model above a stronger one with non-negligible probability. Several published studies around CPC18 already handle randomness in some form, from multiple networks per set of parameters~\citep{thomas2024datasetbias} to bootstrap sampling of problems~\citep{bourgin2019cognitive, plonsky2024beastgb}, as discussed in Section~\ref{sec:discussion}.

This manuscript makes three contributions. First, the variance-aware approach of \citet{heredia2026variance} is applied to a behavioral-prediction benchmark, with its target adapted to a zero-bounded error and accompanied by a check of the fitted distribution, and it reveals the same problems in single-run reporting, model comparison and ablation as in the computer-vision setting. Second, a factorial variance decomposition is added to the study, which makes explicit a confound that is otherwise hidden in standard training pipelines. Third, the experiments are run in a stable training configuration and repeated in a fragile one, which differs in the initialization and in the epoch at which the test error is read. The comparison shows that the variance-aware checks detect a problem in the training pipeline that the median of the trials does not reveal. In addition, the training-seed variance is compared with the variance due to the choice of the test problems and, as a complementary check, the study itself is replicated across different hardware platforms, in order to establish which of the reported findings transfer across machines and which are tied to the machine that produced them.

The remainder of the paper is structured as follows. Section~\ref{sec:Methodology} describes the CPC18 dataset, the BEAST-derived behavioral feature set, the six-model pool, the data-generation protocol and the statistical analyses. Section~\ref{sec:results} reports the empirical findings, in order: how many trials to run (Section~\ref{subsec:informed_training}), misranking probabilities and rank stability (Section~\ref{subsec:replication_comparison}), two ablation studies (Section~\ref{subsec:ablation_tests}), the sources of variance, namely the initialization $\times$ order decomposition and the test-sampling and split-choice variance (Section~\ref{subsec:sources}), a complementary cross-machine replication (Section~\ref{subsec:cross_machine}, detailed in \ref{sec:Appendix:cross_machine}), and the fragile configuration (Section~\ref{subsec:fragile_configuration}). Section~\ref{sec:suggestions} generalizes the reporting recommendations of \citet{heredia2026variance} to the behavioral-prediction context. Section~\ref{sec:discussion} discusses the implications for the CPC18 leaderboard and the wider behavioral machine-learning literature, together with the validity and the limitations of the study. Section~\ref{sec:conclusion} summarizes the findings.
\FloatBarrier

\section{Methodology}
\label{sec:Methodology}
Compared with the image-based laboratory and real-world cases of the previous study \citep{heredia2026variance}, the computational cost of the trained models is very small, even when run on CPU. This allows per-condition sample sizes that would be prohibitive in image-classification settings ($N = 800$ for the main runs, up to $1{,}225$ for the variance decomposition), and produces tighter empirical estimates of the quantities of interest.

\subsection{Dataset: CPC18}
\label{methodology:dataset}

CPC18~\citep{plonsky2018cpc18} is a benchmark for predicting human choices in binary monetary gambles under risk. Each problem describes two lottery options $A$ and $B$ defined by their outcomes, their probabilities and a small number of contextual parameters, such as the correlation between the two payoffs or whether option $B$'s probabilities are hidden from the participant (ambiguity). Participants play each problem in five blocks of five trials. In the first block they decide from the description alone, and from the second block onwards they receive feedback on the obtained payoffs. The prediction target is the empirical rate $B_{\text{rate}} \in [0, 1]$ at which participants chose option $B$, aggregated over all participants, for each $(\text{problem}, \text{block})$ pair. This means that the task is a regression on aggregate population rates. Individual choices and person-level variables (age, gender) are not part of the task, as the inputs describe the structure of the gamble and not the person. A concrete example is problem 1 of the training set. Option $A$ pays $3$ with certainty; option $B$ pays $4$ with probability $0.8$ and $0$ otherwise. In the description-only block, $42\%$ of participants chose the risky option $B$, and with feedback the rate rises to $65\%$ by the fifth block. 

The competition fixes a canonical 210/60 train/test split of problems. All published leaderboard entries are evaluated on it. The choice rates and the split were taken from the data file distributed with the BEAST-GB reference implementation~\citep{plonsky2025osf}, at the canonical $(\text{GameID}, \text{block})$ level used by \citet{plonsky2018cpc18, plonsky2024beastgb}. Its test rates are identical to those obtained by aggregating the raw trial-level data of the official Zenodo record~\citep{plonsky2019cpc18data}, and its training rates differ from them by $0.0006$ on average and by at most $0.017$. Problems 13 and 20 have the same parameters as problems 12 and 19~\citep{erev2017anomalies}. The reference implementation skips them when computing the features and joins the features back afterwards, which means that it trains on all 210 problems. Our feature adapter drops them, which yields 1{,}040 training rows (208 problems $\times$ 5 blocks) and 300 test rows (60 problems $\times$ 5 blocks). Restoring the two problems changes the mean MSE\,$\times\,100$ of BEAST-GB and PsychForest by less than $0.01$ on the first seeds of the pool ($100$ and $30$, respectively). The complete 60-problem test split was retained, and the reported metric is computed on the canonical test set.

\subsection{Features}
\label{methodology:regimes}

All experiments use the BEAST-derived feature set introduced by the published state-of-the-art on CPC18~\citep{plonsky2024beastgb, plonsky2017psychforest}, which combines objective lottery descriptors with naive heuristics, psychological-insight features derived from the BEAST cognitive model~\citep{erev2017anomalies} and one BEAST point prediction (BEASTpred) per row. The canonical implementation distributed by \citet{plonsky2025osf} on the Open Science Framework (OSF) was followed here. The feature engineering was run through a thin R adapter around that canonical implementation. The adapter produces a precomputed CSV (\texttt{data/cpc18\_features.csv}, 1{,}340 rows $\times$ 35 columns, which become 37 model inputs after one-hot encoding the two lottery-shape columns; seed-pinned via \texttt{set.seed(20260522)}) that is consumed by the Python training pipeline. Feature values were standardized by subtracting the train-set mean and dividing by the train-set standard deviation, as in \citet{plonsky2024beastgb}.

\subsection{Model pool}
\label{methodology:models}

Six model families were re-evaluated. Each entry corresponds to a published prior on CPC18, to a directly cited variant, or to the linear control (Table~\ref{tab:methodology:model_pool}). Some changes were performed on the models to limit certain randomness mechanisms and maintain strict experimental control. Note that these changes can also impact the performance of each model. As a result, the reported MSEs are not directly comparable with the published leaderboard values, and the models serve here as a testbed for the variance problem. The model names identify the architecture each entry is derived from, not a reproduction of the published model.

\begin{table}[tb]
\centering
\caption{Model pool. Each row corresponds to a published architecture or a directly cited variant. The ``Variance sources'' column lists the random factors that a single training seed controls in the implementation used here.}
{\footnotesize
\begin{tabular}{lp{0.42\linewidth}p{0.32\linewidth}}
\toprule
\textbf{Model} & \textbf{Source} & \textbf{Variance sources} \\
\midrule
LinearLogistic & Linear-in-features baseline, single sigmoid neuron & Init; data-order shuffle \\
BourginMLP     & 3-layer MLP from \citet{bourgin2019cognitive} & Init; data-order shuffle \\
ContextDepNet  & Context-dependent NN, after \citet{peterson2021science, thomas2024datasetbias} & Init; data-order shuffle \\
SparseMLP      & Static Erd\H{o}s--R\'enyi sparse MLP, after \citet{mocanu2018set, bourgin2019cognitive} & Mask; init; data-order shuffle \\
PsychForest    & Random forest with BEAST features, after \citet{plonsky2017psychforest} & Bagging; split randomization \\
BEAST-GB       & XGBoost over the BEAST feature set, after \citet{plonsky2024beastgb} & Boosting subsample randomization \\
\bottomrule
\end{tabular}}
\label{tab:methodology:model_pool}
\end{table}

\paragraph{LinearLogistic}
Single-output logistic regression implemented as a one-neuron sigmoid network. It is used as a linear control and as a sanity check on the feature set. Its objective is a squared error through a sigmoid output, which is not convex.

\paragraph{BourginMLP}
Three-hidden-layer dense feed-forward network ($200, 275, 100$ units), inspired by the best multilayer perceptron of \citet{bourgin2019cognitive}. The original specification uses SReLU activations and dropout 0.15. SReLU is a trainable, parameterized activation~\citep{jin2016srelu}. We substitute the unparameterized SiLU to keep the activation fixed and uniform across the pool, and we remove dropout (Section~\ref{methodology:models_excluded}). The original specification uses an RMSProp optimizer. Like all neural models in our pool, BourginMLP was trained here by default with Adam at the same $10^{-3}$ learning rate, to keep the same optimizer across architectures.

\paragraph{ContextDepNet}
A small sigmoid-stack network with two hidden layers of 32 units, following the context-dependent network of \citet{peterson2021science} as reimplemented in \citet{thomas2024datasetbias}, adapted to the CPC18 feature dimension. We borrow only the backbone, and neither the input format of those networks nor the decision-noise component of \citet{thomas2024datasetbias} is reproduced. It is kept in the pool as a second NN family with a distinct inductive bias. Like the other networks of the pool, its weights use the default initialization of PyTorch (Section~\ref{methodology:data_generation}).

\paragraph{SparseMLP}
A statically masked version of BourginMLP. The connectivity pattern is sampled from an Erd\H{o}s--R\'enyi distribution with sparsity hyperparameter $\varepsilon \in \{10, 20, 40\}$ (the convention of \citealp{mocanu2018set}). The mask is sampled once at construction, from a dedicated \texttt{torch.Generator} seeded from the trial seed, and is kept fixed during training. The dynamic-rewiring SET algorithm of \citet{mocanu2018set} is excluded here for the same reason as dropout (Section~\ref{methodology:models_excluded}). As a consequence, a single trial of SparseMLP samples a joint $(\text{topology}, \text{init})$ distribution, while a single trial of BourginMLP samples the init distribution only with topology fixed. This distinction is recorded here and revisited in Section~\ref{subsec:variance_decomposition}.

\paragraph{PsychForest}
Random forest with 500 trees, implemented via scikit-learn's \texttt{RandomForestRegressor}, with hyperparameters chosen to approximately match the configuration of \citet{plonsky2017psychforest}. It differs from that configuration in its inputs, which include the BEAST prediction, and in the number of features considered at each split, the square root of the total instead of one third of them~\citep{plonsky2024beastgb}. Trial variance is driven by the estimator's \texttt{random\_state}, which controls bagging and split randomization simultaneously.

\paragraph{BEAST-GB}
Gradient-boosted trees implemented via XGBoost~\citep{chen2016xgboost}, with the hyperparameters distributed verbatim in the OSF reference implementation~\citep{plonsky2025osf}: \texttt{nrounds}=$978$, \texttt{max\_depth}=$3$, \texttt{learning\_rate}=$0.0109$, \texttt{subsample}=$0.508$, \texttt{colsample\_bytree}=$0.991$, \texttt{gamma}=$0.0122$, \texttt{reg\_alpha}=$0.043$, \texttt{reg\_lambda}=$2.905$. Trial variance is driven by the estimator's \texttt{random\_state}, which seeds the row and column subsamples drawn for each tree (this stochasticity belongs to the published model, as that value is the canonical one, and is not an artifact of re-tuning). The winning CPC18 submission was later formalized and published as BEAST-GB~\citep{plonsky2024beastgb}, and it serves as the leaderboard anchor in this study.

\subsubsection{Models deliberately excluded}
\label{methodology:models_excluded}

The pool is not meant to reproduce the whole competition, as six families spanning linear, neural and tree-based models are enough for the purpose of this study. Three further classes of models in the CPC18 literature are excluded, each because it injects a random factor that would be confounded with the initialization variance under study. The cognitive-prior MLP of \citet{bourgin2019cognitive} requires pre-training on synthetically labeled data, which is itself a variance dimension and would double the scope of the experiment. The full SET-evolutionary SparseMLP of \citet{mocanu2018set} re-samples part of the connectivity mask at each epoch, and dropout-regularized models~\citep{bourgin2019cognitive} resample the dropout mask at each forward pass. Both inject training-time stochasticity.

\subsection{Performance metric}
\label{methodology:metric}

The metric used by the CPC18 leaderboard~\citep{plonsky2018cpc18, plonsky2024beastgb} is the mean squared error between the predicted and observed aggregate B-rate, computed over the test set:
\begin{equation}
\text{MSE} = \frac{1}{N_{\text{test}}} \sum_{i=1}^{N_{\text{test}}} \left( \hat{y}_i - y_i \right)^2,
\end{equation}
where $N_{\text{test}} = 60 \times 5 = 300$ is the number of $(\text{problem}, \text{block})$ rows in the canonical test set and $y_i$ is the empirical aggregate B-rate. Values are reported scaled by a factor of $100$ for readability, to match the published leaderboard convention (MSE\,$\times\,100$). The metric is lower-is-better. Following the standard CPC18 evaluation protocol, the variance analysis here operates at this aggregate level. Decomposing it to individual problem predictions is a complementary direction beyond the present study.

\subsection{Data generation and seed pools}
\label{methodology:data_generation}

For each model and each configuration, multiple independent training trials were run that differ only in the random seed used by the framework. The trial protocol is shared across experiments: \texttt{batch\_size}=$32$ and \texttt{learning\_rate}=$10^{-3}$ for the neural models, except where one of these is the ablated factor, and the default initialization of PyTorch for all linear layers. No choice that affects the reported value uses the test set. The number of training epochs is treated as one more hyperparameter of each configuration, and it is chosen by five-fold cross-validation on the training problems, as holding out a separate validation split would reduce the $208$ problems available for training. These problems were split into five folds by problem, each configuration was trained on four folds with ten seeds and evaluated on the fifth, and the epoch with the lowest mean validation error was retained, rescaled to the full training set so that it corresponds to the same number of optimizer updates. The resulting number of epochs ranges from $2$ to $121$ across the configurations of this study. The convergence of a configuration is therefore assessed once, on the validation curves averaged over folds and seeds, and the reported metric of a neural model is its test MSE\,$\times\,100$ after that number of epochs on the full training set.

Each trial records its whole per-epoch test curve and runs until its test error has not improved for $50$ epochs ($120$ for LinearLogistic). All trials reach their fixed epoch, and this stopping criterion only decides how much of the curve is recorded. The minimum of that curve, the value that a study selecting the epoch on the test set would report, is kept as a sensitivity readout. Each trial of a tree-based model is a single fit, with no epoch to choose. Training was performed on CPU throughout, later involving different hardware settings (see Section~\ref{subsec:cross_machine}).

The same experiments were also run in a second configuration, called fragile here for the behavior described in Section~\ref{subsec:fragile_configuration}, as opposed to the stable configuration described above. It serves throughout as a contrast and differs from the stable one in two choices only. Its three multilayer networks use the Kaiming-normal initialization in fan-out mode of the model base of the previous study~\citep{heredia2026variance}, kept for simplicity. For these networks, with a single sigmoid output, it turns out not to be a good choice, as it gives output weights with a standard deviation of about $1.4$, some $25$ times the default. LinearLogistic draws its weights uniformly in $[-0.1, 0.1]$ with a zero bias. In this configuration the reported value is the minimum of the test curve. Its early-stopping cap is $500$ epochs ($1{,}500$ for the ablation grids), reached in $18$ of its $24{,}900$ neural-network trials. The replication on additional machines of Section~\ref{subsec:cross_machine} was run in this configuration. Unless stated otherwise, the results refer to the stable configuration.

All trial seeds were drawn deterministically from a single master seed ($20260522$), and the same pool was reused across the main run, the ablations and the initialization axis of the variance decomposition. As a result, the first $N$ seeds match across experiments, which enables per-seed cross-experiment analysis. For example, the BourginMLP trial at index $i$ in the main run uses the same initialization as the corresponding trial in the variance-decomposition grid.

Sample sizes are unified across experiments and given in Table~\ref{tab:methodology:sample_sizes}, and each neural-network design was run in both configurations. Experiment E1 is the main run of the six models. E2 and E4 are the two ablations, $3 \times 3$ grids over batch size and learning rate for BourginMLP and over the sparsity hyperparameter and learning rate for SparseMLP, and E3 adds one learning-rate level to E2. E5 is the factorial grid of initialization and data-order seeds of Section~\ref{methodology:decomposition}, and E6 is the cross-validation that fixes the number of epochs. The ablation studies and the grid-sensitivity column are defined in Section~\ref{subsec:ablation_tests}. The variance decomposition is evaluated on the four neural models only, as the tree-based PsychForest and BEAST-GB do not use a \texttt{DataLoader} and have no data-order axis. A comparison of the headline statistics at $N = 100$, $200$, $400$ and $800$ is reported in \ref{sec:Appendix:power}, and none of them changes qualitatively. The larger value is kept for tighter empirical confidence intervals on the secondary quantities (pairwise misranking probabilities, sampling probabilities at higher percentiles).

\begin{table}[tb]
\centering
\caption{Unified sample-size table across the experiments reported in this manuscript. The neural-network designs were run in both the stable and the fragile configurations, with the same seeds; the last row is the cross-validation that fixes the number of epochs of each configuration of the stable one.}
{\footnotesize
\begin{tabular}{llll}
\toprule
ID & Experiment & Per-condition $N$ & Total trials \\
\midrule
E1 & Main run (6 models)                                  & 800   & 4{,}800 \\
E2 & Ablation~BourginMLP (9 conditions)                   & 800   & 7{,}200 \\
E3 & Grid-sensitivity column (BourginMLP, 3 conditions)   & 800   & 2{,}400 \\
E4 & Ablation~SparseMLP (9 conditions)                    & 800   & 7{,}200 \\
E5 & Variance decomposition (4 NN models, $35 \times 35$) & 1{,}225 & 4{,}900 \\
E6 & Cross-validation of the fixed epoch (23 configurations) & 50 & 1{,}150 \\
\bottomrule
\end{tabular}}
\label{tab:methodology:sample_sizes}
\end{table}

In the stable configuration a trial of a network takes a median of $2.4$ to $7.2\,\mathrm{s}$ on a single CPU core, and in the fragile one the slowest architecture (BourginMLP) takes $10.5\,\mathrm{s}$ while the others train in under $4\,\mathrm{s}$. Per-architecture times and the serial cost of each experiment are given in \ref{sec:Appendix:software}.

\subsubsection{Simulations based on Monte Carlo and Bootstrap resampling}
\label{methodology:simulations}

As in \citet{heredia2026variance}, two complementary resampling approaches, Monte Carlo and Bootstrap~\citep{beasley2012bootstrapping, kulesa2015sampling}, were used to estimate pairwise misranking probabilities and sampling-error confidence intervals. Both use $4 \times 10^4$ resamples, the same value used in the previous study, and \ref{sec:Appendix:power} verifies that this budget is adequate for the metric used here. A larger budget would bring little benefit, as the resampling error at this budget is already several times below the sampling uncertainty of the estimated probabilities.

\begin{itemize}
    \item \textbf{Monte Carlo (parametric resampling)}: a distribution is fitted to the trial sample and synthetic replicates are drawn from it. The previous study~\citep{heredia2026variance} fits a Gaussian to accuracy. The test MSE is bounded below at zero and right-skewed. For this reason, Monte Carlo draws here from a lognormal fitted to the trials, the same distribution used for the reported target (Section~\ref{subsec:informed_training}). Against the Bootstrap, the lognormal draws differ by $0.009$ on average in the misranking probabilities of this study, and the Gaussian ones by $0.019$ (\ref{sec:Appendix:normality_r2}).
    \item \textbf{Bootstrap (non-parametric resampling)}: the non-parametric bootstrap resamples with replacement from the empirical sample, recomputes the statistic on each resample, and reports the empirical distribution. It does not depend on the fitted family.
\end{itemize}

Section~\ref{subsec:informed_training} compares the two estimators on this benchmark, and Section~\ref{subsec:fragile_configuration} shows a case in which they separate.

As Shapiro--Wilk has so much power at $N = 800$ that it rejects Gaussianity for nearly any deviation regardless of practical impact, we do not use it to decide which estimator is more dependable. We adopt a more pragmatic rule instead. With a sample as large as the one of this study, both estimators are reported and their disagreement is treated as a warning about the family that has been fitted, in which case the Bootstrap result is the one kept. With few trials the Bootstrap is not a usable reference, and the fitted family, chosen as described in Section~\ref{subsec:informed_training}, is the estimate available. Their agreement on one statistic does not by itself validate the family, and Section~\ref{subsec:informed_training} shows what a disagreement looks like on this benchmark.

\subsection{Statistical analyses}
\label{methodology:statistics}

Two kinds of analysis complement the resampling above. Analyses of variance quantify how much of the variation of an ablation grid each factor explains, and reliability analyses measure how far a seed that does well in one condition also does well in another. All statistical tests were performed in Python (\texttt{scipy.stats}, \texttt{statsmodels}).

\subsubsection{Analyses of variance}

An analysis of variance (ANOVA)~\citep{baguley2012serious} splits the total variation of a metric into the part explained by each factor of an experiment, the part explained by their interaction, and what remains within each condition. An interaction means that the effect of one factor depends on the level of the other. For Ablation~BourginMLP and Ablation~SparseMLP (E2 and E4, Section~\ref{subsec:ablation_tests}) a two-way fixed-effects ANOVA of MSE was fitted on the interaction model $\text{factor}_1 \times \text{factor}_2$, with type-III sums of squares computed under sum-to-zero contrasts so that the main-effect sums of squares correspond to the marginal effects. Effect sizes are reported as shares of the total variance ($\eta^2$). The ANOVA is used here as a descriptive tool, not as an inferential test. With $N = 800$ trials per cell even very small effects reach statistical significance, which makes a $p$-value uninformative about how much an effect matters. For this reason, the conclusions are based on the variance shares, that is, on the fraction of the total variation that each factor explains. This follows the view of conclusion validity as concerning how strongly a factor and the outcome covary, and not only whether they do~\citep[p.~42]{shadish2002experimental}. The $F$ statistics are given in the tables for completeness, with their degrees of freedom and $p$-values. The shares are conditional on the values tested for each factor (the levels of the grid), and for this reason Section~\ref{subsec:ablation_tests} includes a sensitivity analysis that replaces one learning-rate level. As the same seeds are shared across cells, a repeated-measures model could be considered. It is not used because, on this balanced design, adding the seed as a blocking factor yields the same sums of squares and changes only the error term, which does not alter which effects are significant.

The fixed-effects ANOVA assumes approximate Gaussianity and homoscedasticity, and neither holds strictly here. Normality is rejected for five of the six models of the main run, one ablation cell is strongly heavy-tailed, and the cell variances differ by a factor of up to $65$ within Ablation~BourginMLP and $7$ within Ablation~SparseMLP (Section~\ref{subsec:ablation_tests}). At $N = 800$ trials per cell, however, the dominant sum-of-squares shares are estimated with high precision (the small ones that depend on a heavy tail less so, \ref{sec:Appendix:power}) and the effects of interest are much larger than the distortion these departures are likely to introduce, which is why the decomposition is read descriptively. Per-model normality test results for the main run are summarized in Table~\ref{tab:appendix:normality_r2} of the appendix.

\subsubsection{Reliability analyses}

Spearman rank correlation across paired seeds, and the intraclass correlation coefficient ICC(3,1)~\citep{shrout1979intraclass, koo2016guideline, liljequist2019intraclass}, were computed for the cross-model matrix of trial MSEs (rows = seeds, columns = models) of the main run, and analogously for the $9$-condition matrices of Ablation~BourginMLP and Ablation~SparseMLP (E2 and E4, Section~\ref{subsec:ablation_tests}). The ICC measures the agreement between conditions. It is close to one when a seed that gives a good result in one condition tends to give a good result in the others, and close to zero when the result of a seed in one condition says nothing about the others. The ICC operates on the raw MSE values and Spearman on their ranks, which makes the two complementary. Spearman is used here because it assumes no particular distribution for the trial metric, which matters where a distribution is skewed or has a heavy tail, as in the fragile configuration. It does assume that any association between two conditions is monotonic. This assumption is weaker than linearity, as a linear association is monotonic but not the reverse, and working on ranks limits the influence of the outliers that would move a Pearson coefficient. ICC(3,1) follows:
\begin{equation}
\text{ICC}(3,1) = \frac{MS_R - MS_E}{MS_R + (k-1) MS_E},
\end{equation}
where $MS_R$ is the between-seed (row) mean square, $MS_E$ is the residual mean square of the two-way (seed $\times$ condition) decomposition, and $k$ is the number of conditions. Confidence intervals use the exact $F$-based interval for ICC(3,1)~\citep{shrout1979intraclass}. Conceptually the ICC is a proportion of variance and cannot be negative, although mathematically its estimator and the limits of its interval can fall slightly below zero. Such values are rounded to zero and marked with an asterisk ($0.000^{*}$).

\subsection{Variance decomposition}
\label{methodology:decomposition}

The methodological extension introduced in this manuscript is a factorial decomposition of the within-condition variance into its initialization and data-order components. The term factorial design is used here in the classical sense of experimental psychology, as a grid in which each level of one factor is crossed with each level of the other. The design lets the effect of each factor and the effect of their combination be estimated separately. It should not be confused with factor analysis, which is a different technique concerned with latent structure among observed variables.

The two random-number-generator (RNG) streams were decoupled with two changes. First, the global state was seeded with the initialization seed. Second, the train-set \texttt{DataLoader} was constructed with an explicit \texttt{generator} argument, a dedicated \texttt{torch.Generator} seeded independently, which drives the shuffle. The initialization seeds come from the shared pool of Section~\ref{methodology:data_generation}, and the order seeds from a disjoint pool, with its own master seed ($99999777$), unique to this experiment.

For each of the four neural models (BourginMLP, LinearLogistic, ContextDepNet, SparseMLP) a full $35 \times 35 = 1{,}225$ factorial grid of $(\text{init\_seed}, \text{order\_seed})$ pairs was run (experiment E5). With one observation per condition and a pipeline that is deterministic given the two seeds, the residual of the two-way decomposition is exactly the init$\times$order interaction, as detailed below. The three components were estimated under a random-effects model, which matches how the seeds are produced. Initialization and order seeds are random draws from their pools. This means that the estimands are the population variance components $\sigma^2_{\text{init}}$, $\sigma^2_{\text{order}}$ and $\sigma^2_{\text{int}}$, and not properties of the 35 particular seeds. The components follow from the expected mean squares of the balanced two-way random model. The estimator, and the reasons why no $F$ statistic accompanies it, are given in \ref{sec:Appendix:decomposition_identity}. The components are reported as percentages of the total variance, in the style of a generalizability study. Bootstrap confidence intervals for the component shares, obtained by resampling the 35 initialization rows and the 35 order columns with replacement, are reported alongside the point estimates in Section~\ref{subsec:variance_decomposition}.

On this grid, with one observation per condition, the two-way sum-of-squares decomposition takes the form
\begin{equation}
\mathrm{SS}_{\text{total}} = \mathrm{SS}_{\text{init}} + \mathrm{SS}_{\text{order}} + \mathrm{SS}_{\text{residual}},
\end{equation}
where $\mathrm{SS}_{\text{residual}}$ would, in general, group the init$\times$order interaction together with any per-condition noise. Here, however, the training pipeline is deterministic given $(\text{init\_seed}, \text{order\_seed})$. Re-training three dispersed cells of the grid for each of the four models reproduces the stored per-epoch test and train curves exactly in all $12$ cases, six of them on the second machine that shares the reference arithmetic path (Section~\ref{subsec:cross_machine}). This means that, on a given arithmetic path, the per-condition noise is exactly zero and $\mathrm{SS}_{\text{residual}}$ is exactly the init$\times$order interaction. The decomposition does not depend on the path either. Re-training the full BourginMLP grid with the \texttt{AVX2} kernels on the same machine reproduces each cell to within $3 \times 10^{-7}$, and with it the three components.

\subsection{Implementation details and reproducibility}
\label{methodology:reproducibility}

The complete pipeline is implemented in Python (PyTorch, \citealp{paszke2019pytorch}; scikit-learn, \citealp{pedregosa2011scikit}; XGBoost, \citealp{chen2016xgboost}) with a single R precomputation step for the BEAST feature CSV. The $24{,}900$ neural-network trainings of experiments E1 to E5 take approximately $44$ hours of single-core compute in the stable configuration and $93$ in the fragile one, dominated in both by the two ablation grids and the grid-sensitivity column. The cross-machine replication described below adds approximately $360$ further single-core hours, summed over the training times recorded on the replicating machines (\ref{sec:Appendix:cross_machine}). Random seeds were set in a deterministic way so that re-running any trial with the same seed yields bit-identical metrics on any machine that shares the library stack and the same arithmetic path, not only on the machine that produced them. The arithmetic path is the set of kernels that a machine actually executes, and it is determined neither by the CPU model nor by the \texttt{torch} CPU-capability tier alone (Section~\ref{subsec:cross_machine}). Thread counts were pinned to one (\ref{sec:Appendix:software}). The full source code, which regenerates the seed pools from their master seeds, is released alongside the manuscript\footnote{\url{https://github.com/enheragu/cpc18-learning-playground}} and archived in Zenodo~\citep{heredia2026code_cpc18}. An interactive viewer of the per-trial metrics is hosted at the MLV Tools website~\citep{heredia2026mlv_tools}, in the same form used by the previous study, and the per-trial data are deposited in Zenodo~\citep{heredia2026pertrial_cpc18}.
\FloatBarrier

\section{Results}
\label{sec:results}

\subsection{How many trials before reporting}
\label{subsec:informed_training}
If the test-set MSE is treated as a sample from a distribution, the number of training trials needed before reporting can be chosen by inspecting that distribution. It does not have to be fixed in advance from convention~\citep{colas2018many}. The previous study~\citep{heredia2026variance} compares the trials available with the normal distribution fitted to them and describes three illustrative cases: trials to the left of that distribution, centered on it and to the right of it. Each case corresponds to a recommendation on whether additional trials are likely to improve the reported result. On CPC18, what a small sample is likely to look like is answered below by resampling the trial pool directly.

The target is a property of the model, not of the sample. Building on~\citet{heredia2026variance}, it is read from a distribution fitted to the trials, not from the trials themselves. The reason is practical. An empirical percentile is bounded by the trials that happen to have been executed. It cannot describe the performance a model can reach but this particular sample did not, and its value depends on how many trials were run. The same cannot be said about a fitted quantile, as it estimates a property of the training pipeline and can be read from a handful of trials or from hundreds, with a precision that grows with their number. As the number of trials a research group can afford is exactly what varies between laboratories, this property makes the statistic comparable between them, within the precision that their number of trials allows. For a lower-is-better metric the target is the lower-tail quantile, the mirror of the upper-tail $P_{90}$ used on accuracy in \citet{heredia2026variance}, and it is written $P_{10}$ here and used consistently in the rest of the manuscript.

The choice of a distribution family is not a minor detail, as it enters both the reported target and the Monte Carlo simulations. The MSE is bounded below at zero and right-skewed. As a result, the favorable tail, where the target sits, is also the bounded one, and a symmetric fit places it badly. Three families were fitted to each of the six pools: a Gaussian, as the previous study does on accuracy, a Gamma and a lognormal. The check is how many of the observed trials actually fall at or below each fitted $P_{10}$, for which the nominal answer is $10\%$. The Gaussian falls behind on it. For the three networks with a visible skew (BourginMLP, ContextDepNet and SparseMLP), the Gaussian captures $8.0$ to $8.6\%$, the Gamma $8.8$ to $9.2\%$ and the lognormal $9.1$ to $9.5\%$, and across the six models the lognormal stays between $9.1$ and $9.9\%$.

\begin{figure}[tb]
\centering
\includegraphics[width=0.98\textwidth]{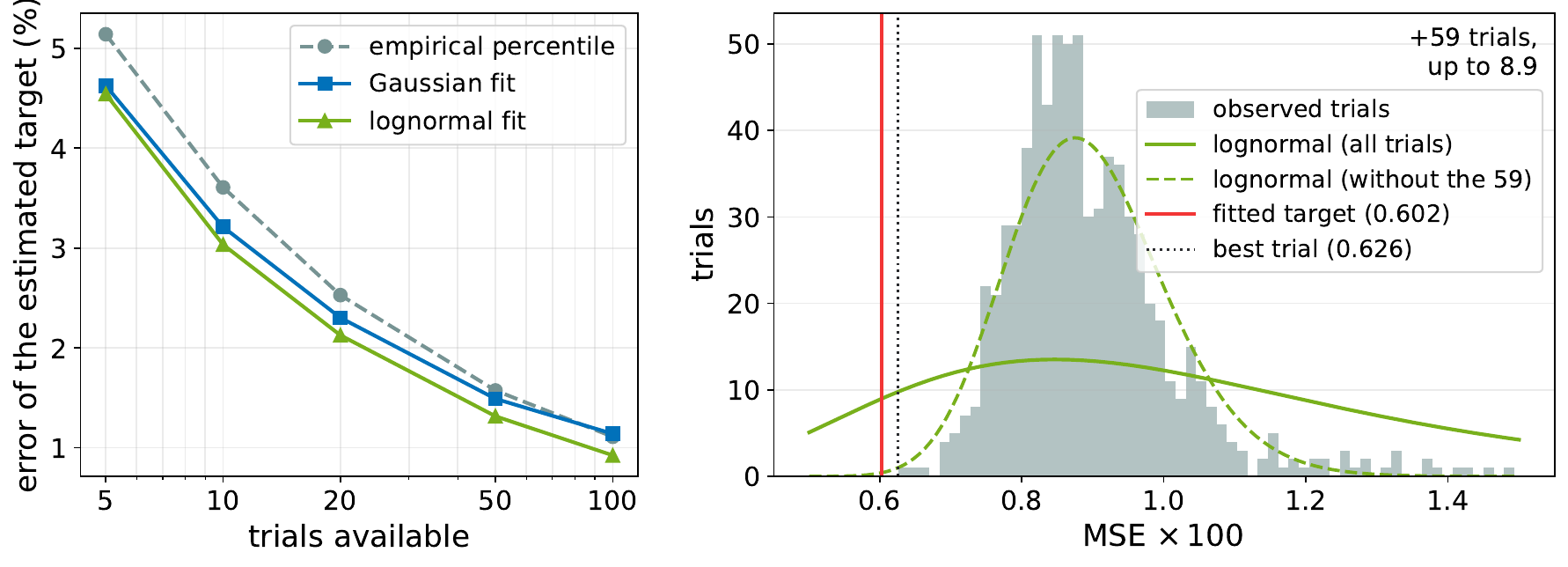}
\caption{Choosing and checking the fitted family. \textbf{Left:} error of the estimated target with respect to the empirical 10th percentile of the full pool, as a function of how many trials are available, for ContextDepNet. The three curves are the empirical percentile and the two fitted families, each evaluated over resamples of the trial pool. Reading the target from the lognormal fit is better than reading it from the trials at all sample sizes, and better than the Gaussian fit throughout; the Gaussian, biased on this skewed architecture, falls behind the empirical percentile at $N = 100$. \textbf{Right:} a configuration whose fit does not validate, the cell $(B = 16, \alpha = 10^{-2})$ of Ablation~BourginMLP (Section~\ref{subsec:ablation_tests}). The fitted lognormal is wider than the observed trials, so its tenth percentile ($0.602$) falls below the best trial observed in $800$ ($0.626$). The horizontal axis ends at $1.5$, the threshold used for the tail in the text, and the $59$ trials above it, up to $8.9$, are counted on the panel. The tail widens the fit (the standard deviation of the logarithm is $0.376$, compared with $0.124$ without those trials), which is why the solid curve lies below the bars. The dashed curve, fitted without those trials, is only a visual reference, and the target is not read from it.}
\label{fig:informed_training:target_family}
\end{figure}

The lognormal also carries less error at small samples, where the statistic is meant to be used. Resampling the pool, the root-mean-square error of the estimated target with respect to the empirical 10th percentile of the full pool is, at $N = 5$ and $N = 50$ respectively, $5.1$ and $1.6\%$ for an empirical percentile, $4.6$ and $1.5\%$ for a Gaussian fit, and $4.5$ and $1.3\%$ for a lognormal one on ContextDepNet. On the other five models the lognormal is also ahead of the empirical percentile at both sample sizes, and ahead of the Gaussian or level with it. The Gaussian additionally carries a bias that grows with the sample size, from $-0.4\%$ at $N = 10$ to $-0.7\%$ at $N = 100$ on ContextDepNet, which indicates a family that converges to a biased value and not to a noisy one. Figure~\ref{fig:informed_training:target_family} shows both halves of this argument. For this reason, the lognormal is the family used wherever a distribution is fitted to this metric, for the reported target and for the Monte Carlo draws of Section~\ref{methodology:simulations}.

With a handful of trials the family cannot be chosen from the trials themselves, as the check described below has little power at that size. It has to be chosen in advance from where the metric lies: a skewed family when the spread of the values is not small compared with their distance to a bound of the metric, as for the error here, and a Gaussian when it is, as for the accuracy in the previous study. A large study of the same metric, such as this one, is the natural source for that choice.

A fitted target is only as good as the fit, and when enough trials are available, as in this study, the fit can be checked. The operational rule of Section~\ref{methodology:simulations} then becomes a validation step and not a formality. Estimating the number of trials needed to reach the target under both estimators, and comparing them, tests whether the fitted distribution describes the sample it came from. The two sides are not symmetric. Monte Carlo drawn from the fitted lognormal returns ten trials by construction, as the target is that distribution's own tenth percentile. This means that the test consists of asking whether the actual trials agree with a prediction the fit cannot avoid making. The side that carries the test is the Bootstrap, and equivalently the share of observed trials that fall at or below the target. For the six models of the main run the two sides agree. The Bootstrap returns between $10.1$ and $11.0$ trials, and the fitted target captures $9.1$ to $9.9\%$ of the observed trials, compared with the nominal $10\%$.

The check does fail where the trials have a heavy upper tail. In the stable configuration this happens in one cell of Ablation~BourginMLP (Section~\ref{subsec:ablation_tests}), the smallest batch with the largest step size, where $7.4\%$ of the trials end above $1.5$ and the kurtosis reaches $31$. Its fitted target, $0.602$, lies below the best of its $800$ trials ($0.626$), so that no trial reaches it. In the fragile configuration the same happens to BourginMLP in the main run, whose fitted target is reached by $0.25\%$ of the trials, and the Bootstrap returns $400$ trials where Monte Carlo predicts $10$ (Section~\ref{subsec:fragile_configuration}). A factor of this size between the two estimators is not a resolution limit. Rather, it indicates that the fitted distribution does not describe the sample it came from. No single distribution family we tried recovers such a shape. A two-component mixture does, but it cannot be identified from the five to ten trials at which the statistic is meant to be used, as a tail this rare is absent from about half or more of such samples (\ref{sec:Appendix:normality_r2}). This means that it is a real limitation of the parametric convention and not an argument against it. The approach followed here provides the means to detect the failure before reporting a number that depends on it. For such a configuration the target is better reported as unreliable, together with the share of trials in the tail (Section~\ref{sec:discussion}).

The order of magnitude of these estimates is much smaller than the per-condition $N$ used in this manuscript. With a distribution family suited to the metric, five to ten trials per condition already give a variance-informed description of a result, which is within reach even where training is costly, as in the object-detection use case of the previous study. On a benchmark as cheap to train as CPC18, tens of trials per condition take a few minutes. The check, however, asks for more trials than the target. Resampling the pools, no trial falls at or below the fitted target in $66\%$ of the samples of ten trials of the failing cell, but also in $14$ to $18\%$ of those of the six models whose fit validates, whereas at twenty trials the figures are $76\%$ and $1.5$ to $3.5\%$. At fifty trials, a share of at most $5\%$ flags $98\%$ of the samples of the failing cell and at most $5\%$ of those of the others. On this benchmark, ruling out a tail as rare as this one needs about twenty trials, and fifty to do it reliably, whereas a more frequent tail shows with fewer. Where that many trials cannot be afforded, as in costly training settings, the target remains usable, with the family chosen in advance as described above and a note in the report that the fit could not be checked.

When the aim is to characterize a model, the decision to continue or stop training can be made on a per-model basis with a small upfront cost. A histogram of the trials already run, a fitted lognormal, and the share of trials at or below the target are enough.

\subsection{Comparing models over overlapping distributions}
\label{subsec:replication_comparison}
Once the variance of a single model is characterized, the comparison between models can be re-formulated as a question about the overlap of different distributions, instead of as a question about the order of point estimates. When two MSE distributions overlap, the probability that a single training run of the worse-on-average model produces a lower MSE than a single run of the better-on-average model can be substantial. Reporting only the point estimates hides that probability entirely, as already discussed in \citet{heredia2026variance}. Figure~\ref{fig:introduction:model_overlap} illustrates this overlap on the CPC18 pool.

\subsubsection{Pairwise misranking probabilities}

Each pair of models is ranked by its best observed run. We adopt this reference order because a leaderboard entry is a single number reported without a run budget. The best of an unstated number of trials is then one of the interpretations it admits. We make no claim about how any particular entry was obtained, and the budget itself is the quantity varied below. The next step estimates how often a limited training budget reproduces that order. Drawing $N$ trials per model and keeping the best of each, the probability was computed that this best-of-$N$ order differs from the order given by the best run over the full trial set. The estimate was computed both by Monte Carlo simulation on the fitted lognormal and by Bootstrap resampling on the empirical sample (Section~\ref{methodology:simulations}). The same question can be asked of other summaries of the $N$ trials, and the mean and the fitted $P_{10}$ of the $N$ trials were evaluated in the same way, each against the order given by the same statistic over the full trial set.

Table~\ref{tab:replication_comparison:pair_statistics} reports these probabilities for LinearLogistic and BourginMLP (Figure~\ref{fig:introduction:two_model_overlap}). Their means are nearly tied ($0.998$ and $1.009$), whereas BourginMLP has almost twice the spread (standard deviation of $0.122$ compared with $0.067$), and it is ahead by its best run ($0.719$ against $0.795$) and by its $P_{10}$ ($0.860$ against $0.914$). A single run reverses the best-run order in $51$ to $52\%$ of the cases, and more trials reduce this probability, to $27$ to $28\%$ with five, $16$ to $18\%$ with ten and $8$ to $10\%$ with twenty. The fitted $P_{10}$, which needs at least three trials, follows the same course, from $33$ to $35\%$ with three to $7$ to $8\%$ with twenty. The mean of $N$ trials falls much more slowly, from $48$ to $49\%$ with one trial to $36$ to $37\%$ with twenty, as the difference between the two means is very small compared with the spread of the models. With one trial the best and the mean are the same value, and their two probabilities add up to one because their reference orders are opposite.

These magnitudes depend on how far apart the two models are. With one trial per model, the probability of reversing the order by the mean goes from $48$ to $49\%$ within the two nearly tied pairs discussed below, this one among them, to $15$ to $16\%$ for ContextDepNet and LinearLogistic, which are among the most separated pairs of networks in the pool, with means about $1.4$ standard deviations apart. Between BourginMLP and ContextDepNet or SparseMLP it is $21$ to $22\%$. The range from $15$ to $49\%$ includes the $22$ to $23\%$ of a pair of models on MNIST and the $27$ to $29\%$ of a pair of fusion methods on LLVIP in \citet{heredia2026variance}. Even for the most separated pairs of networks, about one single-run comparison in seven reverses the order, although more trials reduce it quickly, to about $1\%$ with five. These errors weigh more where the compared conditions are closer and several decisions are chained, as in the ablations of Section~\ref{subsec:ablation_tests}, where the closest pair of cells is misranked in $31$ to $36\%$ of the cases and a one-pass search reaches the best cell in $16$ to $43\%$ of the searches.

Not all best-run orders behave in the same way. ContextDepNet and BourginMLP have means that differ by $0.11$ but nearly coincide in their best runs ($0.704$ and $0.719$). Their best-of-$N$ order is reversed in about $22\%$ of the cases under the Bootstrap whatever the number of trials, whereas the order by the mean falls from $22$ to $4\%$ with five trials. At the other extreme, the best of the $800$ trials of BourginMLP is below that of PsychForest ($0.719$ against $0.734$), but BourginMLP beats PsychForest on only $1\%$ of the shared seeds. Its best-run order is reversed in $98$ to $99\%$ of the cases with one trial and still in $86$ to $97\%$ with twenty, whereas the mean of a single trial already orders the two models correctly in $98$ to $99\%$ of the cases. In the fragile configuration the two estimators disagree on this pair (Section~\ref{subsec:fragile_configuration}).

\begin{table}[t]
\centering
\caption{Probability (between $0$ and $1$) that the order of LinearLogistic and BourginMLP obtained from $N$ trials per model differs from the order given by the same statistic over the full trial set, for three statistics of the $N$ trials, estimated by Monte Carlo (MC) and Bootstrap (Boot.) resampling. The fitted $P_{10}$ is computed from $N \geq 3$.}
{\footnotesize
\begin{tabular}{ccccccc}
\toprule
 & \multicolumn{2}{c}{\textbf{Best of $N$}} & \multicolumn{2}{c}{\textbf{Mean of $N$}} & \multicolumn{2}{c}{\textbf{$P_{10}$ of $N$}} \\
\cmidrule(lr){2-3} \cmidrule(lr){4-5} \cmidrule(lr){6-7}
$N$ & MC & Boot. & MC & Boot. & MC & Boot. \\
\midrule
1 & 0.519 & 0.513 & 0.481 & 0.487 & -- & -- \\
2 & 0.427 & 0.418 & 0.463 & 0.468 & -- & -- \\
3 & 0.360 & 0.343 & 0.454 & 0.460 & 0.347 & 0.333 \\
5 & 0.283 & 0.266 & 0.434 & 0.441 & 0.272 & 0.257 \\
10 & 0.176 & 0.158 & 0.403 & 0.406 & 0.170 & 0.152 \\
20 & 0.096 & 0.082 & 0.366 & 0.364 & 0.077 & 0.065 \\
\bottomrule
\end{tabular}}
\label{tab:replication_comparison:pair_statistics}
\end{table}

\begin{figure}[tb]
\centering
\includegraphics[width=0.72\textwidth]{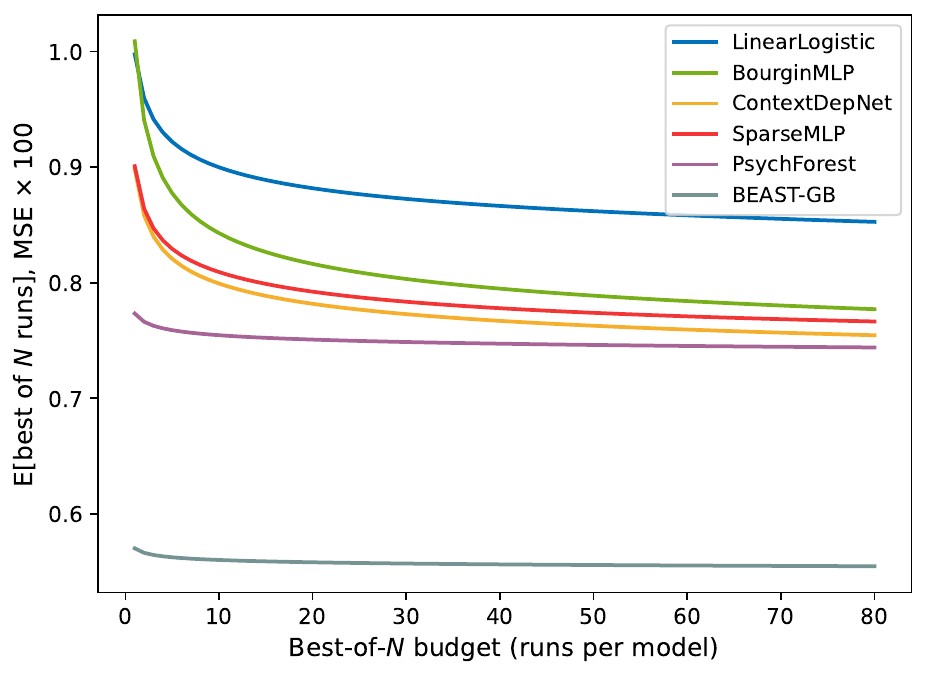}
\caption{Expected best-of-$N$ reported MSE\,$\times\,100$ ($\mathrm{E}[\min$ over $N$ trials$]$) as a function of the run budget $N$, per model.}
\label{fig:replication_comparison:best_of_n}
\end{figure}

Figure~\ref{fig:replication_comparison:best_of_n} makes this concrete across the pool. It plots the expected best-of-$N$ value, $\mathrm{E}[\min$ over $N$ trials$]$, against the budget $N$ for each model, the lower-is-better counterpart of the expected performance as a function of the computation budget proposed by \citet{dodge2019show}. BourginMLP's best-of-$N$ value does not overtake PsychForest within $N = 80$, although its best of $800$ trials does, which means that the best-run order of this pair depends on an event too rare to be reproduced with a practical budget. BEAST-GB is never overtaken at any budget in our trial set, in line with its winning on all shared seeds (Table~\ref{tab:replication_comparison:paired_wins}). This means that, where an entry is reported as the best of a run budget that is not stated, the ranking reflects that budget as well as the model.

\begin{table}[t]
\centering
\caption{Probability (between $0$ and $1$) that the ranking obtained from the mean of $N$ trials per model does not match the population-mean ordering, for the full order of the six models and for the order that places each tied pair in a single rank position, estimated by Monte Carlo (MC) and Bootstrap (Boot.) resampling. The probability of recovering the correct order is its complement.}
{\footnotesize
\begin{tabular}{ccccc}
\toprule
 & \multicolumn{2}{c}{\textbf{Full order}} & \multicolumn{2}{c}{\textbf{Grouped order}} \\
\cmidrule(lr){2-3} \cmidrule(lr){4-5}
$N$ & MC & Boot. & MC & Boot. \\
\midrule
1 & 0.835 & 0.831 & 0.482 & 0.476 \\
2 & 0.775 & 0.773 & 0.281 & 0.281 \\
3 & 0.742 & 0.747 & 0.179 & 0.181 \\
5 & 0.714 & 0.715 & 0.074 & 0.077 \\
10 & 0.683 & 0.688 & 0.010 & 0.012 \\
20 & 0.652 & 0.654 & 0.000 & 0.000 \\
\bottomrule
\end{tabular}}
\label{tab:replication_comparison:six_models}
\end{table}

Extending the question to the full pool requires a different reference order, which is stated explicitly here because it changes the meaning of the statistic. The best-run order over six models is almost never reproduced at any practical $N$ (matching the exact six-way permutation of extreme tails is a near-impossible event), which makes it of little use as a reference. The question asked instead is how often the mean of $N$ trials per model reproduces the order of the population-mean MSEs (Table~\ref{tab:replication_comparison:six_models}). Even at $N = 5$ samples per model that probability is only about $29\%$ under the two estimators. Part of this figure reflects that the reference order itself is not fully identifiable, as even at $N = 800$ it is reproduced only $75\%$ of the time under the Bootstrap. The driver is two pairs of nearly tied models, ContextDepNet ($0.898$) and SparseMLP ($0.901$), and LinearLogistic ($0.998$) and BourginMLP ($1.009$), each separated by much less than the within-model trial standard deviation of either model. 

Two one-sided tests (TOST) of equivalence on the paired trials make this more precise. At a margin of $\delta = 0.05$ in MSE\,$\times\,100$ (about half the published post-competition improvement of $0.09$), equivalence is established for both pairs, as their $90\%$ paired-difference confidence intervals (CI), $[-0.008, +0.003]$ for ContextDepNet--SparseMLP and $[-0.019, -0.003]$ for LinearLogistic--BourginMLP, do not exceed the margin in absolute value (the TOST at the $0.05$ level corresponds to this $90\%$ interval). At the finer $\delta = 0.01$ resolution only the first pair is equivalent, and the second shows a detectable difference of $0.011$ in favor of LinearLogistic, itself well below the coarser margin. These are the two pairwise intervals of the tied models, and no multiplicity correction is applied.

The ordering that pools each tied pair into a single rank position, BEAST-GB $<$ PsychForest $<$ \{ContextDepNet, SparseMLP\} $<$ \{LinearLogistic, BourginMLP\}, is recovered $52\%$ of the time from a single run, $92$ to $93\%$ of the time at $N = 5$ and $99\%$ at $N = 10$, under both estimators (Table~\ref{tab:replication_comparison:six_models}). The lesson is the same as in the previous study~\citep{heredia2026variance}: single-run rankings of overlapping distributions tend to be unreliable, and on this benchmark repeating a few trials costs little.

\subsubsection{Cross-model rank stability across paired seeds}

The shared seed pool described in Section~\ref{methodology:data_generation} allows a stronger version of the rank-stability question. For each seed shared across the six-model pool, is the relative ranking of models invariant to that seed? Following the previous study~\citep{heredia2026variance}, this is quantified with the reliability analyses of Section~\ref{methodology:statistics}.

Table~\ref{tab:replication_comparison:spearman_matrix} reports the Spearman matrix on $N = 800$ shared seeds. All off-diagonal entries lie in $[-0.051, +0.150]$. After Holm correction over the 15 pairs only one is significant at the $0.05$ level, the architecturally related BourginMLP--SparseMLP pair ($+0.150$; SparseMLP is a masked variant of BourginMLP), which explains about $2\%$ of rank variance. The summary intraclass correlation across the six models is ICC(3,1) $= 0.017$, indistinguishable from zero (exact $95\%$ CI $[0.000^{*}, 0.038]$; \ref{sec:Appendix:power}). The interval is also narrow, which points to a small effect estimated with precision and not to a lack of power~\citep[p.~44]{shadish2002experimental}. This value is in line with the practically null coefficient reported in~\citet{heredia2026variance} for the MNIST ablation case, and supports the same qualitative interpretation on this benchmark.

\begin{table}[tb]
\centering
\caption{Pairwise Spearman rank correlations between the per-trial MSE\,$\times\,100$ values of each model pair, over the $N = 800$ seeds shared by the whole pool in the main run. The matrix is symmetric and only the upper triangle is shown.}
{\footnotesize
\begin{tabular}{lcccccc}
\toprule
& LL & BMLP & CDN & SMLP & PF & BGB \\
\midrule
LinearLogistic (LL) & 1 & $-0.025$ & $+0.011$ & $-0.037$ & $+0.055$ & $-0.040$ \\
BourginMLP (BMLP)   &   & 1        & $-0.007$ & $+0.150$ & $+0.013$ & $-0.041$ \\
ContextDepNet (CDN) &   &          & 1        & $+0.013$ & $-0.051$ & $+0.029$ \\
SparseMLP (SMLP)    &   &          &          & 1        & $+0.022$ & $-0.033$ \\
PsychForest (PF)    &   &          &          &          & 1        & $-0.045$ \\
BEAST-GB (BGB)      &   &          &          &          &          & 1 \\
\bottomrule
\end{tabular}}
\label{tab:replication_comparison:spearman_matrix}
\end{table}

A seed that produces a competitive trial of one model does not, on average, produce a competitive trial of a different model. This means that the seed is not a transferable resource across the architectures considered here, except weakly between an architecture and its masked variant. This extends the cross-condition ICC analysis of \citet{heredia2026variance}, which was originally performed between hyperparameter configurations of the same model, to cross-architecture comparison. Picking the best seed for model A and reusing it for model B as a control is therefore not, by itself, a meaningful comparison.

The shared pool also supports an exact, assumption-free version of the comparison. Table~\ref{tab:replication_comparison:paired_wins} reports, for each ordered pair, the fraction of shared seeds won by the row model, with no resampling. BEAST-GB wins on $100\%$ of seeds against all other models, and PsychForest on $97$ to $100\%$ against each network, so the gaps between the tree models and the networks appear in almost all single runs and not only on average. The two tied pairs are also tied seed by seed, with win fractions of $0.52$ and $0.51$, whereas each network of the better pair beats each network of the other on $78$ to $84\%$ of the seeds.

\begin{table}[tb]
\centering
\caption{Exact paired comparison on the shared seed pool: fraction of the $N = 800$ shared seeds on which the row model achieves a lower MSE\,$\times\,100$ than the column model.}
{\footnotesize
\begin{tabular}{lcccccc}
\toprule
 & LL & BMLP & CDN & SMLP & PF & BGB \\
\midrule
LinearLogistic (LL) & -- & 0.514 & 0.158 & 0.156 & 0.000 & 0.000 \\
BourginMLP (BMLP)   & 0.486 & -- & 0.219 & 0.206 & 0.010 & 0.000 \\
ContextDepNet (CDN) & 0.843 & 0.781 & -- & 0.522 & 0.029 & 0.000 \\
SparseMLP (SMLP)    & 0.844 & 0.794 & 0.477 & -- & 0.009 & 0.000 \\
PsychForest (PF)    & 1.000 & 0.990 & 0.971 & 0.991 & -- & 0.000 \\
BEAST-GB (BGB)      & 1.000 & 1.000 & 1.000 & 1.000 & 1.000 & -- \\
\bottomrule
\end{tabular}}
\label{tab:replication_comparison:paired_wins}
\end{table}

\subsubsection{Comparison with previously published CPC18 numbers}

Table~\ref{tab:replication_comparison:literature} compares the mean MSE\,$\times\,100$ obtained here on the canonical 210/60 split with the numbers reported in the published CPC18 literature. The qualitative ordering is preserved. BEAST-GB is the best model in both our pool and the published leaderboard, and our mean matches the value submitted to the competition ($0.57$; \citealp{plonsky2024beastgb}). The replication of that model by the organizers reports $0.556$, which falls within the lower $2\%$ of our trials. PsychForest reaches $0.77$, compared with the $0.68$ of the organizers' random-forest baseline~\citep{plonsky2018cpc18}, as reported in Table~1 of \citet{bourgin2019cognitive}. The gap seems to be due to the approximate hyperparameter match (Section~\ref{methodology:models}). With one third of the features at each split, as in the original, our mean falls to about $0.65$ on the first $30$ seeds. The neural means ($0.90$ to $1.01$) sit at $1.6$ to $1.8$ times the winner's mean.

For BourginMLP a direct comparison with the published $0.48$ is not meaningful by design, as we remove dropout and do not include the cognitive-prior pre-training of \citet{bourgin2019cognitive}. For networks without the cognitive prior, the only comparators in Table~1 of \citet{bourgin2019cognitive} come from CPC15 ($1.81$ on engineered features and $7.39$ on raw ones), and they give an order of magnitude but not a value for the CPC18 split. As a theory-only reference, the pure BEAST prediction included in our feature set scores $0.78$ on the canonical test rows (published BEAST variants score $0.70$; \citealp{bourgin2019cognitive}). 

One ordering within the pool deserves explicit mention for this community. The theory-based BEAST prediction alone ($0.78$) outperforms all four networks, and the linear control ($1.00$) is level with BourginMLP ($1.01$) and behind ContextDepNet and SparseMLP ($0.90$). With $208$ training problems, a linear model over theory-informed features is competitive with some of the neural models of this pool, but not with all of them. This is consistent with the motivation for cognitive priors in \citet{bourgin2019cognitive} and with the question posed by the competition, whether domain theory adds value over generic machine learning~\citep{plonsky2018cpc18}. The ordering also depends on how the networks are trained (Section~\ref{subsec:fragile_configuration}).

As we are not aware of a published run-to-run distribution for these models, the variance reported here cannot be checked against the literature and should be considered a property of these implementations under the protocol of Section~\ref{sec:Methodology}.

\begin{table}[tb]
\centering
\caption{Mean MSE\,$\times\,100$ on the canonical 60-problem test split. Our column reports the mean over $N = 800$ trials; the published column reports values from the cited works, which are not all leaderboard entries obtained under identical conditions. The asterisk on BourginMLP indicates that our implementation removes dropout and cognitive-prior pre-training, so a direct comparison is not meaningful (Section~\ref{methodology:models}). No comparable published number exists for our ContextDepNet variant: the decision-noise value of $1.48$ in \citet{thomas2024datasetbias} uses a different backbone, is trained outside CPC18 and is evaluated on a reduced CPC18 subset. Our neural entries are read at a fixed epoch chosen by cross-validation on the training problems (Section~\ref{methodology:data_generation}), so that none of our values uses the test set to select anything.}
{\footnotesize
\begin{tabular}{lccc}
\toprule
\textbf{Model} & \makecell{\textbf{Mean MSE\,$\times\,100$}\\\textbf{(this work)}} & \makecell{\textbf{MSE\,$\times\,100$}\\\textbf{(published)}} & \textbf{Source} \\
\midrule
BEAST-GB              & 0.57 & 0.57        & \citealp{plonsky2024beastgb} \\
PsychForest           & 0.77 & 0.68        & \citealp{bourgin2019cognitive, plonsky2024beastgb} \\
LinearLogistic        & 1.00 & ---          & --- \\
ContextDepNet         & 0.90 & ---          & --- \\
BourginMLP$^{\ast}$   & 1.01 & 0.48 (with cognitive prior) & \citealp{bourgin2019cognitive} \\
SparseMLP             & 0.90 & ---          & --- \\
\bottomrule
\end{tabular}}
\label{tab:replication_comparison:literature}
\end{table}

\subsection{Ablation tests}
\label{subsec:ablation_tests}
\suppressfloats[t]
Ablation studies are a common tool to probe the contribution of individual hyperparameters or architectural choices to the reported metric. The warning in \citet{heredia2026variance} is that ablation conclusions are vulnerable to two related issues: significant interactions between the ablated factors, and a low intraclass correlation of the seeds across conditions. When either is present and unreported, sequential ablation strategies can reach conclusions that do not survive a second run with a different seed.

Two two-way ablation studies are performed on CPC18, to test whether the same vulnerabilities appear in this domain, with $N = 800$ trials per condition and seeds from the shared pool (Section~\ref{methodology:data_generation}). Each condition is read at its own fixed epoch, chosen by cross-validation on the training problems.

\paragraph{Ablation~BourginMLP: batch size $\times$ learning rate}
A $3 \times 3$ grid in which batch size varies over $\{16, 32, 64\}$ and the learning rate $\alpha$ over $\{10^{-4}, 10^{-3}, 10^{-2}\}$. All other hyperparameters are fixed at the BourginMLP baseline.

\paragraph{Ablation~SparseMLP: $\varepsilon$ $\times$ learning rate}
A $3 \times 3$ grid in which the sparsity hyperparameter $\varepsilon$~\citep{mocanu2018set} varies over $\{10, 20, 40\}$ and the learning rate $\alpha$ over $\{10^{-4}, 10^{-3}, 10^{-2}\}$.

The two studies are chosen for contrast. Ablation~BourginMLP uses a hyperparameter pair that the behavioral community would recognize from any deep-learning paper. Ablation~SparseMLP probes a topology-related hyperparameter specific to the sparse networks considered for CPC18~\citep{bourgin2019cognitive, mocanu2018set}.

\subsubsection{Seeds across the conditions of a grid}

Section~\ref{subsec:replication_comparison} showed that a seed that produces a competitive trial of one model does not produce a competitive trial of another. The same question applies inside an ablation grid, where the conditions are much closer to each other. For both ablations the ICC(3,1) is computed across the 9 ablation conditions, with the $N = 800$ paired trial seeds as observations. The results are summarized in Table~\ref{tab:ablation_tests:icc_summary}. Both ablation ICCs are statistically above zero by the exact $F$-based interval (\ref{sec:Appendix:power}), whereas the cross-model ICC of the main run is indistinguishable from zero. All three values are low, as is the practically null coefficient reported in the previous study on MNIST. Pooled over a full grid, then, a seed that performs well on one cell does not on average perform well on the others, and an ablation conclusion gains little support from pointing out that the same seed was used throughout. In practice, a seed selected in one condition gives little advantage in another, and each condition is better characterized by its own trials.

That pooled value should not be over-interpreted, as it is an average over all cell pairs. The trials of the $\alpha = 10^{-2}$ column are almost uncorrelated with those of the other cells (mean $r$ of $0.08$ in Ablation~BourginMLP and $0.11$ in Ablation~SparseMLP), and removing that column raises the coefficient to $0.676$ and $0.316$, respectively. Individual pairs of neighboring cells at the smallest learning rate correlate considerably more, up to $r = 0.98$ between $B = 32$ and $B = 64$ at $\alpha = 10^{-4}$, which is consistent with the weights moving little from a shared initialization when the step size is small. This means that the data support the practical claim, that the seed is not a transferable resource across architectures and carries little exploitable signal averaged over a grid, and not the stronger claim that no two conditions share seed structure.

\begin{table}[tb]
\centering
\caption{Intraclass correlation on the full grids of the ablations and on the main run, computed with the shared trial seeds as observations, with exact $F$-based $95\%$ CIs. The asterisk marks a negative limit rounded to zero (Section~\ref{methodology:statistics}).}
{\footnotesize
\begin{tabular}{lccc}
\toprule
\textbf{Matrix} & $n$ seeds & $k$ conditions & \textbf{ICC(3,1) [95\% CI]} \\
\midrule
Ablation~BourginMLP ($B \times \alpha$) & 800 & 9 & 0.050 [0.036, 0.067] \\
Ablation~SparseMLP ($\varepsilon \times \alpha$) & 800 & 9 & 0.174 [0.152, 0.198] \\
main (six-model pool) & 800 & 6 & 0.017 [$0.000^{*}$, 0.038] \\
\bottomrule
\end{tabular}}
\label{tab:ablation_tests:icc_summary}
\end{table}

\begin{figure}[tb]
\centering
\begin{subfigure}{0.49\textwidth}
  \centering
  \includegraphics[width=1\textwidth]{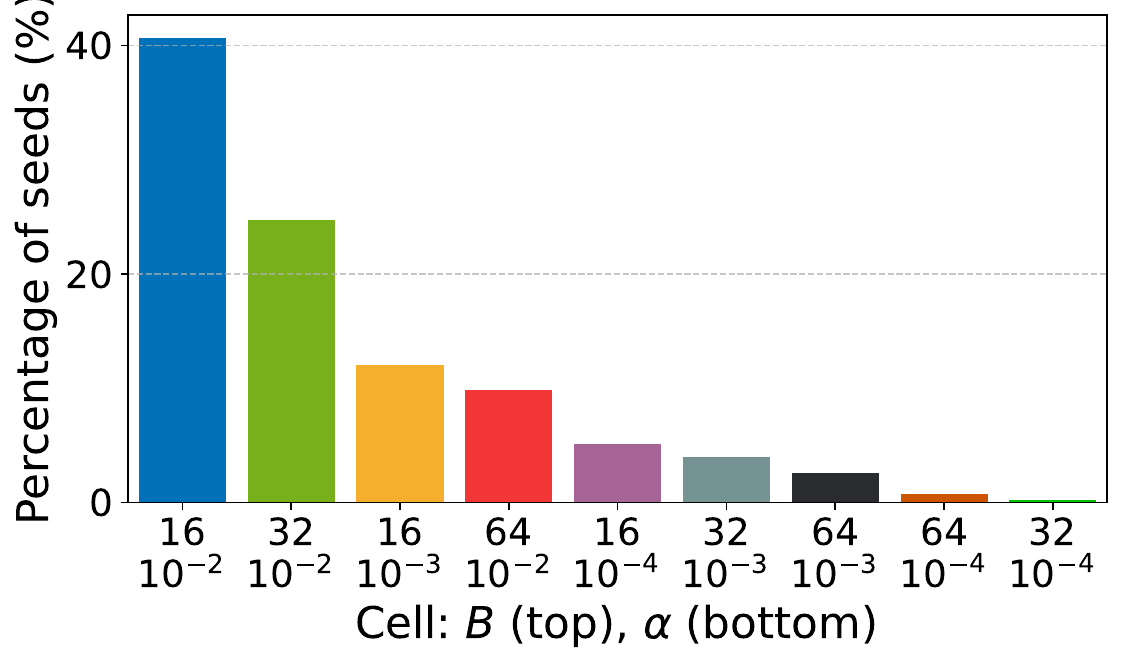}
  \subcaption{}
  \label{fig:ablation:best_cell_A}
\end{subfigure}
\begin{subfigure}{0.49\textwidth}
  \centering
  \includegraphics[width=1\textwidth]{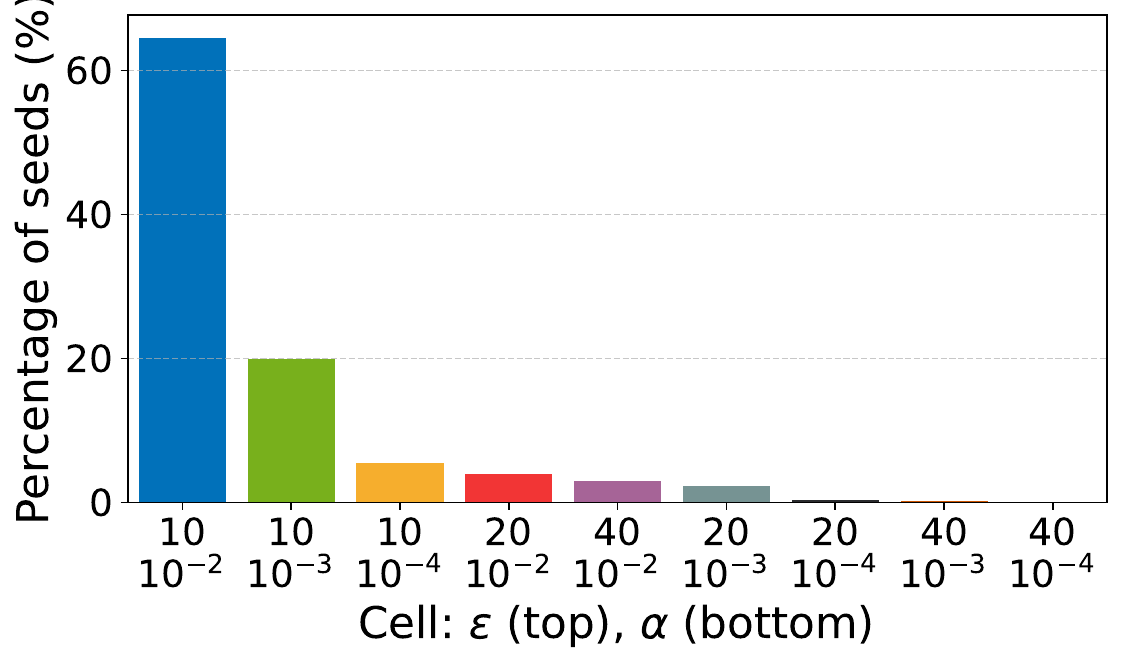}
  \subcaption{}
  \label{fig:ablation:best_cell_B}
\end{subfigure}
\caption{Fraction of the $N = 800$ shared seeds for which each cell of the $3 \times 3$ grid is the per-seed winner (lowest MSE); cells that never win are omitted. \textbf{(a)} Ablation~BourginMLP. \textbf{(b)} Ablation~SparseMLP.}
\label{fig:ablation:best_cell_per_seed}
\end{figure}

Figure~\ref{fig:ablation:best_cell_per_seed} shows the complementary per-seed view of the same data. For each shared seed, the winning cell of the $3 \times 3$ grid (lowest MSE) was identified, and the fraction of seeds on which each cell wins is reported. In Ablation~SparseMLP the aggregate-mean winner $(\varepsilon = 10, \alpha = 10^{-2})$ is also the per-seed winner on $64.5\%$ of seeds, followed by $(\varepsilon = 10, \alpha = 10^{-3})$ on $20\%$, which means that a single run identifies it more often than not. In Ablation~BourginMLP the aggregate-mean winner $(B{=}32, \alpha = 10^{-2})$ wins on only $25\%$ of seeds. The most frequent per-seed winner is $(B{=}16, \alpha = 10^{-2})$, on $41\%$ of seeds, which is the cell with the lowest median and the worst mean of the grid. A single run of the full grid would therefore most often select the cell with the heavy upper tail. The same cell also has the lowest empirical $10$th percentile of the grid ($0.776$), so a lower-tail summary favors it as well, and only the fit check, which fails in that cell, warns that a single number does not describe it. As a result, in these two grids a single run is not equally unreliable. It is less reliable where the cells are close or their distributions differ in shape, and the per-seed view shows which of the two situations a given grid is in.

\subsubsection{Misranking between the closest cells}

The vulnerability identified in \citet{heredia2026variance} is not the dominance of a single factor, which by itself would be benign, but the probability of overlooking the optimal configuration. On this benchmark it is examined through the misranking probability between the two cells with the lowest means, computed as for pairs of models in Section~\ref{subsec:replication_comparison}, from the best of $N$ runs per cell.

\begin{figure}[tb]
\centering
\begin{subfigure}{0.49\textwidth}
  \centering
  \includegraphics[width=1\textwidth]{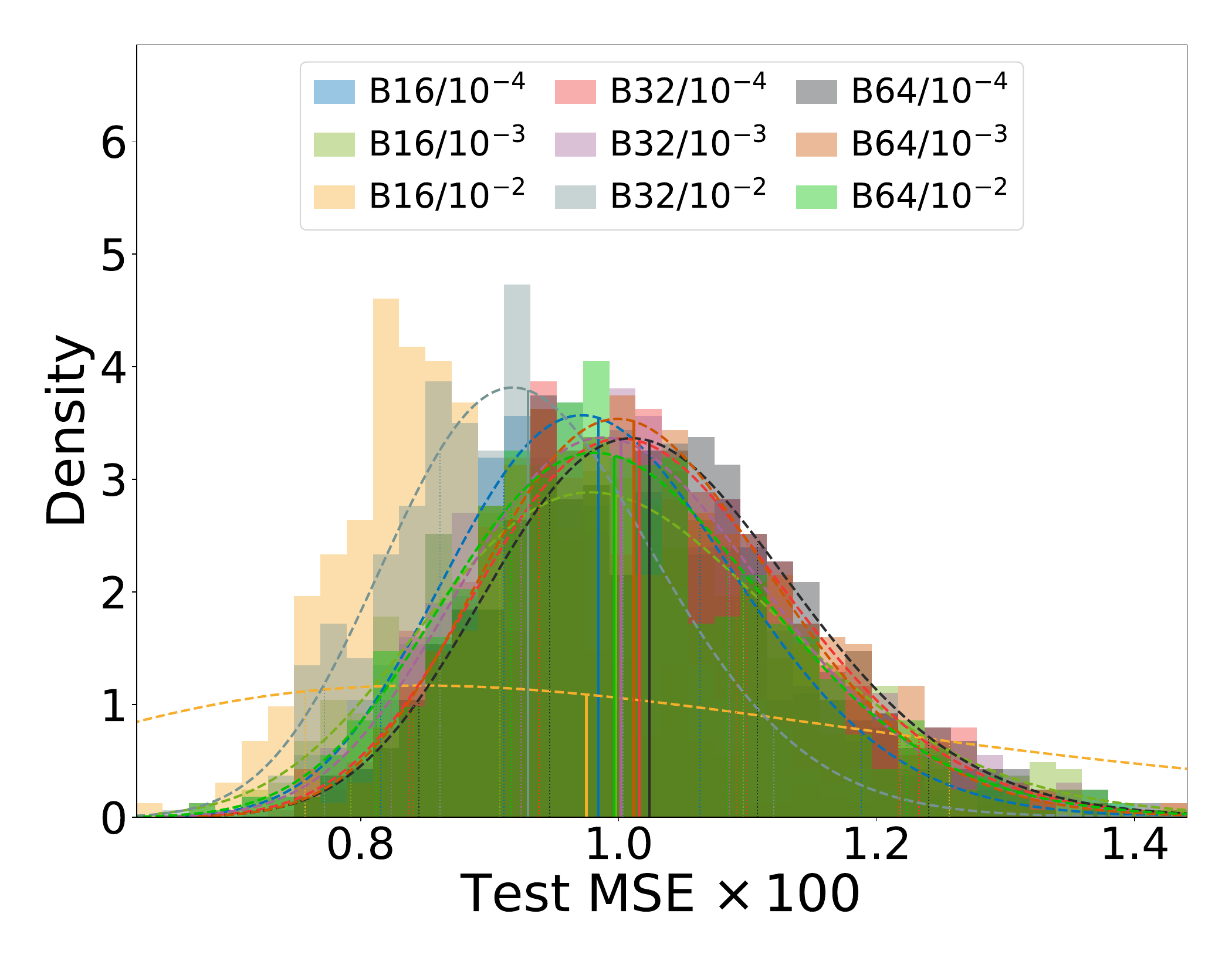}
  \subcaption{}
  \label{fig:ablation_B1:grid}
\end{subfigure}
\begin{subfigure}{0.49\textwidth}
  \centering
  \includegraphics[width=1\textwidth]{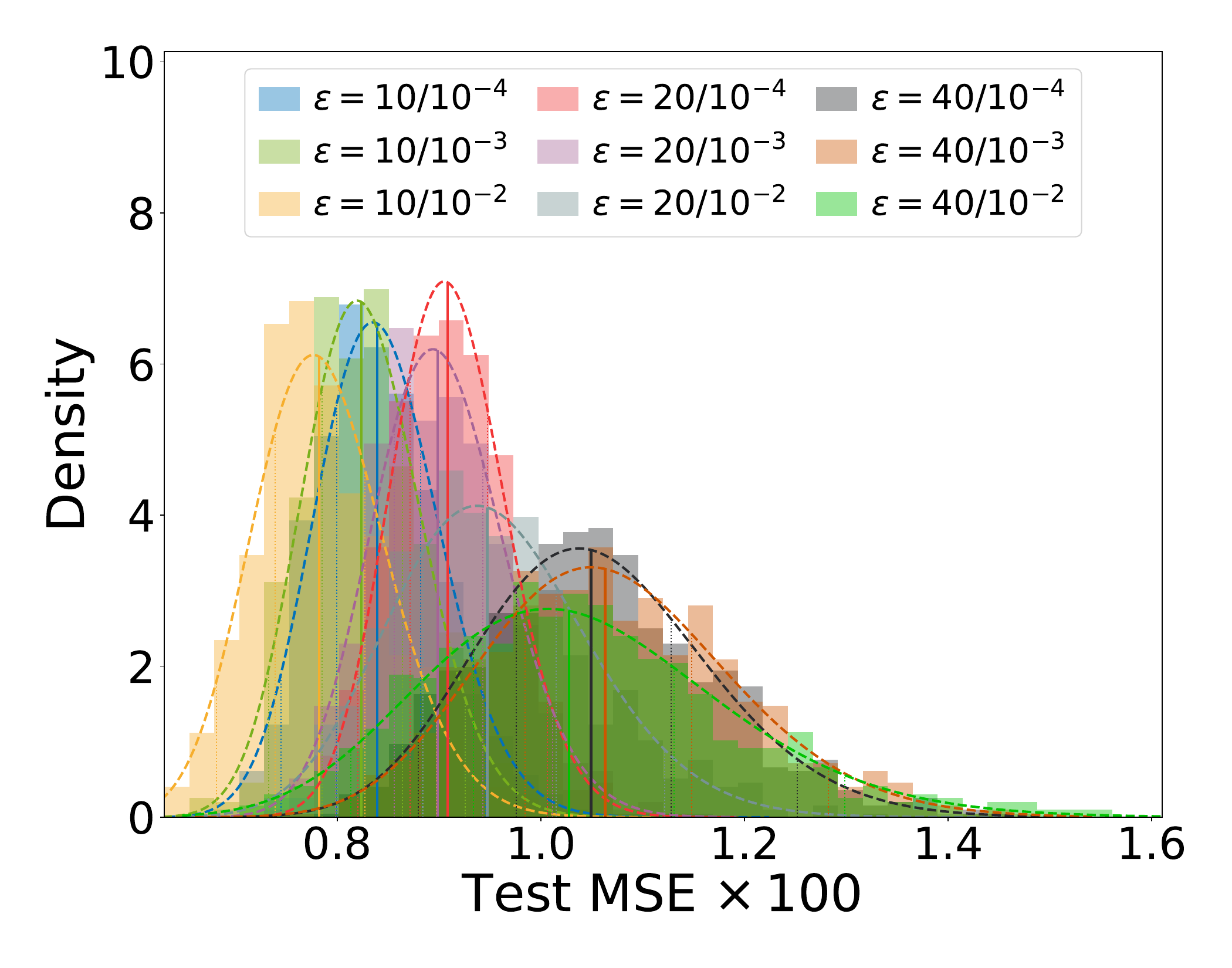}
  \subcaption{}
  \label{fig:ablation_B3:grid}
\end{subfigure}
\caption{Histograms and fitted lognormal distributions of MSE\,$\times\,100$ across the nine conditions of each ablation, $N = 800$ trials per condition. \textbf{(a)} Ablation~BourginMLP (batch size $\times$ learning rate): the horizontal axis is clipped at the 99th percentile, and the upper tail of the $(B = 16, \alpha = 10^{-2})$ cell, where $7.4\%$ of the trials end above $1.5$, extends beyond the plotted range and flattens its fitted curve, as in Figure~\ref{fig:informed_training:target_family}. \textbf{(b)} Ablation~SparseMLP ($\varepsilon \times$ learning rate): the cells move to the right as $\varepsilon$ grows, and widen at $\varepsilon = 40$ (standard deviations of $0.11$ to $0.15$, compared with $0.06$ to $0.10$ at the two smaller values).}
\end{figure}

Figure~\ref{fig:ablation_B1:grid} shows the distributions of the nine cells of Ablation~BourginMLP, which overlap so much that no cell stands out, and Table~\ref{tab:ablation_B1:cell_means} gives their means and standard deviations. In Ablation~SparseMLP the cells separate as $\varepsilon$ grows (Figure~\ref{fig:ablation_B3:grid} and Table~\ref{tab:ablation_B3:cell_means}), although the cells of each row overlap.

\begin{table}[tb]
\centering
\caption{Mean (standard deviation) of MSE\,$\times\,100$ over the $N = 800$ trials of each cell of Ablation~BourginMLP, with batch size $B$ in rows and learning rate $\alpha$ in columns. The best cell is in bold.}
{\footnotesize
\begin{tabular}{lccc}
\toprule
\diagbox[width=4em,height=2.6em]{$B$}{$\alpha$} & $10^{-4}$ & $10^{-3}$ & $10^{-2}$ \\
\midrule
16 & 0.991 (0.114) & 1.008 (0.144) & 1.092 (0.867) \\
32 & 1.023 (0.121) & 1.009 (0.122) & \textbf{0.936} (0.107) \\
64 & 1.031 (0.121) & 1.018 (0.115) & 1.005 (0.127) \\
\bottomrule
\end{tabular}}
\label{tab:ablation_B1:cell_means}
\end{table}

\begin{table}[tb]
\centering
\caption{Mean (standard deviation) of MSE\,$\times\,100$ over the $N = 800$ trials of each cell of Ablation~SparseMLP, with the sparsity hyperparameter $\varepsilon$ in rows and learning rate $\alpha$ in columns. The best cell is in bold.}
{\footnotesize
\begin{tabular}{lccc}
\toprule
\diagbox[width=4em,height=2.6em]{$\varepsilon$}{$\alpha$} & $10^{-4}$ & $10^{-3}$ & $10^{-2}$ \\
\midrule
10 & 0.842 (0.062) & 0.826 (0.059) & \textbf{0.785} (0.067) \\
20 & 0.910 (0.057) & 0.901 (0.065) & 0.952 (0.100) \\
40 & 1.055 (0.114) & 1.070 (0.123) & 1.038 (0.151) \\
\bottomrule
\end{tabular}}
\label{tab:ablation_B3:cell_means}
\end{table}

\paragraph{Ablation~BourginMLP}
The two best cells by mean, $(B{=}32, \alpha{=}10^{-2})$ and $(B{=}16, \alpha{=}10^{-4})$, differ by $0.055$. From a single run per condition that pair is misranked with probability $36\%$ under both estimators, and with five runs per condition still with probability $30\%$. The small share of the hyperparameters in the ANOVA of Section~\ref{subsubsec:ablation_anova} does not protect against choosing the wrong cell. The pair is nevertheless separable from the same trials with a paired, rank-based comparison. $(B{=}32, \alpha{=}10^{-2})$ beats $(B{=}16, \alpha{=}10^{-4})$ on $62.5\%$ of the shared seeds, and the Hodges--Lehmann estimate of the paired difference, $-0.055$, has a bootstrap $95\%$ interval of $[-0.066, -0.044]$ that excludes zero.

\paragraph{Ablation~SparseMLP}
The two best cells of Ablation~SparseMLP, $(\varepsilon = 10, \alpha = 10^{-2})$ and $(\varepsilon = 10, \alpha = 10^{-3})$, differ by $0.041$. From a single run per condition the pair is misranked with probability $32\%$ under the Monte Carlo estimate and $31\%$ under the Bootstrap estimate. With five runs these become $18\%$ and $15\%$, as the better cell also has the wider spread ($\sigma = 0.067$ compared with $0.059$), so its best run improves faster as $N$ grows. The paired comparison separates them as well. The better cell wins on $70.6\%$ of the shared seeds, with a Hodges--Lehmann paired difference of $-0.043$ ($95\%$ interval $[-0.047, -0.037]$).

\subsubsection{Sequential ablation decisions}

\begin{figure}[tb]
\centering
\begin{subfigure}{0.49\textwidth}
  \centering
  \begin{tikzpicture}[
  treenode/.style={archblock, thin, minimum width=1.5cm, minimum height=0pt, inner sep=1.5pt,
                   fill=white},
  treebest/.style={treenode, thick, fill=gGreen!35},
  treestart/.style={treenode, thick, fill=gYellow!45},
  treeedge/.style={draw=gGrey, line width=0.5pt},
  treebestedge/.style={draw=gDarkGrey, line width=1pt}]
  \node[treestart, anchor=east] (n1) at (0.00,-4.200) {\textbf{Batch size}\\\textbf{16}};
  \node[treenode, anchor=west] (n2) at (0.34,-1.050) {\textbf{LR 0.0001}\\MC=29.1\,\%\\BS=21.4\,\%};
  \draw[treeedge] (n1.east) -| (0.18,-1.050) -- (n2.west);
  \node[treenode, anchor=west] (n3) at (2.34,0.000) {\textbf{Batch 16}\\MC=18.2\,\%\\BS=15.5\,\%};
  \draw[treeedge] (n2.east) -| (2.18,0.000) -- (n3.west);
  \node[treenode, anchor=west] (n4) at (2.34,-1.050) {\textbf{Batch 32}\\MC=5.7\,\%\\BS=3.1\,\%};
  \draw[treeedge] (n2.east) -| (2.18,-1.050) -- (n4.west);
  \node[treenode, anchor=west] (n5) at (2.34,-2.100) {\textbf{Batch 64}\\MC=5.2\,\%\\BS=2.7\,\%};
  \draw[treeedge] (n2.east) -| (2.18,-2.100) -- (n5.west);
  \node[treenode, anchor=west] (n6) at (0.34,-4.200) {\textbf{LR 0.001}\\MC=27.1\,\%\\BS=21.7\,\%};
  \draw[treeedge] (n1.east) -| (0.18,-4.200) -- (n6.west);
  \node[treenode, anchor=west] (n7) at (2.34,-3.150) {\textbf{Batch 16}\\MC=17.5\,\%\\BS=16.4\,\%};
  \draw[treeedge] (n6.east) -| (2.18,-3.150) -- (n7.west);
  \node[treenode, anchor=west] (n8) at (2.34,-4.200) {\textbf{Batch 32}\\MC=5.2\,\%\\BS=2.8\,\%};
  \draw[treeedge] (n6.east) -| (2.18,-4.200) -- (n8.west);
  \node[treenode, anchor=west] (n9) at (2.34,-5.250) {\textbf{Batch 64}\\MC=4.4\,\%\\BS=2.4\,\%};
  \draw[treeedge] (n6.east) -| (2.18,-5.250) -- (n9.west);
  \node[treebest, anchor=west] (n10) at (0.34,-7.350) {\textbf{LR 0.01}\\MC=43.8\,\%\\BS=57.0\,\%};
  \draw[treebestedge] (n1.east) -| (0.18,-7.350) -- (n10.west);
  \node[treenode, anchor=west] (n11) at (2.34,-6.300) {\textbf{Batch 16}\\MC=36.5\,\%\\BS=39.7\,\%};
  \draw[treeedge] (n10.east) -| (2.18,-6.300) -- (n11.west);
  \node[treebest, anchor=west] (n12) at (2.34,-7.350) {\textbf{Batch 32}\\MC=5.0\,\%\\BS=11.9\,\%};
  \draw[treebestedge] (n10.east) -| (2.18,-7.350) -- (n12.west);
  \node[treenode, anchor=west] (n13) at (2.34,-8.400) {\textbf{Batch 64}\\MC=2.3\,\%\\BS=5.4\,\%};
  \draw[treeedge] (n10.east) -| (2.18,-8.400) -- (n13.west);
\end{tikzpicture}
{}
  \subcaption{}
  \label{fig:ablation:tree_bourgin}
\end{subfigure}
\begin{subfigure}{0.49\textwidth}
  \centering
  \begin{tikzpicture}[
  treenode/.style={archblock, thin, minimum width=1.5cm, minimum height=0pt, inner sep=1.5pt,
                   fill=white},
  treebest/.style={treenode, thick, fill=gGreen!35},
  treestart/.style={treenode, thick, fill=gYellow!45},
  treeedge/.style={draw=gGrey, line width=0.5pt},
  treebestedge/.style={draw=gDarkGrey, line width=1pt}]
  \node[treestart, anchor=east] (n1) at (0.00,-4.200) {\textbf{Sparsity $\varepsilon$}\\\textbf{20}};
  \node[treenode, anchor=west] (n2) at (0.34,-1.050) {\textbf{LR 0.0001}\\MC=33.6\,\%\\BS=33.4\,\%};
  \draw[treeedge] (n1.east) -| (0.18,-1.050) -- (n2.west);
  \node[treenode, anchor=west] (n3) at (2.34,0.000) {\textbf{$\varepsilon$ 10}\\MC=21.7\,\%\\BS=21.5\,\%};
  \draw[treeedge] (n2.east) -| (2.18,0.000) -- (n3.west);
  \node[treenode, anchor=west] (n4) at (2.34,-1.050) {\textbf{$\varepsilon$ 20}\\MC=11.2\,\%\\BS=11.2\,\%};
  \draw[treeedge] (n2.east) -| (2.18,-1.050) -- (n4.west);
  \node[treenode, anchor=west] (n5) at (2.34,-2.100) {\textbf{$\varepsilon$ 40}\\MC=0.7\,\%\\BS=0.6\,\%};
  \draw[treeedge] (n2.east) -| (2.18,-2.100) -- (n5.west);
  \node[treenode, anchor=west] (n6) at (0.34,-4.200) {\textbf{LR 0.001}\\MC=43.0\,\%\\BS=43.1\,\%};
  \draw[treeedge] (n1.east) -| (0.18,-4.200) -- (n6.west);
  \node[treenode, anchor=west] (n7) at (2.34,-3.150) {\textbf{$\varepsilon$ 10}\\MC=28.1\,\%\\BS=28.7\,\%};
  \draw[treeedge] (n6.east) -| (2.18,-3.150) -- (n7.west);
  \node[treenode, anchor=west] (n8) at (2.34,-4.200) {\textbf{$\varepsilon$ 20}\\MC=14.3\,\%\\BS=13.9\,\%};
  \draw[treeedge] (n6.east) -| (2.18,-4.200) -- (n8.west);
  \node[treenode, anchor=west] (n9) at (2.34,-5.250) {\textbf{$\varepsilon$ 40}\\MC=0.6\,\%\\BS=0.5\,\%};
  \draw[treeedge] (n6.east) -| (2.18,-5.250) -- (n9.west);
  \node[treebest, anchor=west] (n10) at (0.34,-7.350) {\textbf{LR 0.01}\\MC=23.4\,\%\\BS=23.5\,\%};
  \draw[treebestedge] (n1.east) -| (0.18,-7.350) -- (n10.west);
  \node[treebest, anchor=west] (n11) at (2.34,-6.300) {\textbf{$\varepsilon$ 10}\\MC=17.2\,\%\\BS=18.1\,\%};
  \draw[treebestedge] (n10.east) -| (2.18,-6.300) -- (n11.west);
  \node[treenode, anchor=west] (n12) at (2.34,-7.350) {\textbf{$\varepsilon$ 20}\\MC=5.3\,\%\\BS=4.6\,\%};
  \draw[treeedge] (n10.east) -| (2.18,-7.350) -- (n12.west);
  \node[treenode, anchor=west] (n13) at (2.34,-8.400) {\textbf{$\varepsilon$ 40}\\MC=0.9\,\%\\BS=0.7\,\%};
  \draw[treeedge] (n10.east) -| (2.18,-8.400) -- (n13.west);
\end{tikzpicture}
{}
  \subcaption{}
  \label{fig:ablation:tree_sparse}
\end{subfigure}
\caption{Paths of a sequential ablation with one run per cell. Starting from a fixed value of one hyperparameter (yellow), the other hyperparameter is chosen, and then the starting hyperparameter is chosen again. Each node gives the percentage of simulated paths that pass through it, estimated by Monte Carlo (MC) and Bootstrap (BS) resampling ($4 \times 10^{4}$ paths each), and the green route leads to the cell with the best mean. \textbf{(a)} Ablation~BourginMLP, starting from $B = 16$. \textbf{(b)} Ablation~SparseMLP, starting from $\varepsilon = 20$.}
\label{fig:ablation:trees}
\end{figure}
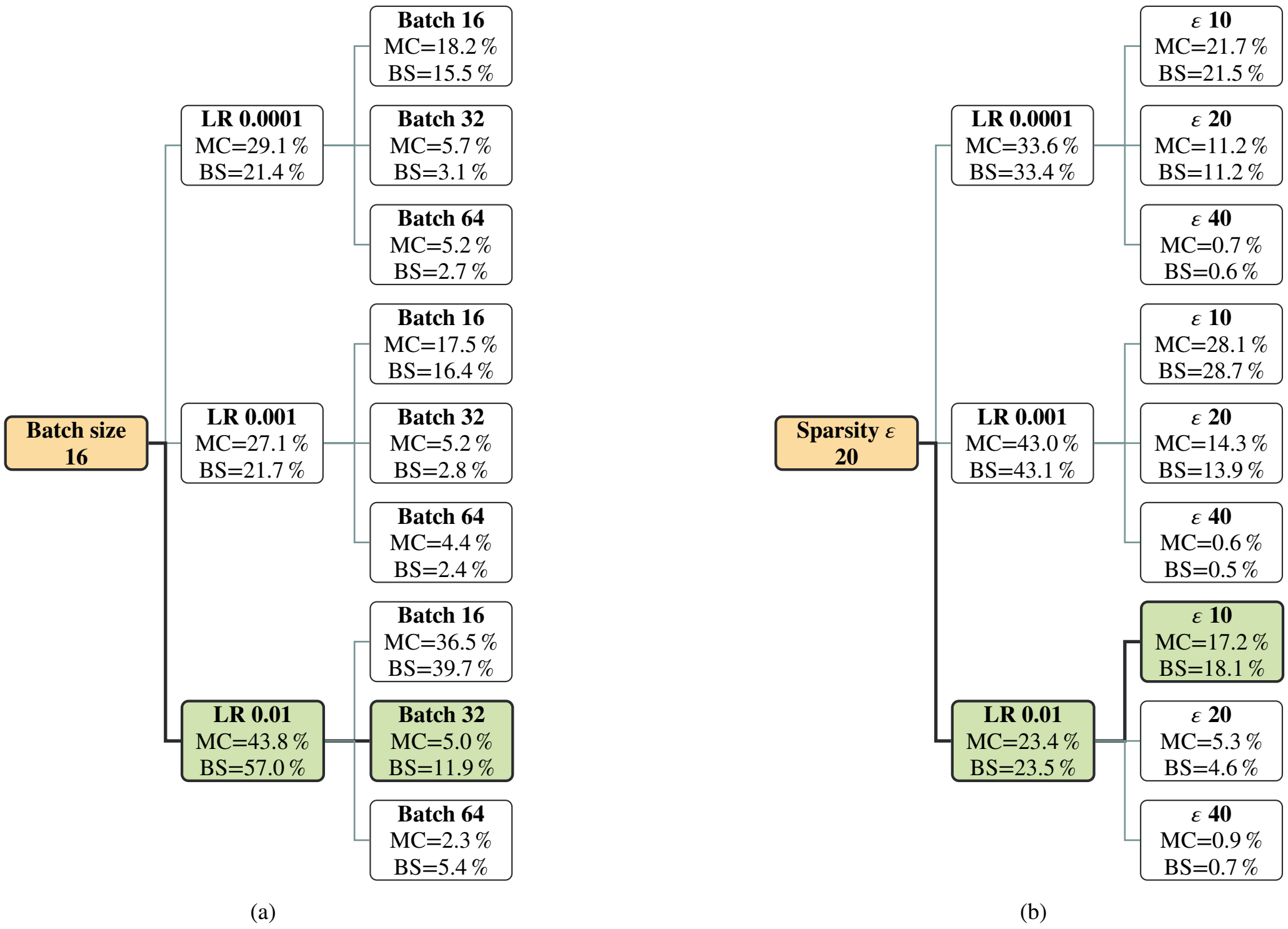

A typical ablation study fixes one hyperparameter, chooses the best level of another, and then returns to the first. To quantify the risk of this greedy procedure, it was simulated with one sampled run per cell from each of the six possible starting levels, using Monte Carlo and Bootstrap resampling, as in \citet{heredia2026variance}. Figure~\ref{fig:ablation:trees} shows the simulated paths from one starting level of each ablation, and Table~\ref{tab:ablation:reach} gives the probability of ending at the cell with the best mean from each start.

\begin{table}[tb]
\centering
\caption{Probability (\%) of reaching the cell with the best mean in a one-pass sequential ablation with one run per cell, from each starting level, estimated by Monte Carlo (MC) and Bootstrap (Boot.) resampling ($4 \times 10^{4}$ paths each).}
{\footnotesize
\begin{tabular}{lcc@{\hspace{2em}}lcc}
\toprule
\multicolumn{3}{c}{\textbf{Ablation~BourginMLP}} & \multicolumn{3}{c}{\textbf{Ablation~SparseMLP}} \\
Start & MC & Boot. & Start & MC & Boot. \\
\midrule
$B = 16$ & 5.0 & 11.9 & $\varepsilon = 10$ & 55.1 & 58.0 \\
$B = 32$ & 27.7 & 26.4 & $\varepsilon = 20$ & 17.2 & 18.1 \\
$B = 64$ & 10.4 & 10.6 & $\varepsilon = 40$ & 34.7 & 36.3 \\
$\alpha = 10^{-4}$ & 11.5 & 11.6 & $\alpha = 10^{-4}$ & 43.1 & 44.7 \\
$\alpha = 10^{-3}$ & 12.9 & 13.0 & $\alpha = 10^{-3}$ & 43.1 & 45.0 \\
$\alpha = 10^{-2}$ & 27.7 & 26.4 & $\alpha = 10^{-2}$ & 55.1 & 58.0 \\
\bottomrule
\end{tabular}}
\label{tab:ablation:reach}
\end{table}

On Ablation~SparseMLP a single-run search reaches the optimum $(\varepsilon = 10, \alpha = 10^{-2})$ in $41$ to $43\%$ of the paths on average over the six starts, and the probability depends on where the search begins, from $17$ to $18\%$ starting at $\varepsilon = 20$ to $55$ to $58\%$ starting at $\varepsilon = 10$ or at $\alpha = 10^{-2}$. On the means of the $800$ trials the search reaches the optimum from five of the six starting levels, and more trials per cell close most of the gap ($63\%$ of the paths at $N = 5$ and $80\%$ at $N = 100$, under both estimators). The exception is a start at $\varepsilon = 20$, where $\alpha = 10^{-2}$ is the worst learning rate, and the search settles on $(\varepsilon = 10, \alpha = 10^{-3})$.

On Ablation~BourginMLP a single-run search reaches the optimum $(B{=}32, \alpha = 10^{-2})$ in only $16$ to $17\%$ of the paths on average. Here the structure of the grid limits the search as much as the single run does. On the means it reaches the optimum from three of the six starting levels, and more trials help slowly ($25$ to $29\%$ of the paths at $N = 5$, $41$ to $47\%$ at $N = 20$ and $54\%$ at $N = 100$). On the means, the searches that start at $B = 16$ or at either of the two smaller learning rates settle on $(B{=}16, \alpha{=}10^{-4})$, as at $B = 16$ the largest learning rate has the worst mean of the grid, and they never visit the optimum. From the start at $B = 16$ the two estimators differ ($5$ and $12\%$), as those paths go through the cell $(B{=}16, \alpha{=}10^{-2})$, whose lognormal fit does not validate (Section~\ref{subsec:informed_training}), and the Bootstrap value is the one to rely on.

\subsubsection{Main effects and interactions}
\label{subsubsec:ablation_anova}

Table~\ref{tab:ablation_B1:anova} reports the ANOVA decomposition of Ablation~BourginMLP. The grid is nearly flat compared with the seed spread. The nine cell means lie between $0.936$ and $1.092$, a range close to the seed standard deviation of a single cell ($0.11$ to $0.14$ in all cells but one), and the residual seed variance carries $98.5\%$ of the total sum of squares, with $1.2\%$ for the interaction, $0.3\%$ for batch size and $0.003\%$ for the learning rate. The learning-rate share can be misleading. The learning-rate effect reverses sign across batch sizes. At $B = 32$ the largest learning rate gives the best cell of the grid ($0.936$, compared with $1.023$ at $\alpha = 10^{-4}$), at $B = 16$ it gives the worst ($1.092$), and the marginal learning-rate means nearly cancel ($1.011$ to $1.015$). The $0.003\%$ reflects that cancellation, not an absent effect. The worst cell owes its mean to the heavy upper tail described in Section~\ref{subsec:informed_training}, with a maximum of $8.9$, whereas its median ($0.882$) is the lowest of the grid.

\begin{table}[tb]
\centering
\caption{Two-way fixed-effects ANOVA decomposition of the Ablation~BourginMLP grid (type-III SS, sum-to-zero contrasts), read descriptively (Section~\ref{methodology:statistics}). Percentages are shares of the total sum of squares ($\eta^2$). $F$ statistics are given for completeness, with their degrees of freedom (df) and $p$-values.}
{\footnotesize
\begin{tabular}{lcccc}
\toprule
\textbf{Predictor} & \textbf{$\eta^2$ (\%)} & df & $F$ & $p$ \\
\midrule
batch size ($B$)             & 0.30  & 2 & 10.9 & $<0.001$ \\
learning rate ($\alpha$)     & 0.003 & 2 & 0.1 & 0.890 \\
$B \times \alpha$ interaction & 1.20  & 4 & 21.9 & $<0.001$ \\
residual (init and order seed)  & \textbf{98.50} & 7{,}191 & -- & -- \\
\bottomrule
\end{tabular}}
\label{tab:ablation_B1:anova}
\end{table}

Ablation~SparseMLP has a clear main effect (Table~\ref{tab:ablation_B3:anova}). The sparsity hyperparameter carries $50.3\%$ of the total sum of squares, as much as the residual seed variance ($47.4\%$), and the mean MSE\,$\times\,100$ rises with $\varepsilon$ at each learning rate, from $0.785$--$0.842$ at $\varepsilon = 10$ to $1.038$--$1.070$ at $\varepsilon = 40$. The learning rate ($0.1\%$) and the interaction ($2.1\%$) are small, although the interaction is a rank crossing. The largest learning rate is the best one at $\varepsilon = 10$ ($0.785$) and at $\varepsilon = 40$ ($1.038$), and the worst one at $\varepsilon = 20$ ($0.952$, compared with $0.901$ at $\alpha = 10^{-3}$).

\begin{table}[tb]
\centering
\caption{Two-way fixed-effects ANOVA decomposition of the Ablation~SparseMLP grid, with the same conventions as Table~\ref{tab:ablation_B1:anova}.}
{\footnotesize
\begin{tabular}{lcccc}
\toprule
\textbf{Predictor} & \textbf{$\eta^2$ (\%)} & df & $F$ & $p$ \\
\midrule
sparsity ($\varepsilon$)                    & \textbf{50.34} & 2 & 3815 & $<0.001$ \\
learning rate ($\alpha$)               & 0.11 & 2 & 8.0 & $<0.001$ \\
interaction ($\varepsilon \times \alpha$) & 2.11 & 4 & 80.0 & $<0.001$ \\
residual (init and order seed)            & 47.44  & 7{,}191 & -- & -- \\
\bottomrule
\end{tabular}}
\label{tab:ablation_B3:anova}
\end{table}

To check that the decomposition of Ablation~BourginMLP does not depend on the levels chosen, one additional learning-rate level was trained at the log-midpoint of the two smaller ones, $\alpha = 3.16 \times 10^{-4}$, at the same $N = 800$ per cell. Replacing the $\alpha = 10^{-2}$ column with it gives a $3 \times 3$ grid of the same size and the same picture, with $98.1\%$ of the sum of squares in the residual seed variance, $0.8\%$ for batch size, $0.1\%$ for the learning rate and $1.0\%$ for the interaction. The shares barely change with the scale either. With the logarithm of the MSE, the residual keeps $97.5\%$ in Ablation~BourginMLP, and $\varepsilon$ keeps $52.1\%$ in Ablation~SparseMLP. In the fragile configuration the same grids are dominated by divergent cells, and their decomposition changes accordingly (Section~\ref{subsec:fragile_configuration}).

\begin{figure}[tb]
\centering
\begin{subfigure}{0.49\textwidth}
  \centering
  \includegraphics[width=1\textwidth]{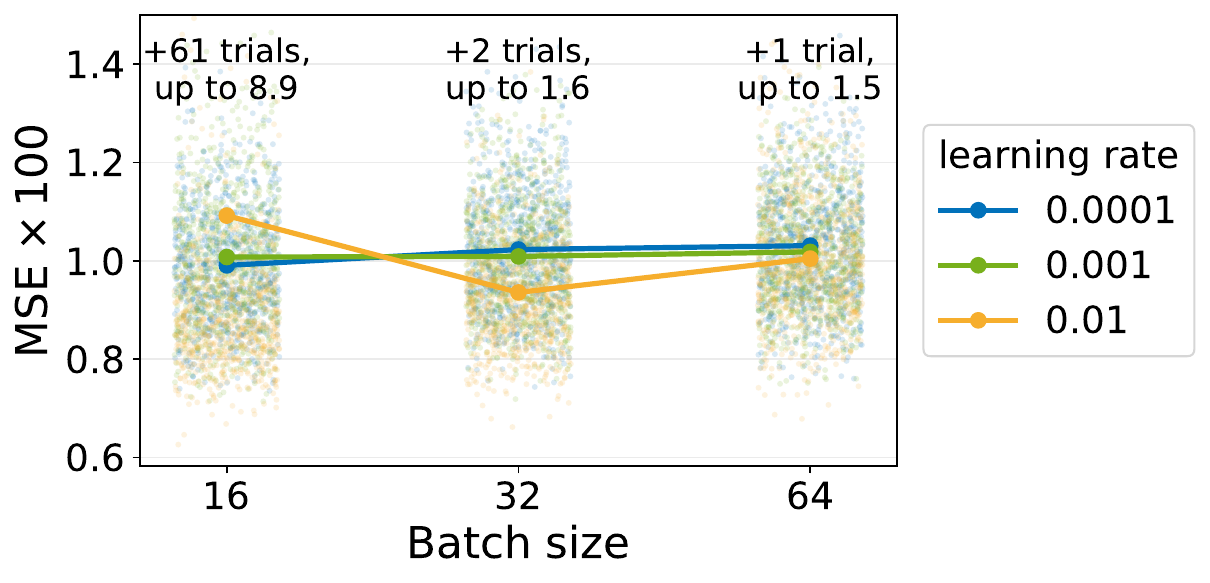}
  \subcaption{}
  \label{fig:ablation:interaction_plot_A}
\end{subfigure}
\begin{subfigure}{0.49\textwidth}
  \centering
  \includegraphics[width=1\textwidth]{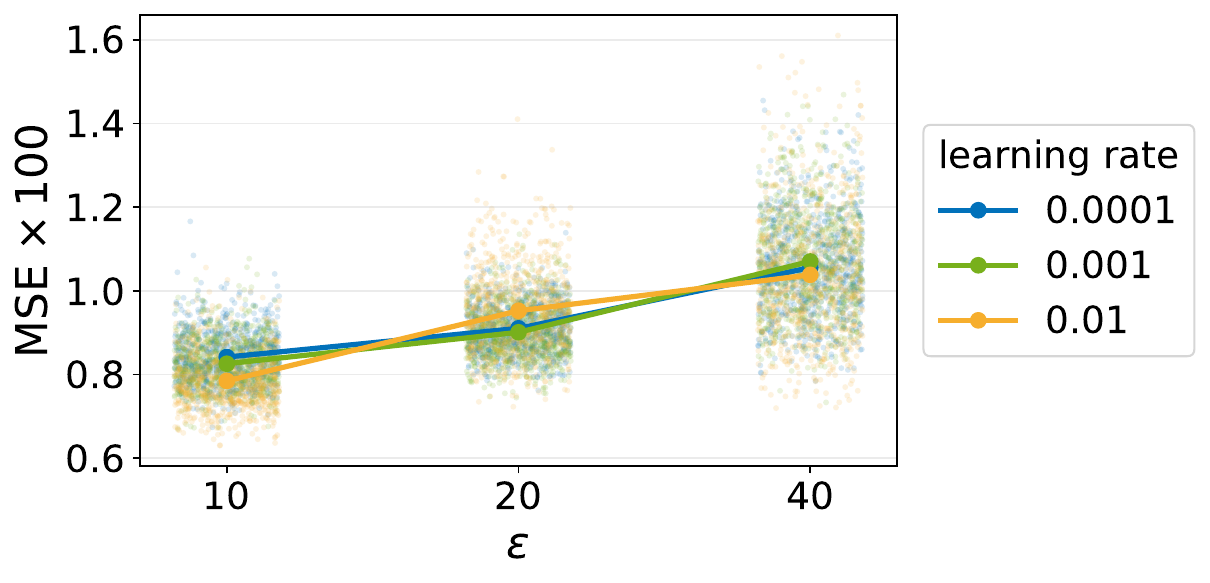}
  \subcaption{}
  \label{fig:ablation:interaction_plot_B}
\end{subfigure}
\caption{ANOVA interaction plots for the two ablations. \textbf{(a)} Ablation~BourginMLP: the lines of the two smaller learning rates are nearly flat, and the $\alpha = 10^{-2}$ line crosses them, from the worst cell at $B = 16$ to the best at $B = 32$, which is why the marginal learning-rate effect in Table~\ref{tab:ablation_B1:anova} nearly cancels. The vertical axis ends at $1.5$, and the $64$ trials above it, $59$ of them from the $(B = 16, \alpha = 10^{-2})$ cell, are counted at the top. \textbf{(b)} Ablation~SparseMLP: the three lines rise together with $\varepsilon$, the visual signature of a dominant main effect, and the $\alpha = 10^{-2}$ line is the lowest at $\varepsilon = 10$ and $\varepsilon = 40$ and the highest at $\varepsilon = 20$, the small rank crossing behind the $2.1\%$ interaction. Faint points are the individual $N = 800$ trials of each cell, jittered horizontally; the thick lines join the cell means.}
\label{fig:ablation:interaction_plots}
\end{figure}

Figure~\ref{fig:ablation:interaction_plots} shows the classic ANOVA interaction plot for both ablations, with the per-condition mean MSE\,$\times\,100$ as a function of the first factor and one line per level of the second. Non-parallel lines indicate interaction.

\subsubsection{Synthesis: two ablations, two sources of error}

Both ablations are two-way studies on the same dataset, with the same metric and the same trial protocol, and a single run misleads them for different reasons. In Ablation~SparseMLP one factor carries as much of the variance as the seed, and a single run fails mainly because the two best cells are close compared with the seed spread, which more trials largely fix. In Ablation~BourginMLP the hyperparameters carry less than $2\%$ of the variance (Table~\ref{tab:ablation_B1:anova}), and the cell that a single run favors most often is the one with the worst mean, while a rank crossing in the largest learning rate keeps half of the greedy searches away from the optimum even on the means. Which situation a grid falls into cannot be assumed in advance, and the variance shares cannot be interpreted independently of the grid and of the distribution of each cell. In this way, the caution of the previous study about drawing conclusions from ablation studies when interactions and a low intraclass correlation are present also holds here, and two practical points can be added. Close cells are better compared over several trials per cell and with paired statistics over shared seeds, and the distribution of each cell is worth checking before a single summary represents it. The next subsection examines a related question one level down, as the seed variance within a single cell itself divides between initialization and data order in proportions that depend on the model.
\FloatBarrier

\subsection{Sources of variance}
\label{subsec:sources}

This subsection looks at where the uncertainty of a reported value comes from, first inside the seed variance and then beyond it, in the choice of the test problems and of the data split.

\subsubsection{Initialization, data order and their interaction}
\label{subsec:variance_decomposition}
The variance-aware approach of \citet{heredia2026variance} treats the within-condition variance as a single random component, sampled once per training run via the global RNG. In a standard PyTorch pipeline that single seed drives two factors at once, weight initialization and data order, in proportions the user cannot inspect. Decoupling them into two disjoint RNG streams (Section~\ref{methodology:decomposition}) gives the marginal contribution of each factor and, with it, the interaction that the single-stream protocol cannot estimate. The analyses of this section are illustrative. They show what lies behind the seed variance, and they are not proposed as a step that each study has to repeat.

The tree-based models in the pool (PsychForest and BEAST-GB) have no data-order axis (Section~\ref{methodology:data_generation}). The bagging and subsample randomization of these models is a single one-shot draw at fit time, and would call for a separate decomposition design (e.g., \texttt{bagging\_state} $\times$ \texttt{subsample\_state}), which we leave to future work. For this reason, this subsection considers the four neural models.

\begin{table}[tb]
\centering
\caption{Random-effects variance components of the $35 \times 35$ factorial per neural model, expressed as percentages of the total variance of MSE\,$\times\,100$ on the canonical 60-problem test split (expected-mean-squares estimates; the within-cell error variance is zero by determinism). Bracketed ranges are bootstrap $95\%$ CIs (Section~\ref{methodology:decomposition}). The observed-grid SS shares ($\eta^2$) differ by at most $0.4$ points (\ref{sec:Appendix:decomposition_identity}). For SparseMLP the init axis jointly samples the connectivity mask and the weights (Section~\ref{methodology:models}).}
{\footnotesize
\begin{tabular}{lcccc}
\toprule
\textbf{Model} & \textbf{Init (\%)} & \textbf{Order (\%)} & \textbf{Interaction (\%)} & $N$ cells \\
\midrule
BourginMLP     & 43.2 [29--57] & 45.4 [32--59] & 11.4 [9--15] & 1{,}225 \\
LinearLogistic & \textbf{96.1} [93--98] & 3.6 [2.1--6.2] & 0.2 [0.17--0.35] & 1{,}225 \\
ContextDepNet  & \textbf{85.5} [75--92] & 8.2 [4--16] & 6.3 [4--11] & 1{,}225 \\
SparseMLP      & 54.5 [42--67] & 38.5 [26--51] & 7.0 [5--9] & 1{,}225 \\
\bottomrule
\end{tabular}}
\label{tab:variance_decomposition:per_model}
\end{table}

\begin{figure}[tb]
\centering
\includegraphics[width=0.95\textwidth]{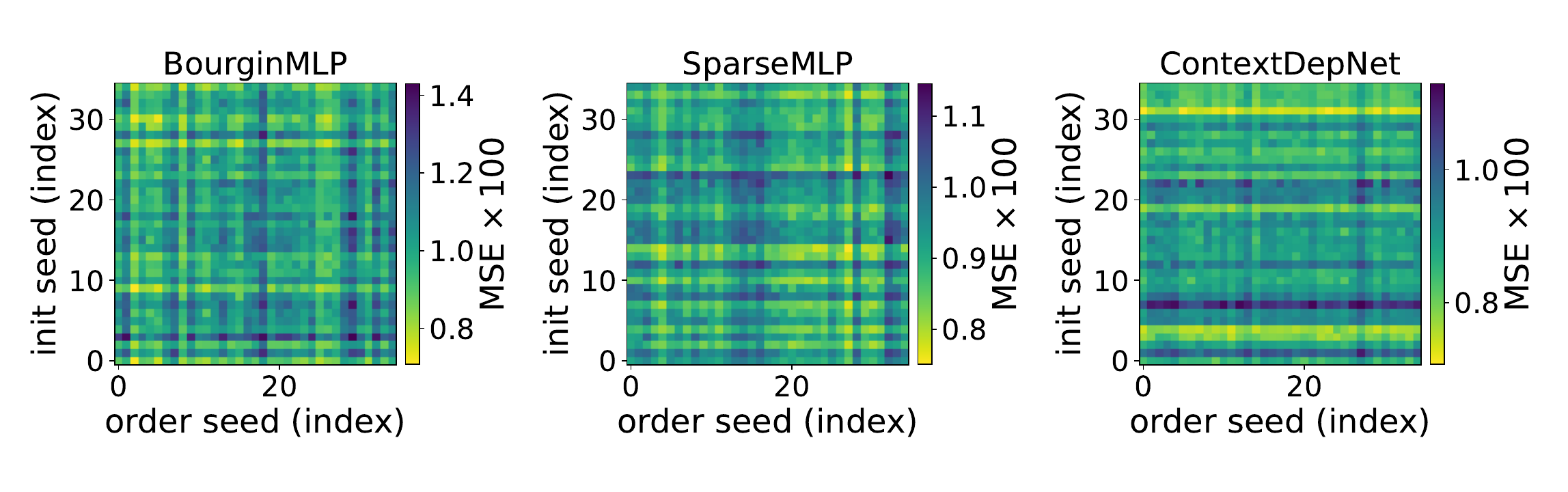}
\caption{The $35 \times 35$ init $\times$ order grids of MSE\,$\times\,100$, with initialization seeds in rows and order seeds in columns. Note that the metric is lower-is-better, so bright cells are favorable trials and dark cells unfavorable ones, and that the color scale differs between panels. The quantitative shares are in Table~\ref{tab:variance_decomposition:per_model}. \textbf{Left:} BourginMLP, where initialization and data order contribute equally and the grid shows both horizontal and vertical stripes. \textbf{Middle:} SparseMLP, the same pattern with stronger horizontal stripes, which reflects the larger effect of the initialization. \textbf{Right:} ContextDepNet, where the initialization dominates and the grid organizes into horizontal stripes, so the outcome is set by the initialization seed almost regardless of the data order.}
\label{fig:variance_decomposition:heatmaps}
\end{figure}

Table~\ref{tab:variance_decomposition:per_model} reports the decomposition per model, computed as described in Section~\ref{methodology:decomposition}, and Figure~\ref{fig:variance_decomposition:heatmaps} shows the grids of three of them. How the seed variance divides between the two factors depends on the architecture, and the division corresponds to different practical advice on the relevance of the order factor.

As shown in Table~\ref{tab:variance_decomposition:per_model}, in LinearLogistic and ContextDepNet the initialization seed sets most of the outcome, with $96.1\%$ and $85.5\%$ of the variance. In BourginMLP the data order carries as much of the variance as the initialization ($45.4\%$ and $43.2\%$), and in SparseMLP, whose initialization axis also draws the connectivity mask, the order still reaches $38.5\%$. In Figure~\ref{fig:variance_decomposition:heatmaps}, the horizontal stripes of ContextDepNet show the weight of the initialization, and the combination of horizontal and vertical stripes in BourginMLP and SparseMLP shows that both factors contribute. The interaction is the smallest of the three components in all four models, between $0.2\%$ and $11.4\%$, so the effects of the two seeds are mostly additive in these models. Where an interaction matters, as in the rank crossings of the ablations (Section~\ref{subsubsec:ablation_anova}), the effect of each factor cannot be studied one at a time. The fragile configuration gives a very different picture for BourginMLP, with $70\%$ of the variance in the interaction, but which pairs of seeds carry that share changes with the arithmetic path (Section~\ref{subsec:fragile_configuration}).

As observed in Table~\ref{tab:variance_decomposition:per_model} and, qualitatively, in Figure~\ref{fig:variance_decomposition:heatmaps}, the split of the seed variance between initialization and data order is not a universal property of neural training pipelines on this benchmark. It is an empirical property of the model and the dataset, and these four models give no way to anticipate it from the architecture. This extends the conclusion of the previous study~\citep{heredia2026variance} about within-condition variance to a second axis, as the share of each factor of the global RNG state is also model-dependent. The decoupling shows which of two situations each model is in. Where the initialization dominates, as in LinearLogistic and ContextDepNet here, nothing changes. Reporting $N$ initialization seeds is an accurate description of what was varied, and the order stream can be left on the global state. Where the data order carries a comparable share, as in BourginMLP and SparseMLP, the total seed variance is still measured correctly, but labeling it \emph{initialization} variance is an unverified attribution. In BourginMLP more than half of that variance comes from the data order and the interaction, and the effect of the initialization alone can only be stated after separating the streams. Measuring the split once requires the two-line change of Section~\ref{methodology:decomposition} and one factorial grid per model, which is practical only where training is cheap, as it is here. A grid of $10 \times 10$ can only screen for the situation, as the central $95\%$ of its estimates of the BourginMLP order share over random subsets of seeds ranges from $22$ to $68\%$, compared with $33$ to $57\%$ at $20 \times 20$.

A caveat on Table~\ref{tab:variance_decomposition:per_model} is that the percentages refer to each model's own total variance, not to a shared scale. The totals differ by a factor of up to $3.6$, from $0.0040$ for LinearLogistic to $0.0146$ for BourginMLP (in squared MSE\,$\times\,100$ units). In absolute terms, the order component of BourginMLP alone ($0.0066$) is larger than the whole seed variance of LinearLogistic. The cross-model comparison should be made on the variance side and not on the percentage side.

Slicing the factorial reproduces exactly what the single-stream protocol reports, as it samples the paired diagonal, where $\text{init}_i$ is used together with $\text{order}_i$. Its cells are independent draws from the joint distribution, and its expected variance equals the total variance of the full factorial. As a result, it measures the total seed variance correctly, and nothing in this manuscript suggests otherwise. It cannot, however, attribute that variance, and the slices show why. For BourginMLP the init-only spread, with one order seed held fixed, is $\sigma = 0.088$, and the order-only spread is $\sigma = 0.090$, both below the $\sigma = 0.119$ of the full grid, as each slice leaves out the main effect of the axis held fixed. No single slice is representative either. The init-only spread ranges from $0.059$ to $0.121$ depending on which order seed happens to be held fixed. Varying the initialization over a fixed data order gives one point in that range, with no way of knowing where in it the result falls. The full breakdown is given in \ref{sec:Appendix:decomposition_identity}.

\subsubsection{Test sampling and data splits}
\label{subsec:variance_sources}
The within-condition (training-seed) variance studied in the previous subsections is not the only source of uncertainty on a 60-problem test set. The test set is itself a sample of problems, and the reported MSE would change under a different sample. The two sources are placed on the same scale for the six models of the pool. $\sigma_{\text{seed}}$ is the standard deviation of the aggregate MSE\,$\times\,100$ across the $N = 800$ training seeds of the main run, at the fixed canonical test split. $\sigma_{\text{test}}$ uses per-problem errors recorded for the first $50$ shared seeds. The errors were first averaged over the $50$ seeds, and the resulting 60-problem profile was resampled with replacement at the problem level ($2 \times 10^4$ resamples), which keeps the five blocks of a problem together. Table~\ref{tab:variance_sources:seed_vs_test} reports both. Test sampling is the larger source for all six models. For the tree models (BEAST-GB, PsychForest) it dominates by an order of magnitude. Their training-seed spread is negligible, and the uncertainty in their reported number comes almost entirely from which $60$ problems are in the test set. For the networks it is larger by a factor of $1.2$ (BourginMLP) to $2.7$ (LinearLogistic), so the seed is a substantial but secondary source. In the fragile configuration BourginMLP was the exception, with a training-seed spread of $0.480$, $3.6$ times its test-sampling spread, as a result of its heavy upper tail (Section~\ref{subsec:fragile_configuration}).

\begin{table}[tb]
\centering
\caption{Training-seed variance ($\sigma_{\text{seed}}$, across training seeds at the fixed test split) versus test-sampling variance ($\sigma_{\text{test}}$, bootstrap over the 60 test problems of the seed-averaged per-problem errors), in MSE\,$\times\,100$. Ratios are computed from unrounded values.}
{\footnotesize
\begin{tabular}{lccl}
\toprule
\textbf{Model} & $\sigma_{\text{seed}}$ & $\sigma_{\text{test}}$ & \textbf{Dominant source} \\
\midrule
BEAST-GB       & 0.007 & 0.094 & test sampling ($13.7\times$) \\
PsychForest    & 0.013 & 0.127 & test sampling ($10.1\times$) \\
LinearLogistic & 0.067 & 0.183 & test sampling ($2.7\times$) \\
SparseMLP      & 0.065 & 0.138 & test sampling ($2.1\times$) \\
ContextDepNet  & 0.071 & 0.137 & test sampling ($1.9\times$) \\
BourginMLP     & 0.122 & 0.148 & test sampling ($1.2\times$) \\
\bottomrule
\end{tabular}}
\label{tab:variance_sources:seed_vs_test}
\end{table}

The training-seed variance is also not spread evenly across the test problems. In the four networks the ten most variable problems account for $77$ to $90\%$ of the summed across-seed variance of the 60 problems, and for $80$ to $91\%$ of the variance of the aggregate MSE, which also counts how the errors of different problems vary together. In BourginMLP, the five most variable problems alone account for $52\%$ of the summed variance. These estimates come from $50$ seeds. They carry sampling error and should be considered a concentration pattern and not precise shares. The concentration seems to be associated with how close the two options are and with how badly the problem is predicted. In each network the ten most variable problems have a smaller median absolute difference in expected value between the two options than the ten most stable ones ($1.4$ to $2.9$, compared with $2.6$ to $5.5$), and the across-seed variance of a problem grows with its mean error (Spearman $\rho$ from $0.83$ to $0.91$). These are descriptive contrasts on groups selected on the outcome itself, without a test of the difference. For this reason, they are offered as a pattern worth following up and not as an established relation.

Re-drawing the train/test split combines the test sampling above with a change in the training data. Repartitioning the $268$ problems of the feature set (the canonical pool minus problems 13 and 20, Section~\ref{methodology:dataset}) into $20$ random splits of $60$ test problems each, retraining once per split at a fixed initialization seed and reading each network at the fixed epoch of its configuration (the cross-validation of Section~\ref{methodology:data_generation} on the canonical training problems, which is not repeated for each split), gives a split-induced standard deviation of $\sigma_{\text{split}} = 0.09$ for BEAST-GB, $0.11$ for PsychForest and $0.11$ to $0.14$ for the four networks in MSE\,$\times\,100$. The canonical test set also appears harder than a random one for most models, as the mean over the re-partitions is $0.74$ to $0.79$ for the networks (canonical $0.90$ to $1.01$) and $0.71$ for PsychForest (canonical $0.77$), whereas BEAST-GB barely changes ($0.56$ and $0.57$). The practical message is that the training-seed variance emphasized in this paper is one of several sources of uncertainty, and on this benchmark not the largest one. The two answer different questions. The seed variance decides whether a result on the fixed CPC18 test set can be reproduced, and the test sampling how far that result carries to other problems. In the terms of Section~\ref{sec:introduction}, the first is a question of conclusion validity and the second one of external validity. These analyses illustrate what can affect a reported value and are not a step that each study needs to repeat. They do suggest caution before assuming that the seed is always the relevant axis.
\FloatBarrier

\subsection{Replication across machines}
\label{subsec:cross_machine}
The results reported so far come from a single arithmetic path. This subsection examines which of the numbers reported here another group should expect to reproduce if it re-runs the released code with the same seeds and the same library versions on its own hardware, and how large a difference has to be before it can be attributed to the models and not to the environment. As described in Section~\ref{methodology:reproducibility}, two machines produce bit-identical results when they share the same arithmetic path. The two machines of this study that produced the stable-configuration data share the reference path, and their trials agree exactly (Section~\ref{methodology:decomposition}). The question was examined at two scales. For the stable configuration, two other arithmetic paths were forced on one machine, with the \texttt{AVX2} kernels and with the non-vectorized \texttt{DEFAULT} tier. For the fragile configuration, six conditions were re-trained on six additional machines, a fingerprint probe extended the coverage to $71$ public cloud sessions, and both ablation grids were re-trained on the one processor the probe flagged as distinct, an AMD Zen 2. The design, the machine inventory and the detailed results are given in \ref{sec:Appendix:cross_machine}.

In the stable configuration the four networks give the same result on the three paths. Each of the $800$ trials of the main run agrees with the reference to within $4 \times 10^{-6}$ in MSE\,$\times\,100$, the ranks of the trials are unchanged (Spearman $1.000$), and so are $P_{10}$ and the mean. The full $35 \times 35$ grid of BourginMLP is also reproduced on the \texttt{AVX2} path (Section~\ref{methodology:decomposition}). The agreement includes the \texttt{DEFAULT} tier, where in the fragile configuration the same seed produced different initial weights (\ref{sec:Appendix:cross_machine}), which is consistent with the default initialization drawing its weights from a uniform distribution. On the paths tested, then, the shared-seed matrices of Section~\ref{subsec:replication_comparison} and the decomposition of Section~\ref{subsec:variance_decomposition} do not depend on the machine.

In the fragile configuration, with the software stack pinned, individual results do not always transfer. A specific trial value is bit-reproducible only within the same arithmetic path, except for BEAST-GB, which is bit-identical everywhere. For BourginMLP, the only sensitive architecture among the six conditions re-trained, about $45\%$ of the closest seed pairs invert from one path to another. Distributional results do transfer. The center, spread and shape of the distribution show no detectable change across four other arithmetic paths, and $P_{10}$ generally moves by less than the seed-sampling noise. The variance shares, reliability coefficients and misranking probabilities of that configuration are also reproduced on data trained on other hardware with the same seeds. The exceptions are three entries at the resolution limit: the extreme upper percentiles, the best run, which moves by several percent and usually comes from a different seed, and the smallest ablation effect. In that configuration the per-seed results are path-conditional for BourginMLP, whereas the distribution-level conclusions are not. In both configurations, on this benchmark, the seed budget and the test problems, and not the machine, limit the resolution of a comparison.
\FloatBarrier

\subsection{A fragile configuration}
\label{subsec:fragile_configuration}
The fragile configuration of Section~\ref{methodology:data_generation} differs from the stable one in the initialization of the networks and in the epoch that is read. Running it through the same experiments shows whether the tools of this study flag a configuration with a pipeline problem, and which of the conclusions of the previous subsections depend on it. Its symptoms concentrate in BourginMLP, and three checks of this study flag them.

In the fragile configuration $7.1\%$ of the $800$ BourginMLP trials of the main run end above $1.5$, the standard deviation is $0.480$ and the kurtosis $32$, whereas the median ($0.902$) is almost the same as with the default initialization read in the same way ($0.901$). A report of the median would not show the problem, but three checks do. The fitted $P_{10}$ is reached by $0.25\%$ of the trials, instead of the nominal $10\%$ (Section~\ref{subsec:informed_training}). The two resampling estimators separate, with $P(\mathrm{swap}\,|\,N{=}1)$ against PsychForest at $0.71$ under a Gaussian Monte Carlo, $0.79$ under a lognormal one and $0.92$ under the Bootstrap (Section~\ref{methodology:simulations}). Finally, the decomposition assigns $70\%$ of the variance to the interaction (Section~\ref{subsec:variance_decomposition}). The trials of the tail had not failed but stopped on a plateau. Re-training the $800$ trials from the same seeds with a patience of $300$ epochs brings all $57$ trials above $1.5$ below it (median $0.878$), and the standard deviation falls to $0.079$. The plateau itself comes from the initialization. With an output standard deviation of $1.41$, the sigmoid output is saturated before any training (below $0.01$ or above $0.99$) on $35\%$ of the test rows on average over $20$ seeds ($20$ to $62\%$ depending on the seed), and the initial MSE\,$\times\,100$ is $23.3$, compared with $6.4$ for a constant prediction of the training mean. With the default initialization and the same patience of $50$ epochs, the tail disappears (standard deviation $0.081$, no trial above $1.5$), and the median epoch of the lowest test error falls from $202$ to $3$.

The $70\%$ interaction of BourginMLP is reproduced on the \texttt{AVX2} path in size ($76\%$), but not in where it lies. The row means of the two paths correlate at $r = 0.96$, whereas the interaction residuals do not ($r = 0.02$, $95\%$ CI $[-0.03, 0.08]$), and the part of the interaction common to both paths is $1.8\%$ of the variance. The other three networks give the same grid on both paths in this configuration as well. In the fragile configuration the interaction of BourginMLP therefore behaves as a sensitivity of the trajectory to small perturbations, such as a change of arithmetic path, and not as a property of each pair of seeds. The hardware sensitivity of Section~\ref{subsec:cross_machine} seems to have the same origin. It concentrates in the seeds whose selected epoch changes from one path to another (\ref{sec:Appendix:cross_machine}), and with the default initialization BourginMLP gives the same trials on all the paths tested.

In the main run the linear control is ahead of the three other networks in the fragile configuration ($0.953$, compared with $1.031$ to $1.055$), whereas in the stable one it is behind two of them and level with the third (Section~\ref{subsec:replication_comparison}). In the ablations, all the $\alpha = 10^{-2}$ cells of Ablation~BourginMLP diverge (means of $15.5$ to $18.2$), and so does the cell $(\varepsilon = 40, \alpha = 10^{-2})$ of Ablation~SparseMLP ($14.5$), where the Erd\H{o}s--R\'enyi keep-probability of the first hidden layer saturates at 1 and makes that layer practically dense. The learning rate then carries $92\%$ of the sum of squares in Ablation~BourginMLP, and the interaction $46\%$ in Ablation~SparseMLP. With the default initialization, the same cells read at the minimum of the test curve have means of $0.74$ to $0.78$, and the best cell of Ablation~BourginMLP lies in that same column (Section~\ref{subsec:ablation_tests}). A conclusion such as that these networks do not beat a linear model, or that the largest learning rate is unusable, would here be a property of the initialization and not of the architectures or of the hyperparameters.

The second choice of the fragile configuration, reading the minimum of the test curve, can be examined on its own with the default initialization, as each trial of the stable configuration records its whole curve. The minimum lowers the mean of each network, by $0.039$ (ContextDepNet) to $0.104$ (BourginMLP), and by different amounts, so it changes comparisons as well as levels. BourginMLP moves ahead of LinearLogistic ($0.905$ against $0.943$, compared with $1.009$ against $0.998$ at the fixed epoch), and the best cell of Ablation~BourginMLP becomes $(B{=}16, \alpha{=}10^{-2})$ ($0.738$), the cell with the heavy tail. The minimum of a test curve is an optimistic readout whose optimism depends on the model, which is why the stable configuration fixes the epoch on the training problems.

None of these symptoms required knowing their cause in advance. The fit check failed, the two estimators disagreed and the decomposition returned a large interaction. The first two checks belong to the protocol proposed here (Sections~\ref{methodology:simulations} and~\ref{sec:suggestions}), and the decomposition is available where training is cheap enough for a factorial grid. The cross-machine replication added a fourth symptom, as the interaction and the trials changed with the arithmetic path. Together they flagged a configuration that the median of the trials does not distinguish from the stable one.
\FloatBarrier

\section{Suggestions}
\label{sec:suggestions}
As already done in \citet{heredia2026variance}, this section draws practical suggestions from the results above. They are meant for any study, including those that can only afford a few trials, and they do not include the analyses that this manuscript uses for illustration, such as the factorial decomposition or the study across machines.

\subsection{What to report alongside the metric}
\label{subsec:standardizing_comparisons}

The CPC18 leaderboard, as it is currently reported, summarizes each model with a single MSE\,$\times\,100$ value on the canonical 60-problem test split, which was withheld during the competition and released with the raw data afterwards. The replication of the variance-aware approach on this benchmark, presented in Section~\ref{sec:results}, suggests two minimal reporting elements. If they are adopted, comparisons between published entries become easier to interpret.

The sampling-probability statistic recommended in \citet{heredia2026variance} is adopted here, inverted to the lower-is-better convention of CPC18. Let $P_{10}(\mathcal{M})$ be the 10th percentile of a lognormal distribution fitted to the test MSE\,$\times\,100$ values of model $\mathcal{M}$ over $N$ training trials. The variance-aware question ``does $\mathcal{M}$ reach a target performance $P_{10}(\mathcal{M})$ within $k$ training trials?'' then replaces the single-run question ``what is the MSE of $\mathcal{M}$?''.

Three properties make $P_{10}$ a usable summary statistic in this domain. First, it targets the favorable tail and, read from a lognormal fit, accommodates the asymmetry of a zero-bounded metric. It is not immune to the upper tail. A heavy tail of trials that have not converged when they are read distorts the fit, as it does in one cell of Ablation~BourginMLP and in the fragile configuration, and the check that accompanies the target detects these cases (Section~\ref{subsec:informed_training}). Second, the number of trials needed to characterize a well-behaved model is small (Section~\ref{subsec:informed_training}). Where the fit holds, the probability that at least one of $k$ trials reaches the model's own $P_{10}$ is close to $1-0.9^{\,k}$, about $50\%$ at seven trials. This makes a comparison between research groups with different computing budgets fairer, as a group limited to a few trials and a group that can afford many are estimating the same quantity, although with a precision that grows with the number of trials (Section~\ref{subsec:strengthening_conclusions}). Characterizing a model and defending a ranking against a close alternative are different requests, and only the first is satisfied at that budget. The second is addressed below. Third, the statistic is easy to interpret without additional statistical machinery.

$P_{10}$ is also a closer description than the mean of the best value a model can reach. The best result of a set of trials depends on how many were run, and more so for models with a larger dispersion, which makes a comparison based on it change with the resources of each group. The mean does not depend on the number of trials, but it leaves out the dispersion. $P_{10}$ takes into account both the central value and the dispersion, and it depends less than the best run on the number of trials. By $P_{10}$ BourginMLP is ahead of LinearLogistic ($0.860$ against $0.914$), and also by its best run ($0.719$ against $0.795$), as its wider spread places more of its trials in the favorable tail, whereas by the mean the two are level ($1.009$ and $0.998$), and the order by the mean is the one that settles most slowly (Table~\ref{tab:replication_comparison:pair_statistics}). Over the six models, the rank correlation with the best of the $800$ trials is $0.71$ for $P_{10}$ and $0.54$ for the mean. Over the cells of the ablations it is $0.95$ and $0.83$ in Ablation~BourginMLP, without the cell whose fit does not validate, and $0.73$ and $0.68$ in Ablation~SparseMLP. From ten trials per model, the order of the best runs is reproduced in $77\%$ of the pairs by $P_{10}$ and in $73\%$ by the mean, under both estimators.

\begin{figure}[t]
\centering
\includegraphics[width=.75\textwidth]{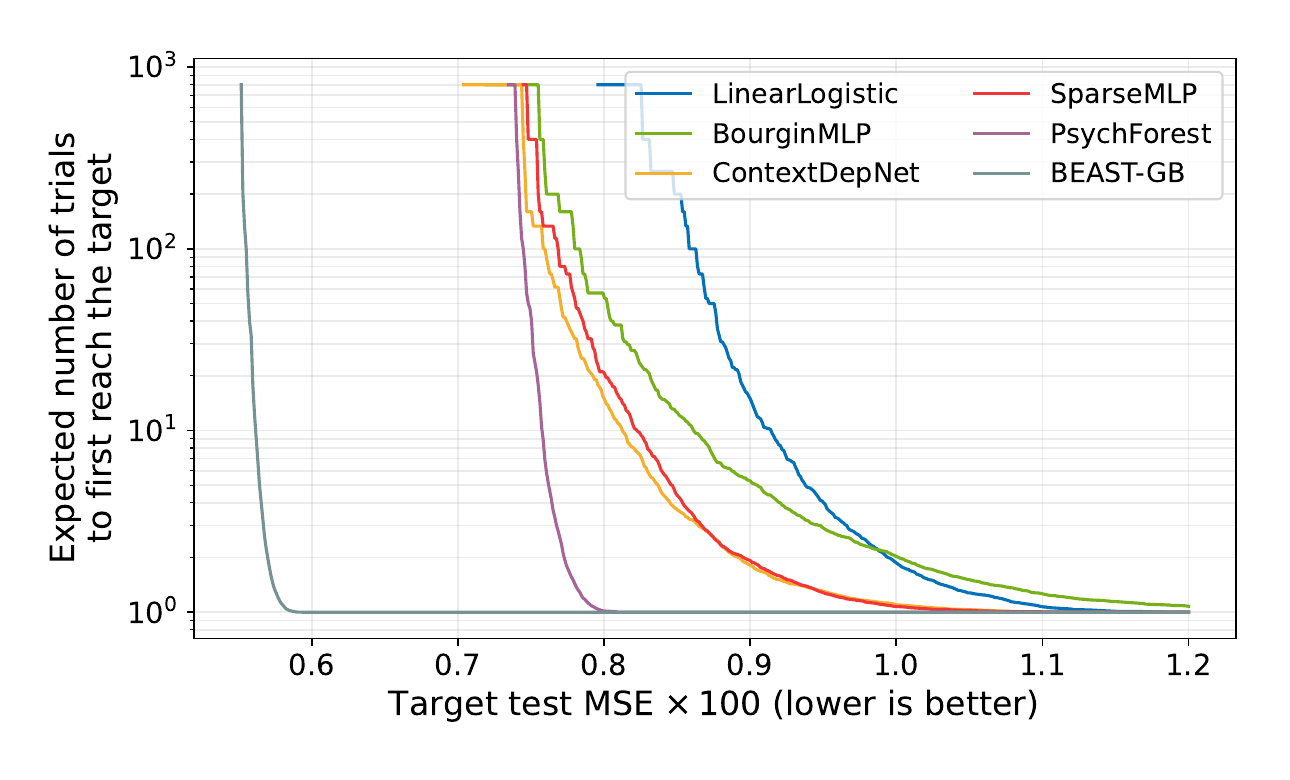}
\caption{Expected number of trials each model needs to reach a fixed MSE\,$\times\,100$ target for the first time, as a function of the target value, computed as the inverse of the empirical fraction of the model's $N = 800$ trials at or below the target. Each curve starts at the model's observed minimum.}
\label{fig:standardizing_comparisons:trials_to_target}
\end{figure}

The reporting format proposed in \citet{heredia2026variance} for accuracy carries over to the MSE\,$\times\,100$ convention used here, with the fitted family changed from a Gaussian to a lognormal for the reason given in Section~\ref{subsec:informed_training}. Table~\ref{tab:standardizing_comparisons:reporting_format} illustrates the format on the six-model pool, with the deterministic BEAST prediction as a theory-only anchor. Figure~\ref{fig:standardizing_comparisons:trials_to_target} complements it with a fixed-target view, which makes the reproducible gap between BEAST-GB and the rest directly visible.

\begin{table}[t]
\centering
\caption{Variance-aware reporting format for the six-model pool on CPC18 with BEAST-derived features. ``Best'' is the minimum across trials. $P_{10}$ is the 10th percentile of a lognormal fitted to the $N$ trials, and ``check'' is the share of those trials that actually fall at or below it, which should be close to $10\%$ when the fit describes the sample. ``Mean'' and ``Std.~dev.'' are computed on the full $N$ trials. The networks are read at the fixed epoch of each model (Section~\ref{methodology:data_generation}), and the six fits pass the check. The first row is the BEAST point prediction included in the feature set: it involves no training, so its value is a single deterministic number given the released feature file.}
{\footnotesize
\begin{tabular}{lccccccc}
\toprule
\textbf{Model} & $N$ & \textbf{Best} & \textbf{Mean} & \textbf{Std.~dev.} & $P_{10}$ & \textbf{check} & \textbf{Source} \\
\midrule
BEAST (theory only) & --- & 0.783 & 0.783 & --- & 0.783 & --- & \citealp{erev2017anomalies, plonsky2024beastgb} \\
BEAST-GB       & 800 & 0.551 & 0.570 & 0.007 & 0.561 & 9.3\% & \citealp{plonsky2024beastgb} \\
PsychForest    & 800 & 0.734 & 0.773 & 0.013 & 0.757 & 9.5\% & \citealp{plonsky2017psychforest} \\
LinearLogistic & 800 & 0.795 & 0.998 & 0.067 & 0.914 & 9.9\% & this work \\
ContextDepNet  & 800 & 0.704 & 0.898 & 0.071 & 0.810 & 9.1\% & \citealp{peterson2021science,thomas2024datasetbias} \\
BourginMLP     & 800 & 0.719 & 1.009 & 0.122 & 0.860 & 9.5\% & \citealp{bourgin2019cognitive} \\
SparseMLP      & 800 & 0.744 & 0.901 & 0.065 & 0.819 & 9.1\% & \citealp{mocanu2018set,bourgin2019cognitive} \\
\bottomrule
\end{tabular}}
\label{tab:standardizing_comparisons:reporting_format}
\end{table}

A summary that is meant to be compared between research groups also has a limit, the smallest difference it can support. On this benchmark the environment does not set that limit, as the statistic is stable across machines. In the stable configuration $P_{10}$ does not move across the three arithmetic paths tested. In the fragile one, in the six conditions re-trained on all paths, the largest shift observed across four other arithmetic paths stays below the sampling noise of the estimate itself (Table~\ref{tab:cross_machine:floor} in \ref{sec:Appendix:cross_machine}), whereas the best run moves by several percent and usually stops being produced by the same seed. This means that a group that replicates the protocol on different hardware inherits the uncertainty declared by the original study and adds little of its own.

The limit is set instead by the number of trials and, on a fixed test set, by the problems it contains (Section~\ref{sec:discussion}). Unlike the number of trials needed to describe a single model, which can be chosen by inspecting its distribution (Section~\ref{subsec:informed_training}), a ranking against a close alternative needs a budget fixed in advance from the size of the difference and the spread of the models (Table~\ref{tab:discussion:n_for_delta}), as adding trials until a difference appears makes a false one more likely. Each look at the results is one more analysis at the same significance level, which experimental methodology describes as the threat of fishing and the error rate~\citep[pp.~132--133]{wohlin2024experimentation}. A difference below what that budget can defend can be reported as unresolved. When its confidence interval contains zero, the sign of the difference, that is, which of the two models is better, is too close to call~\citep[p.~44]{shadish2002experimental}. The misranking probabilities of Section~\ref{subsec:replication_comparison} and of Section~\ref{subsec:ablation_tests}, where five trials per cell still reverse the closest pair of Ablation~BourginMLP in $30\%$ of the cases, support this interpretation. With few trials, the order of the pool is not reproduced reliably by either summary. Resampling ten trials per model, the order of the six models is reproduced in $34$ to $38\%$ of the samples by $P_{10}$ and in $31$ to $32\%$ by the mean, and with fifty trials in $68$ to $72\%$ and in $41\%$, under the two estimators, as the mean leaves two pairs of models nearly tied (Section~\ref{subsec:replication_comparison}).

\subsection{Strengthening the conclusions}
\label{subsec:strengthening_conclusions}

\begin{figure}[t]
\centering
\includegraphics[width=.55\textwidth]{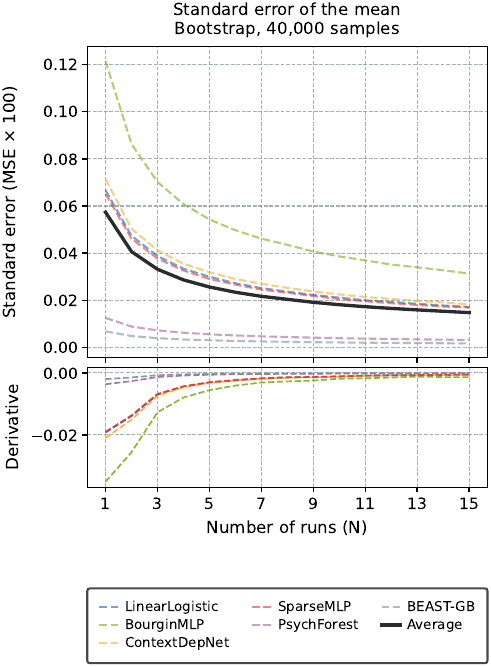}
\caption{Standard error of the mean MSE\,$\times\,100$ as a function of the number of trials $N$ per model, estimated by Bootstrap ($4 \times 10^{4}$ samples), for the six models and their average (top), and its derivative (bottom).}
\label{fig:strengthening_conclusions:sampling_error}
\end{figure}

A few additional trials already give useful information about a model. The sampling error can be estimated through the standard error of the mean, which follows the standard formula already used in~\citet{heredia2026variance},
\begin{equation}
\mathrm{SE}(\bar{x}) = \frac{\sigma}{\sqrt{N}},
\label{eq:suggestions:sampling_error}
\end{equation}
where $\sigma$ is the empirical standard deviation of the trial metric and $N$ is the number of trials. It applies without modification to the MSE\,$\times\,100$ metric used here. Each model enters it through its own $\sigma$, reported in Table~\ref{tab:standardizing_comparisons:reporting_format}, while the decay rate is common to all. The standard error falls by $42\%$ between $N = 1$ and $N = 3$ and by $55\%$ between $N = 1$ and $N = 5$, as Figure~\ref{fig:strengthening_conclusions:sampling_error} shows for the six models. The expression holds for the mean, and other statistics have their own standard error.

The same reasoning applies to the $P_{10}$ recommended in Section~\ref{subsec:standardizing_comparisons}. For the six models, its standard error is between $1.1$ and $1.3$ times that of the mean, estimated by Bootstrap, and it decreases at the same rate with the number of trials.

This provides a practical cost--benefit calculation. The cost of going from $1$ to $5$ trials per model is, for the models considered here, under a minute per model. As a result, the recommendation of Section~\ref{subsec:standardizing_comparisons} is feasible at the scale at which CPC18 models are typically trained.

\subsection{Reproducibility checklist for behavioral prediction}
\label{subsec:reproducibility_checklist}

The reproducibility checklist of~\citet{heredia2026variance} is adopted here, adapted to the behavioral-prediction context. Several of its items are common good practice for replicating any study, and they are collected here for convenience. The fit check, the selection and stopping item, the canonical split, the feature script, the arithmetic path and the ablation item are the additions of this study, and the rest restate the original checklist in the lower-is-better convention:

\begin{itemize}
    \item Report mean, best, standard deviation and $P_{10}$ of the test MSE\,$\times\,100$ over $N$ trials, where $P_{10}$ is the lower-tail quantile of a fitted distribution and not of the trials themselves. State the family fitted, and report the share of trials falling at or below the target as a check that the fit describes them. With too few trials for that check, choose the family in advance from where the metric lies, a skewed family near a bound of the metric and a Gaussian when the spread is small compared with the distance to it. If a ranking is claimed, fix the number of trials in advance.
    \item State which data drive early stopping and model selection, the stopping rule and the initialization. Whenever possible, select the epoch and any other setting on the training data, for instance by cross-validation, and not on the test set. Some benchmarks are distributed with training and test sets only, and their published results may have been obtained with the test set as validation, in which case following the same protocol can be necessary for the comparison. The choice is then stated, and a readout without that selection is reported as well. Check that the distribution does not change under a longer patience, and that an initialization taken from another architecture does not saturate the output of the new one.
    \item State the seed-management protocol clearly. In particular, indicate whether the data order is fixed to a deterministic generator or drawn from the global \texttt{torch} RNG, and decouple the two streams before attributing the seed variance to the initialization.
    \item Document the canonical train/test split used (210/60 for CPC18). If a non-canonical split is used, provide the split seed and the script that generates it.
    \item Provide graphical summaries of the per-trial metric distribution (histogram with the fitted distribution overlaid, and per-condition distributions for ablation studies).
    \item Document all relevant experimental conditions: hardware, software versions, the version of the BEAST feature script if behavioral features are used, and the version of \texttt{torch.utils.data}, as the shuffle sequence a given order seed produces is a property of that implementation.
    \item When trial-level results are meant to be compared bit for bit between groups, and only then, record the arithmetic path as well: the \texttt{torch} CPU-capability tier from \texttt{torch.\_\_config\_\_.show()}, the CPU vendor string, and the kernel path the linear-algebra library announces at load time (with \texttt{MKL\_VERBOSE=1} for the MKL builds). The tier alone is not sufficient, as two machines carrying the same label can run different dense-product kernels (\ref{sec:Appendix:cross_machine}). For distribution-level comparison, as recommended in this manuscript, none of this is needed.
    \item For ablation studies, report the ANOVA decomposition with effect sizes as shares of the total sum of squares ($\eta^2$), a sensitivity check on the grid of levels, and the per-condition misranking probability for the closest pair.
\end{itemize}

The items that need many trials, such as the check of the fit, are meant for the studies that can afford them. The whole protocol fits in a few lines around an existing training loop, which runs over the pairs of initialization and order seeds and records the metric of each trial, before the fit and the check of Section~\ref{subsec:informed_training} are applied to the results.
Apart from choosing the epoch by cross-validation on the training data, the only structural change is decoupling the two random-number streams, and
everything else is summary statistics over the trials a multi-run study already
produces. Reporting that summary, instead of a single MSE, is the core of the
proposal.

The analyses recommended here are also implemented in the open-source Python library tetera \citep{heredia2026tetera}, so that they can be applied to other models and datasets.
\FloatBarrier

\section{Discussion}
\label{sec:discussion}
The results confirm that the variance-aware evaluation approach of \citet{heredia2026variance} transfers to the behavioral-prediction setting with the adaptations that a lower-is-better, zero-bounded metric requires, and the analysis of variance introduced here adds a new axis to model inspection and assessment.

\subsection{Implications for the CPC18 leaderboard}

CPC18 is a benchmark on which a variance-aware evaluation is inexpensive to apply and on which close entries are hard to tell apart. The held-out test split is fixed at 60 problems. The training-seed variance observed for the neural models is of the same order as the published post-competition improvement of about one tenth of a unit (Section~\ref{subsec:introduction:cpc18_variance}). This says less about any individual leaderboard entry than about the difficulty of distinguishing close models on a small test set. The largest gaps are real and reproducible (BEAST-GB beats all other models on each shared seed, Table~\ref{tab:replication_comparison:paired_wins}), whereas the entries whose separation is comparable to their within-model spread have an order that falls within the natural variability of single-run training.

This can be made quantitative. Table~\ref{tab:discussion:n_for_delta} reports the number of trials per model needed to defend an improvement of size $\Delta$ over another model of comparable spread, from the standard two-sample power formula. For the two tight tree models, defending a $\Delta = 0.01$ improvement already needs $8$ to $27$ trials per model, not one. For the neural architectures, whose within-model standard deviation is about one order of magnitude larger, the same $\Delta$ would require hundreds to thousands of trials. This means that, at the resolution at which CPC18 entries are currently separated, a single run per model leaves little margin for a comparison to rely on, and adjacent entries are better considered unresolved until a multi-run protocol separates them on the same test problems. These budgets are conditional on the $60$ problems, and no number of seeds reduces the uncertainty of the problems themselves. A paired bootstrap over the problems gives a standard deviation of $0.08$ for the difference between BEAST-GB and PsychForest ($95\%$ CI from $-0.37$ to $-0.05$), which means that a small difference between low-variance models would call for more problems and not for more seeds.

\begin{table}[tb]
\centering
\caption{Approximate number of training trials per model needed to defend an improvement of $\Delta$ (in MSE\,$\times\,100$) over another model of comparable spread, from $N \approx 2\sigma^2 z^2 / \Delta^2$ with $z = z_{0.975} + z_{0.80} = 2.80$ (two-sample test at the $0.05$ level with power $0.8$). The $\sigma$ are representative within-model standard deviations from the six-model pool. Values below three trials per group are shown as $\le 3$, as with two trials the test has little power. Resampling the real trials of each model and running the test confirms these budgets, with a power between $74$ and $84\%$ and a false-positive rate of about $5\%$.}
{\footnotesize
\begin{tabular}{lcccc}
\toprule
\textbf{Model} & $\sigma$ & $\Delta = 0.01$ & $\Delta = 0.05$ & $\Delta = 0.10$ \\
\midrule
BEAST-GB                   & 0.007 & 8      & $\le 3$    & $\le 3$   \\
PsychForest                & 0.013 & 27     & $\le 3$    & $\le 3$   \\
LinearLogistic / ContextDepNet / SparseMLP & 0.07 & $\sim$770 & 31 & 8 \\
BourginMLP                 & 0.12  & $\sim$2300 & 91 & 23 \\
\bottomrule
\end{tabular}}
\label{tab:discussion:n_for_delta}
\end{table}

\subsection{Implications for variance reporting in published CPC18 work}

Several recent studies around CPC18 already address randomness in some form. In \citet{thomas2024datasetbias}, five networks are trained from random initialization for each set of parameters during the pre-training search, with the explicit goal of reducing the effect of the random training procedure, a practice consistent with the variance-aware approach. In \citet{bourgin2019cognitive}, bootstrap samples of problems of the size of CPC18 show how much the fit of a model varies with the sample, which motivates the move to the larger choices13k dataset, a complementary angle on the same family of uncertainty questions. In \citet{plonsky2024beastgb}, each entry is compared with BEAST-GB through a bootstrap over the 60 test problems, prioritizing direct leaderboard comparability. In each case the choice of what to report is reasonable given the goals of the respective study.

The variance-aware approach adds little cost, as it reports the within-condition distribution that the multi-run training procedure already produces, with no additional training. The methodological benefit is that the misranking probabilities of Section~\ref{subsec:replication_comparison} can be computed from the reported trials, and that comparisons between very close CPC18 entries can be discussed in terms of distribution overlap as well as point-estimate ordering.

When a model has a heavy upper tail, as the cell $(B{=}16, \alpha{=}10^{-2})$ of Ablation~BourginMLP in the stable configuration and BourginMLP itself in the fragile one, the tail is better reported as a rate than as a moment. Thresholding at MSE\,$\times\,100 = 1.5$ gives a rate of about $7\%$ in both cases, a number that is easier to interpret for a behavioral-prediction audience than a kurtosis above $30$. A high rate is also a reason to look at the training before the model, as the tail of the fragile configuration comes from the training and not from the architecture (Section~\ref{subsec:fragile_configuration}). As no fitting or resampling procedure, the Bootstrap included, can model a component it has not seen (\ref{sec:Appendix:normality_r2}), reporting the rate with its threshold, alongside the mean and $P_{10}$, is a cheap safeguard for models whose optimization does not always converge.

Comparisons between model families also depend on training choices that a single reported value does not show. With the initialization of the fragile configuration, the linear control is ahead of three networks, and reading the minimum of the test curve lowers the error of each network by a different amount (Section~\ref{subsec:fragile_configuration}). A comparison between a network and a theory-based model is therefore easier to interpret when the initialization and the rule used to select the epoch are reported with it, as the checklist of Section~\ref{subsec:reproducibility_checklist} suggests.

\subsection{Implications of the variance decomposition}

The init$\times$order decomposition introduced in Section~\ref{subsec:variance_decomposition} adds an analysis that is not in the previous study~\citep{heredia2026variance}. It is illustrative and not a step for each study, as a robust factorial grid is out of reach where training takes hours, as in the object-detection use case of that study. Where training is cheap, it shows that the split of the seed variance between initialization and data order cannot be presumed (Table~\ref{tab:variance_decomposition:per_model}), and it is simple to implement once. The training loop is switched to \texttt{DataLoader(shuffle=True, generator=g)}, with $g$ a separately seeded \texttt{torch.Generator}, and both seeds are recorded in the trial metadata. From that moment, any subsequent variance characterization can analyze the two factors independently.

Separating initialization from data order is not itself new outside the behavioral-prediction setting. Weight-initialization and data-order seeds are crossed in a full factorial in \citet{dodge2020fine} when fine-tuning language models, and benchmark performance variance is decomposed into several sources, including data splits, ordering and initialization, in vision and NLP, in \citet{bouthillier2021accounting}. \citet{summers2021nondeterminism} isolate initialization, data shuffling and other sources of nondeterminism one at a time and find that each has a similar effect on model diversity, with even one-bit changes in the initial parameters leading to very different trained models. Compared with these studies, the present analysis quantifies the init$\times$order \emph{interaction} with an explicit variance-component decomposition of a $35 \times 35$ factorial, instead of the marginal contribution of each factor in isolation. It also shows that the split between the two factors is model-dependent, with the data order carrying from $4$ to $45\%$ of the seed variance and the interaction at most $11\%$. A large interaction can also be a sensitivity of the trajectory to the arithmetic path and not a property of each pair of seeds, which only a second path reveals. Finally, it transfers the analysis to behavioral human-choice prediction, where neither the decoupling nor the interaction has, to our knowledge, been reported.

There is also a reproducibility angle. Re-running the same code with the same seeds, but under a different version of the data-loading utilities, may draw a different shuffle sequence for a given order seed. We did not test this across versions. In architectures where the data order carries a non-negligible share, the reported metric may shift even when the user believes the experiment is being reproduced. With the decoupled design, this shift can be seen instead of staying hidden. Hardware adds a second axis of the same kind. Each trial is bit-identical only within a single arithmetic path, and in the fragile configuration it changes beyond it (Section~\ref{subsec:cross_machine}), so a per-seed discrepancy between two groups is not, by itself, evidence of a software error. The reason to report a distribution is then not only that another seed would give a different value, but also that the distribution is the part of the result that another group can obtain independently.

\subsection{Field-level considerations}

Behavioral and social-science research has developed reproducibility norms such as pre-registration~\citep{nosek2018preregistration} and the reporting of effect sizes~\citep{baguley2012serious}, and machine-learning research is moving in a similar direction with code submission and checklists~\citep{pineau2021improving}, with reproducibility still an open concern~\citep{gundersen2018state, semmelrock2025reproducibility}. Behavioral findings are often used in human-relevant settings (policy, decision-making, clinical applications), which means that the machine-learning step inherits the methodological constraints of the host discipline. A model intended to describe human decision-making may benefit from a more robust evaluation than a single-run metric provides. The variance-aware approach re-expresses practices that are already common in experimental psychology, applied to the machine-learning step that produces the prediction.

\subsection{Validity and limitations}
\label{subsec:limitations}

Most of this study concerns conclusion validity (Section~\ref{sec:introduction}), and several of the threats described for it take a concrete form here~\citep[pp.~131--133]{wohlin2024experimentation}. The reliability of the measures and of the treatment implementation asks that measuring a phenomenon twice, or applying a treatment twice, gives the same outcome, whereas a second training seed gives a different model and a different value (Figure~\ref{fig:introduction:bourginmlp-variance}). A summary of the distribution comes closer to that principle, as it changes less than a single run between repetitions and its standard error states by how much (Section~\ref{subsec:strengthening_conclusions}). Low statistical power leaves close models unresolved, and Table~\ref{tab:discussion:n_for_delta} translates it into a number of trials. Violated assumptions of the statistical tests are one reason why the ANOVA is read descriptively, and the same concern applies to the fitted family, which is checked against the trials (Sections~\ref{methodology:statistics} and~\ref{subsec:informed_training}). Fishing and the error rate appear when the best of several runs or cells is selected after the fact, as the greedy searches of Section~\ref{subsec:ablation_tests} illustrate, and when trials are added until a difference is found (Section~\ref{subsec:standardizing_comparisons}).

The other three types of validity are also involved. Decoupling the two seeds tests an attribution of the seed variance to the initialization that a single random stream leaves unverified, and the fragile configuration shows conclusions about the architectures that come from their initialization (Section~\ref{subsec:fragile_configuration}). Both are questions of internal validity, that is, of whether a difference can be attributed to the factor it is credited to. $P_{10}$ defines what a better model means before the models are compared, instead of leaving it to the best run, which also depends on the number of trials. A construct left undefined before it is measured is a threat to construct validity, that is, to whether the measure represents the concept under study~\citep[p.~136]{wohlin2024experimentation}. The new domain and the replication across machines add evidence of external validity. Strengthening one type of validity can, however, weaken another~\citep[p.~138]{wohlin2024experimentation}. The changes that keep the models under experimental control (Section~\ref{methodology:models}) make the results describe these re-implementations and not the published models, and a single dataset (CPC18) and a single metric (MSE on aggregated B-rate) bound how far the findings reach. Four further aspects of the methodology deserve explicit mention.

\begin{itemize}
    \item \textbf{Parametric family.} The Monte Carlo estimates depend on the family fitted. In the stable configuration the lognormal draws stay within $0.034$ of the Bootstrap in the misranking probabilities of this study, and Gaussian draws within $0.081$, whereas in the fragile one the heavy tail of BourginMLP separates them by $0.13$ and $0.22$ in its comparison with PsychForest (\ref{sec:Appendix:normality_r2}). The operational rule of Section~\ref{methodology:simulations} handles this, and it strengthens, instead of contradicting, the previous study's recommendation to compute both estimators.
    \item \textbf{Illustrative magnitudes.} The absolute magnitude of misranking probabilities depends on the choice of paired models. The values reported here should be considered illustrative, not quantities to be compared across benchmarks.
    \item \textbf{Hardware scope.} The stable configuration was compared on three arithmetic paths of one Intel machine. The cross-machine study of the fragile configuration (Section~\ref{subsec:cross_machine} and \ref{sec:Appendix:cross_machine}) covers Intel and AMD x86 CPUs across three \texttt{torch} CPU-capability tiers and four linear-algebra dispatch settings (\texttt{AVX512}, \texttt{AVX2}, \texttt{SSE4\_2} and the vendor-generic path, spanning both of the library's vendor branches), plus one ARM device whose build uses a different linear-algebra backend, all running PyTorch 2.10 on the CPU with single-threaded execution. GPUs and multi-threaded execution remain untested, and each is a plausible source of the same class of divergence. A GPU in particular introduces non-deterministic reduction orders that this CPU-only study does not exercise~\citep{zhuang2022randomness}. The distribution-level agreement reported there is an absence of detectable differences plus a bounded systematic shift, not a demonstrated equivalence at all margins (\ref{sec:Appendix:cross_machine}). The mechanism behind the vendor-dependent divergence is located in the dense products, but confirming it by removing the linear-algebra library from the pipeline was not possible, as the official CPU builds of \texttt{torch} bundle it.
    \item \textbf{Fixed epoch.} The number of epochs of each configuration is chosen once, by cross-validation on the training problems, and applied to all seeds. This reads all the trials of a configuration at the same point of training, which makes them comparable, but it does not adapt to the trajectory of a particular seed. The readout that does, the minimum of the test curve, uses the test set and is optimistic by $0.04$ to $0.10$ in the networks of this study, by different amounts per model (Section~\ref{subsec:fragile_configuration}). For this reason, results reported with test-set selection are not directly comparable with the ones reported here.
\end{itemize}
\FloatBarrier

\section{Conclusions}
\label{sec:conclusion}
This paper applies the variance-aware evaluation approach of \citet{heredia2026variance} to the behavioral-prediction setting represented by CPC18~\citep{plonsky2018cpc18, plonsky2024beastgb}. The approach was originally developed and validated on computer-vision benchmarks. Here it is used on a benchmark from a different research community and on a different metric, with the adaptations that this metric requires (a lower-tail target read from a lognormal fit) and with one explicit extension. That extension is a factorial decomposition separating weight-initialization variance from data-order variance, using two independent \texttt{torch} RNG streams. The experiments were run in a stable training configuration and repeated in a fragile one, which tests whether the same tools detect a problem in the training pipeline.

Three findings of the previous study reappear in this different domain, with different models and a different metric, which adds evidence of their external validity. Single-run comparisons over overlapping distributions misrank models often enough to reverse the reported order, as on the computer-vision benchmarks of the previous study (Section~\ref{subsec:replication_comparison}). The seed is not a transferable resource across architectures either, as the intraclass correlation across the six-model pool is indistinguishable from zero. Single-run ablation conclusions are also unreliable on this benchmark, for a different reason in each grid. In Ablation~BourginMLP the hyperparameters carry a very small share of the variance, and the cell that a single run favors most often has the worst mean of the grid. In Ablation~SparseMLP one factor carries as much of the variance as the seed, but the two best cells are close compared with the seed spread. In both grids the variance shares are better considered conditional on the grid and on the distribution of each cell (Section~\ref{subsec:ablation_tests}).

One finding cannot be obtained with the single-stream protocol. The factorial decomposition (Section~\ref{subsec:variance_decomposition}) shows that the split of the within-condition variance between initialization and data order is model-dependent. The data order carries a small share of the seed variance in some architectures and as much as the initialization in others, and the interaction is the smallest of the three components. A large interaction is not necessarily a property of the seeds either, as the large interaction of BourginMLP in the fragile configuration changes place with the arithmetic path. Decoupling initialization from data order has precedent outside this domain~\citep{dodge2020fine, bouthillier2021accounting, summers2021nondeterminism}, and the novelty here is the quantification of that split and of the \emph{interaction}, and their architecture-dependence in behavioral-choice prediction. This means that the decomposition has practical value beyond the specific numbers reported here, as it converts an unverified attribution (labeling the seed variance ``initialization variance'') into a measurement that can be made before drawing conclusions.

A complementary cross-machine replication sets the scope of the previous findings (Section~\ref{subsec:cross_machine}). In the stable configuration the trials are the same on the three arithmetic paths tested. In the fragile one, with the software stack fully pinned, trial-level results replicate bit-exactly only within a single arithmetic path, which is neither the physical machine nor the \texttt{torch} CPU-capability tier alone, and beyond that path the best run usually comes from a different seed. The distribution and the quantities computed from it do transfer. $P_{10}$ generally moves by less than the sampling noise of its own estimate, and the reported ablation variance shares, reliability coefficients and misranking probabilities are recovered on the ablation grids re-trained on other hardware. As a result, the unit of replication across research groups is the distribution, not the run. At the level of the distribution, the hardware contributes less uncertainty than the seed budget already does. The training seed is not the largest source of uncertainty either. On the fixed test set of CPC18, the choice of the test problems contributes more than the seed for all six models (Section~\ref{subsec:variance_sources}), and a small difference between low-variance models calls for more problems and not for more seeds.

The fragile configuration adds a lesson of its own (Section~\ref{subsec:fragile_configuration}). An initialization less suited to these models, together with the selection of the epoch on the test set, produced a heavy tail, a large interaction, a sensitivity to the hardware and conclusions such as a linear control ahead of three networks, while leaving the median of the trials almost unchanged. Three checks of this study flagged it, the fit check, the agreement between Monte Carlo and Bootstrap and the decomposition, and a second arithmetic path confirmed it. The variance-aware summary is therefore a diagnostic of the training pipeline as well as a description of its results.

For the behavioral-prediction community, the methodological recommendation we draw is concrete and inexpensive. Training five to ten trials per condition, choosing the epoch on the training data where the protocol of the benchmark allows it, reporting the distribution summary ($\bar{\mathrm{MSE}}, \sigma, P_{10}$) alongside the best-trial value, and using a dedicated random-number generator for the \texttt{DataLoader} shuffle together cover the variance-aware reporting practice adopted in this manuscript. The target $P_{10}$ is read from a fitted distribution and not from the trials, which makes it less dependent on the run budget of each group, and on a zero-bounded, right-skewed error a lognormal places the favorable tail where a Gaussian does not. Checking the fit needs more trials than reading the target, and with fewer the family is best chosen from where the metric lies (Section~\ref{subsec:informed_training}). Separating two close models also needs more trials, where the number can be estimated in advance from the difference to defend and the spread of the models (Section~\ref{sec:discussion}). At the scale of CPC18 models the additional compute, including the cross-validation of the epoch, is a matter of minutes per model, and the practice can be added to the multi-run training that several recent studies already perform.

The analyses of this manuscript can be extended in several directions.

\begin{itemize}
    \item \textbf{Other behavioral-prediction benchmarks.} The same protocol can be applied to the much larger choices13k dataset~\citep{bourgin2019cognitive} and to the HAB22 collection of risky-choice datasets analyzed in \citet{plonsky2024beastgb}, although the per-condition $N$ achievable with the same compute budget may differ. Confirming the variance phenomena across benchmarks would consolidate the case for variance-aware reporting in this field.
    \item \textbf{Decomposition for tree-based models.} A bagging $\times$ subsample decomposition would extend the factorial design of Section~\ref{subsec:variance_decomposition} to PsychForest and BEAST-GB.
    \item \textbf{Training-time stochasticity.} A dedicated study could disentangle initialization variance from the training-time stochasticity of dropout-regularized and SET-evolutionary~\citep{mocanu2018set} models, following the init$\times$order decomposition presented here.
    \item \textbf{Pre-training variance.} The variance of the pre-training step of the cognitive-prior MLP of \citet{bourgin2019cognitive} could be characterized under the same protocol.
\end{itemize}

Reporting the within-condition variance explicitly treats behavioral-prediction evaluation as a measurement process with a quantified measurement error \citep{willink2013measurement, possolo2013five, krzywinski2013points}: randomness becomes a source of error to analyze, not only to control. Adopting it does not require new infrastructure. It only requires repeating a few trials, choosing the epoch on the training data and presenting the trials as a distribution.

\clearpage
\appendix
\makeatletter
\@addtoreset{table}{section}
\@addtoreset{figure}{section}
\makeatother
\section{Choosing the appropriate distribution family for the trial samples}
\label{sec:Appendix:normality_r2}

This appendix collects the evidence behind the distribution family fitted to the trials (Section~\ref{subsec:informed_training}). Table~\ref{tab:appendix:normality_r2} reports the Shapiro--Wilk normality tests and the empirical Fisher kurtosis of the per-model MSE\,$\times\,100$ trial distributions of the main run, as in \citet{heredia2026variance}. The Shapiro--Wilk test checks whether a sample is compatible with a Gaussian, and the Fisher kurtosis measures how heavy its tails are compared with a Gaussian, for which it is zero. The test rejects Gaussianity for five of the six models even though their kurtosis stays between $-0.28$ and $+0.61$. At this sample size the test rejects nearly any deviation, and for this reason it is not used to decide between the estimators (Section~\ref{methodology:simulations}).

\begin{table}[h]
\centering
\caption{Distribution shape of the per-model MSE\,$\times\,100$ samples of the main run in the stable configuration ($N = 800$ trials each): median, mean, empirical Fisher kurtosis (Gaussian value $0$) and the $p$-value of the Shapiro--Wilk test. PsychForest is the only model for which the test does not reject Gaussianity at the $0.05$ level.}
{\footnotesize
\begin{tabular}{lccccc}
\toprule
\textbf{Model} & $N$ & \textbf{Median MSE\,$\times\,100$} & \textbf{Mean MSE\,$\times\,100$} & \textbf{Kurtosis} & \textbf{Shapiro--Wilk $p$} \\
\midrule
BEAST-GB       & 800 & 0.570 & 0.570 & $-0.12$ & $0.04$ \\
PsychForest    & 800 & 0.773 & 0.773 & $-0.10$ & $0.30$ \\
LinearLogistic & 800 & 0.994 & 0.998 & $-0.28$ & $0.015$ \\
ContextDepNet  & 800 & 0.892 & 0.898 & $-0.05$ & $<10^{-4}$ \\
BourginMLP     & 800 & 1.002 & 1.009 & $+0.61$ & $<10^{-4}$ \\
SparseMLP      & 800 & 0.895 & 0.901 & $+0.08$ & $<10^{-4}$ \\
\bottomrule
\end{tabular}}
\label{tab:appendix:normality_r2}
\end{table}

Table~\ref{tab:appendix:family_fit} compares the three families fitted to these samples, a Gaussian, a Gamma and a lognormal, on the fit check of Section~\ref{subsec:informed_training} and on the log-likelihood, which can be compared directly as the three have two parameters. The lognormal has the highest log-likelihood in the six models, by a small margin in the two tree-based ones, and the same holds in the fragile configuration.

\begin{table}[h]
\centering
\caption{Fit of the three families to the main-run trials in the stable configuration ($N = 800$ trials each). The fit check is the percentage of the trials at or below the $P_{10}$ fitted with each family (nominal $10\%$). The last two columns give the log-likelihood of the Gaussian and of the Gamma minus that of the lognormal, so that a negative value is a worse fit.}
{\footnotesize
\begin{tabular}{lccccc}
\toprule
 & \multicolumn{3}{c}{\textbf{Fit check (\%)}} & \multicolumn{2}{c}{\textbf{Log-likelihood difference}} \\
\cmidrule(lr){2-4} \cmidrule(lr){5-6}
\textbf{Model} & Gaussian & Gamma & Lognormal & Gaussian & Gamma \\
\midrule
BEAST-GB       & 9.1 & 9.2 & 9.2 & $-0.9$ & $-0.3$ \\
PsychForest    & 9.1 & 9.4 & 9.5 & $-0.6$ & $-0.2$ \\
LinearLogistic & 9.8 & 9.8 & 9.9 & $-2.8$ & $-0.4$ \\
ContextDepNet  & 8.6 & 9.0 & 9.1 & $-10.1$ & $-2.6$ \\
BourginMLP     & 8.2 & 9.2 & 9.5 & $-19.5$ & $-4.6$ \\
SparseMLP      & 8.0 & 8.8 & 9.1 & $-8.8$ & $-2.3$ \\
\bottomrule
\end{tabular}}
\label{tab:appendix:family_fit}
\end{table}

Table~\ref{tab:appendix:family_calibration} reports the calibration of each family in the lower tail and at the level of pairs of models. In the stable configuration the three families are well calibrated in the lower tail, and the largest error in the single-run win probabilities is in all three cases that of the LinearLogistic--BourginMLP pair ($0.518$ for the lognormal and $0.532$ for the Gaussian, compared with an empirical $0.511$). The misranking probabilities reported in Sections~\ref{subsec:replication_comparison} and~\ref{subsec:ablation_tests} compare best-of-$N$ runs and are more sensitive to the tails. Over them, and at a sample size where the Bootstrap is a usable reference (Section~\ref{methodology:simulations}), the lognormal Monte Carlo differs from the Bootstrap by $0.009$ on average and $0.034$ at most, and the Gaussian one by $0.019$ and $0.081$. This is the quantitative basis for drawing the Monte Carlo replicates from the lognormal (Section~\ref{methodology:simulations}).

\begin{table}[h]
\centering
\caption{Calibration of the fitted families: mass of each family at or below the empirical 5th, 10th and 25th percentiles of the trials (nominal $0.05$, $0.10$ and $0.25$), and largest absolute error of the single-run win probabilities with respect to the empirical ones. In the stable configuration the masses are ranges over the six models of the main run and the errors cover the fifteen pairs. In the fragile configuration they refer to BourginMLP in the main run and its five pairs, with the other model of each pair described by a Gaussian.}
{\footnotesize
\begin{tabular}{lcccc}
\toprule
\textbf{Family} & 5th & 10th & 25th & \textbf{Largest pair error} \\
\midrule
\multicolumn{5}{l}{\textit{Stable configuration (six models)}} \\
Gaussian  & 0.059--0.073 & 0.104--0.115 & 0.228--0.245 & 0.022 \\
Gamma     & 0.054--0.063 & 0.103--0.111 & 0.230--0.245 & 0.012 \\
Lognormal & 0.052--0.062 & 0.103--0.109 & 0.231--0.246 & 0.008 \\
\midrule
\multicolumn{5}{l}{\textit{Fragile configuration (BourginMLP)}} \\
Gaussian  & 0.285 & 0.305 & 0.340 & 0.217 \\
Gamma     & 0.219 & 0.250 & 0.305 & 0.167 \\
Lognormal & 0.191 & 0.227 & 0.293 & 0.150 \\
Two-component mixture & 0.093 & 0.140 & 0.245 & 0.056 \\
\bottomrule
\end{tabular}}
\label{tab:appendix:family_calibration}
\end{table}

In the fragile configuration no single distribution family describes the heavy tail of BourginMLP (Table~\ref{tab:appendix:family_calibration}). The best of the three still places $0.23$ of its mass below the empirical 10th percentile, which is the misfit that the fit check shows from the other side, with only $0.25\%$ of the trials at or below the lognormal target (Section~\ref{subsec:fragile_configuration}). Sampling instead from a two-component mixture (components split at $1.5$, the antimode or lowest point of the histogram between its two modes, with a lognormal fitted within each) brings the largest pair error down to $0.06$ and the lower-tail mass to $0.14$. The obstacle is the sample size at which that model can be identified. With a $7\%$ rate of trials above $1.5$, a sample of ten trials contains none of them with probability $0.93^{10} \approx 0.48$ (five trials, $0.70$). The scripts of these checks are released with the code.

\section{Variance-decomposition slicing identity}
\label{sec:Appendix:decomposition_identity}

The two-way decomposition of Section~\ref{subsec:variance_decomposition} can also be expressed in terms of marginal means as
\begin{align*}
\mathrm{SS}_{\text{init}} &= N_{\text{order}} \sum_{i=1}^{N_{\text{init}}} \left( \bar{x}_{i\cdot} - \bar{x}_{\cdot\cdot} \right)^2, \\
\mathrm{SS}_{\text{order}} &= N_{\text{init}} \sum_{j=1}^{N_{\text{order}}} \left( \bar{x}_{\cdot j} - \bar{x}_{\cdot\cdot} \right)^2, \\
\mathrm{SS}_{\text{total}} &= \sum_{i,j} \left( x_{ij} - \bar{x}_{\cdot\cdot} \right)^2, \\
\mathrm{SS}_{\text{residual}} &= \mathrm{SS}_{\text{total}} - \mathrm{SS}_{\text{init}} - \mathrm{SS}_{\text{order}},
\end{align*}
where $x_{ij}$ is the MSE\,$\times\,100$ of the trial at $(\text{init seed } i, \text{ order seed } j)$, $\bar{x}_{i\cdot}$ is the row mean, $\bar{x}_{\cdot j}$ the column mean, and SS denotes a sum of squares.

The three variance components follow directly from the mean squares (each sum of squares divided by its degrees of freedom), as determinism sets the within-cell error variance to zero. They are $\hat\sigma^2_{\text{int}} = MS_{\text{int}}$, $\hat\sigma^2_{\text{init}} = (MS_{\text{init}} - MS_{\text{int}})/35$, and symmetrically for order. No $F$ statistics or $p$-values accompany the decomposition. With one observation per cell, fitting the two main effects and their interaction leaves zero residual degrees of freedom, and there is no error term against which to test the interaction. The main effects could be tested against $MS_{\text{int}}$, but the quantity of interest is the interaction itself. For this reason, the component estimates and their bootstrap intervals are used throughout. This differs from the ablation ANOVAs of Section~\ref{subsec:ablation_tests}, where $N = 800$ trials per cell leave an error term for the $F$-tests and the descriptive use is a choice. The estimates remain subject to the draw of the $35 + 35$ seeds, which the bootstrap intervals quantify. The observed-grid sum-of-squares shares ($\eta^2$) tell the same story as the component shares, differing by at most $0.4$ points in the four models.

Table~\ref{tab:variance_decomposition:slicing} reports the standard deviation of MSE\,$\times\,100$ obtained by slicing the BourginMLP factorial in different ways, which is the breakdown summarized in Section~\ref{subsec:variance_decomposition}. Each single-axis slice is the spread along one axis with the other held fixed, averaged over the choice of the fixed seed. Averaging over the opposite axis instead of holding it fixed gives $\sigma_{\text{init-mean}} = 0.080$ and $\sigma_{\text{order-mean}} = 0.082$, the spreads of the two main effects alone. The paired diagonal, the design the single-stream protocol samples, gives $\sigma = 0.126$, close to the $0.119$ of the full factorial, as expected from independent draws of the joint distribution. On LinearLogistic and ContextDepNet the same exercise leaves the init-only spread close to the full one ($0.062$ and $0.070$, compared with $0.063$ and $0.072$), with order-only spreads of $0.012$ and $0.027$, as expected where the initialization dominates. SparseMLP is closer to BourginMLP, with $0.052$ and $0.045$ compared with $0.066$. The breakdown is most informative when the data order or the interaction carries a non-negligible fraction of the variance.

\begin{table}[tb]
\centering
\caption{Standard deviations of MSE\,$\times\,100$ obtained by slicing the BourginMLP factorial along different axes. The slicing mode determines which sources of variance contribute to the empirical $\sigma$.}
{\footnotesize
\begin{tabular}{lcc}
\toprule
\textbf{Slicing mode} & $n$ (values) & $\sigma$ (MSE\,$\times\,100$) \\
\midrule
init-only (std across 35 inits, averaged over the 35 fixed-order slices)   & 35   & 0.088 \\
order-only (std across 35 orders, averaged over the 35 fixed-init slices) & 35   & 0.090 \\
init-mean (vary inits, mean over 35 orders)    & 35   & 0.080 \\
order-mean (vary orders, mean over 35 inits)   & 35   & 0.082 \\
diagonal (init$_i$ paired with order$_i$, $i = 1 \ldots 35$) & 35 & 0.126 \\
full factorial                                  & 1{,}225 & 0.119 \\
\bottomrule
\end{tabular}}
\label{tab:variance_decomposition:slicing}
\end{table}

\section{Sample size and statistical power}
\label{sec:Appendix:power}

This appendix reports the precision of the headline statistics of the manuscript at the sample sizes used in the main runs. The aim is to make explicit the trade-off between the sample sizes chosen and the size of the effects that the analyses can resolve. These are the sample sizes that a benchmark as cheap to train as CPC18 allows, and they are not proposed as a requirement for other studies (Section~\ref{sec:suggestions}).

\subsection*{Pairwise misranking probability}

The pairwise misranking probability $P(\mathrm{swap}\,|\,N{=}1)$ is the probability that a single run reverses the order given by each model's best run, the statistic defined in Section~\ref{subsec:replication_comparison}. Two sources of variability affect its reported value, and it is useful to keep them separate. The first is the Monte Carlo / Bootstrap \emph{simulation} noise from using a finite number of resamples ($4\times 10^4$). This is a property of the analysis budget, not of the data, and seeding the resampling generator fixes it, so that the estimate is bit-reproducible across reruns although it still carries that error. The second, and the more relevant one, is the \emph{sampling} uncertainty of estimating the statistic from a finite set of $N = 800$ trials per model. It was quantified by resampling the trials. The $800$ trials of each model were resampled with replacement, $P(\mathrm{swap})$ was recomputed under each estimator (a double bootstrap for the Bootstrap estimate, a refitted lognormal for the Monte Carlo one, with the reference order of the full sample held fixed), and $1.96$ times the standard deviation of the resulting distribution is reported as the $95\%$ half-width. Table~\ref{tab:appendix:misranking_precision} reports both estimates and their sampling half-widths for three illustrative pairs. For the pair with no observed overlap (BourginMLP vs.\ BEAST-GB, no BourginMLP trial below the worst BEAST-GB trial) the Bootstrap cannot produce an upper bound, and the rule-of-three bound $3/800 \approx 0.004$ (with no event observed in $n$ samples, the $95\%$ upper bound of its probability is about $3/n$) is reported instead of a degenerate $\pm 0.000$. The fitted lognormals also leave that gap practically empty ($10^{-6}$).

\begin{table}[h]
\centering
\caption{Pairwise misranking probability $P(\mathrm{swap}|N{=}1)$ under Monte Carlo and Bootstrap, and its sampling uncertainty, for representative model pairs at $N = 800$ trials each, in the stable configuration. The point values are computed exactly, over all pairs of trials for the Bootstrap and in closed form from the fitted lognormals for Monte Carlo, which is why they can differ in the third decimal from the simulated values of Section~\ref{subsec:replication_comparison}. Half-width refers to the $95\%$ CI defined above. $^{\dagger}$Rule-of-three bound.}
{\footnotesize
\begin{tabular}{lccccc}
\toprule
 & & \multicolumn{2}{c}{\textbf{Monte Carlo}} & \multicolumn{2}{c}{\textbf{Bootstrap}} \\
\cmidrule(lr){3-4} \cmidrule(lr){5-6}
\textbf{Pair} & $N$ each & $P(\mathrm{swap}|N{=}1)$ & Half-width & $P(\mathrm{swap}|N{=}1)$ & Half-width \\
\midrule
BourginMLP vs.\ PsychForest    & 800 & 0.984 & 0.005 & 0.992 & 0.005 \\
BourginMLP vs.\ BEAST-GB       & 800 & 0.000 & $<0.001$ & 0.000 & $<0.004^{\dagger}$ \\
LinearLogistic vs.\ BourginMLP & 800 & 0.518 & 0.029 & 0.511 & 0.030 \\
\bottomrule
\end{tabular}}
\label{tab:appendix:misranking_precision}
\end{table}

The sampling half-widths range from half a percentage point, for a pair whose order is almost always the same, to three points for a close pair ($\pm0.005$ to $\pm0.030$ under the Bootstrap and $\pm0.005$ to $\pm0.029$ under Monte Carlo), about four to six times larger than the simulation noise ($\approx\pm0.001$ to $\pm0.005$ at $4\times10^4$ resamples) that an estimate based on the resamples alone would report. This means that the headline misranking probabilities of Section~\ref{subsec:replication_comparison} are reproducible to the third decimal by construction (the resampling generator is seeded and the order of the trials is fixed), but those of close pairs should be considered accurate to about $\pm0.03$ given the finite trial budget. The qualitative conclusions hold across the full interval.

\subsection*{Resampling budget}

The budget of $4 \times 10^4$ resamples (Section~\ref{methodology:simulations}) was verified to be adequate for the metric used here and for the scale of the per-model trial samples, by repeating the convergence check of the previous study on the BourginMLP main-run sample, against PsychForest, and on the closest pair of Ablation~BourginMLP cells. The previous study applies that check to the mean and the standard deviation, and here it is applied to the estimated $P(\mathrm{swap}\,|\,N{=}1)$. Its empirical standard error over $30$ repetitions at this replicate budget is between $5 \times 10^{-4}$ and $3 \times 10^{-3}$ for the probabilities of interest, several times below the sampling uncertainty quantified above.

\subsection*{Minimum detectable partial $\eta^2$ in the ablation ANOVAs}

The partial $\eta^2$ of an effect is its sum of squares divided by the sum of that value and the residual sum of squares, that is, the fraction that the effect represents of the variation left once the other factors are removed. For a two-way fixed-effects ANOVA (Section~\ref{methodology:statistics}) at significance level $0.05$ and power $0.80$, the minimum detectable partial $\eta^2$, the smallest effect that the test would detect with that power, depends on the degrees of freedom of the effect and the residual. Table~\ref{tab:appendix:anova_power} gives the values for Ablation~BourginMLP and Ablation~SparseMLP.

\begin{table}[h]
\centering
\caption{Minimum detectable partial $\eta^2$ at significance $0.05$ and power $0.80$ for the two-way ANOVAs of Ablation~BourginMLP and Ablation~SparseMLP (both at $N = 800$ trials per condition). The df columns give the degrees of freedom.}
{\footnotesize
\begin{tabular}{llccc}
\toprule
\textbf{Study} & \textbf{Effect} & Effect df & Residual df & Min.\ detectable partial $\eta^2$ \\
\midrule
Ablation~BourginMLP & batch size $B$                           & 2 & 7191 & $0.0013$ \\
Ablation~BourginMLP & learning rate $\alpha$                   & 2 & 7191 & $0.0013$ \\
Ablation~BourginMLP & $B \times \alpha$ interaction            & 4 & 7191 & $0.0017$ \\
Ablation~SparseMLP & $\varepsilon$                            & 2 & 7191 & $0.0013$ \\
Ablation~SparseMLP & learning rate $\alpha$                   & 2 & 7191 & $0.0013$ \\
Ablation~SparseMLP & $\varepsilon \times \alpha$ interaction  & 4 & 7191 & $0.0017$ \\
\bottomrule
\end{tabular}}
\label{tab:appendix:anova_power}
\end{table}

In Ablation~BourginMLP the batch-size effect (partial $\eta^2$ of $0.003$) and the interaction ($0.012$) are above the detection threshold, whereas the learning-rate main effect ($3 \times 10^{-5}$) is not. That gap is the cancellation described in Section~\ref{subsec:ablation_tests} and not a lack of power, as the learning rate does change the cell means within each row. In Ablation~SparseMLP the smallest effect, the learning rate, is still above the threshold ($0.002$). As a result, the two ablations are not power-limited, that is, their $800$ trials per condition are enough to detect effects of this size. In the fragile configuration the smallest effect, the batch-size main effect of Ablation~BourginMLP (partial $\eta^2$ of $0.0023$), is above the threshold on the reference data and falls to $0.0011$, just below it, on the data trained on the AMD machine (\ref{sec:Appendix:cross_machine}), which places it at the resolution limit of the design.

\subsection*{ICC(3,1) confidence intervals}

Exact confidence intervals for ICC(3,1), the measure of agreement between conditions of Section~\ref{methodology:statistics}, follow from the $F$ statistic $F = MS_R / MS_E$ with $(n-1)$ and $(n-1)(k-1)$ degrees of freedom~\citep{shrout1979intraclass}. With $F_L = F / F_{1-\alpha/2}\left((n-1), (n-1)(k-1)\right)$ and $F_U = F \cdot F_{1-\alpha/2}\left((n-1)(k-1), (n-1)\right)$, the interval is $\left[\frac{F_L - 1}{F_L + k - 1},\; \frac{F_U - 1}{F_U + k - 1}\right]$. The resulting intervals are those of Table~\ref{tab:ablation_tests:icc_summary}. The coefficient is computed after removing the condition effects. This means that the two small but detectable ablation values reflect residual per-seed structure shared between cells and not the main effects themselves. Their low values mean that a seed that does well in one cell does not on average do well in the others (Section~\ref{subsec:ablation_tests}).

\subsection*{Headline statistics at smaller sample sizes}

Table~\ref{tab:appendix:n_convergence} compares the headline statistics computed on the first $100$, $200$ and $400$ seeds of the shared pool with those of the full $N = 800$. None changes qualitatively. Among the means, that of BourginMLP is the most sample-sensitive ($1.022$ at $N = 100$, compared with $1.009$), and it moves by about a tenth of its standard deviation. The fitted $P_{10}$ moves by at most $0.018$, also in BourginMLP.

The best trial is the statistic that keeps changing with the sample. The best BourginMLP trial goes from $0.800$ at $N = 100$ to $0.785$, $0.756$ and $0.719$, whereas the best PsychForest trial is already $0.734$ at $N = 100$. Up to the first $400$ seeds the former does not beat the latter, so the misranking entry keeps the reference order of the full sample. That the best-run order itself changes with the sample is the instability discussed in Section~\ref{subsec:replication_comparison}.

The shares of the ablation grids behave according to their size. The dominant share of Ablation~SparseMLP moves from $53.7$ to $50.3\%$, whereas the small interaction share of Ablation~BourginMLP nearly triples between $N = 100$ and $N = 800$. That share depends on how many trials of the heavy upper tail enter the sample, as the cell $(B{=}16, \alpha{=}10^{-2})$ has $3$ trials above $1.5$ among the first $100$ seeds and $59$ among the $800$. Over $2{,}000$ random subsets of the trials, drawn without replacement, the interaction share follows the number of those trials (Spearman $\rho = 0.83$ at $N = 100$), and its central $95\%$ goes from $0.39$ to $2.91\%$ at $N = 100$ and from $0.74$ to $1.76\%$ at $N = 400$. The corresponding ranges of the share of $\varepsilon$ are $45.5$ to $54.8\%$ and $48.6$ to $52.1\%$.

What a larger sample mainly improves is the comparison between models with nearly tied means. Over the same subsets, the order of the six models by the mean coincides with that of the full sample in $49$, $60$ and $74\%$ of the cases at $N = 100$, $200$ and $400$, and the order by $P_{10}$ in $84$, $93$ and more than $99\%$. The best cell of each ablation by the mean, in contrast, is recovered in at least $98.6\%$ of the subsets at $N = 100$ and in all of them from $N = 200$ on. Part of this agreement comes from the subsets sharing trials with the full sample, especially at $N = 400$. Within that limit, the statistics of a single model and the best cell of a grid settle with a few hundred trials or fewer, and the larger sample mainly serves the comparisons between nearly tied models and the estimates of small shares.

\begin{table}[h]
\centering
\caption{Headline statistics on the first $N$ seeds of the shared pool, in the stable configuration. Mean, standard deviation and $P_{10}$ in MSE\,$\times\,100$. The misranking entry is the exact independent-pairs estimate of $P(\mathrm{swap}|N{=}1)$ for BourginMLP vs.\ PsychForest (Section~\ref{subsec:replication_comparison}), with the reference order of the full sample. The ablation entries are the largest factor share of each grid.}
{\footnotesize
\begin{tabular}{lcccc}
\toprule
\textbf{Statistic} & $N = 100$ & $N = 200$ & $N = 400$ & $N = 800$ \\
\midrule
BEAST-GB mean (std)        & 0.570 (0.007) & 0.570 (0.007) & 0.570 (0.007) & 0.570 (0.007) \\
PsychForest mean (std)     & 0.772 (0.013) & 0.773 (0.013) & 0.773 (0.013) & 0.773 (0.013) \\
LinearLogistic mean (std)  & 1.000 (0.066) & 0.996 (0.069) & 0.997 (0.066) & 0.998 (0.067) \\
ContextDepNet mean (std)   & 0.899 (0.082) & 0.900 (0.078) & 0.897 (0.073) & 0.898 (0.071) \\
BourginMLP mean (std)      & 1.022 (0.120) & 1.021 (0.120) & 1.017 (0.127) & 1.009 (0.122) \\
SparseMLP mean (std)       & 0.901 (0.063) & 0.903 (0.065) & 0.902 (0.064) & 0.901 (0.065) \\
\midrule
BEAST-GB $P_{10}$          & 0.561 & 0.561 & 0.561 & 0.561 \\
PsychForest $P_{10}$       & 0.756 & 0.756 & 0.756 & 0.757 \\
LinearLogistic $P_{10}$    & 0.917 & 0.909 & 0.915 & 0.914 \\
ContextDepNet $P_{10}$     & 0.796 & 0.803 & 0.806 & 0.810 \\
BourginMLP $P_{10}$        & 0.878 & 0.875 & 0.863 & 0.860 \\
SparseMLP $P_{10}$         & 0.821 & 0.822 & 0.821 & 0.819 \\
\midrule
$P(\mathrm{swap}|N{=}1)$, BourginMLP--PsychForest & 1.000 & 0.999 & 0.993 & 0.992 \\
ICC(3,1), six-model pool   & 0.003 & 0.021 & 0.015 & 0.017 \\
Ablation~BourginMLP, interaction $\eta^2$ (\%) & 0.4 & 1.0 & 1.4 & 1.2 \\
Ablation~SparseMLP, $\varepsilon$ $\eta^2$ (\%)    & 53.7 & 52.7 & 50.7 & 50.3 \\
\bottomrule
\end{tabular}}
\label{tab:appendix:n_convergence}
\end{table}

\FloatBarrier
\section{Software environment and replication across machines}
\label{sec:Appendix:software}
\label{sec:Appendix:cross_machine}

This appendix gives the software environment of the study and details the cross-machine replication summarized in Section~\ref{subsec:cross_machine}. The replication concentrates on the fragile configuration, which is where differences between machines appear, as the stable configuration shows none on the arithmetic paths tested. Like the factorial decomposition, this replication is an illustration made possible by the low cost of these models, and it is not proposed as a step for each study (Section~\ref{sec:suggestions}).

\subsection*{Software environment}

The reference machine, on which the main results were produced, runs:

\begin{itemize}
    \item Python 3.12, PyTorch 2.10 run on the CPU, NumPy 2.2, SciPy 1.17, scikit-learn 1.8, XGBoost 3.2, statsmodels 0.14.
    \item R 4.3.3, used only to precompute the BEAST features (script \texttt{precompute\_features.R}).
    \item Operating system: Linux, kernel 6.x; eight logical cores; no GPU.
    \item \texttt{OMP\_NUM\_THREADS=1}, \texttt{MKL\_NUM\_THREADS=1}, \texttt{OPENBLAS\_NUM\_THREADS=1} pinned at process start, together with \texttt{torch.set\_num\_threads(1)}, to keep each trial single-threaded and deterministic.
\end{itemize}

Table~\ref{tab:methodology:training_times} reports the per-trial wall-clock training time for each architecture of the main run, together with the serial cost of each experiment on a single CPU core, in the stable configuration. The median time per trial is at most $7.2\,\mathrm{s}$, and the most costly experiment, Ablation~SparseMLP, takes $16.3\,\mathrm{h}$ in serial.

\begin{table}[tb]
\centering
\caption{Per-trial training time (single CPU core) and total serial cost per experiment in the stable configuration, measured on the two machines of the reference arithmetic path ($N$ as in Table~\ref{tab:methodology:sample_sizes}). LinearLogistic is the slowest network of the main run because of its longer patience (Section~\ref{methodology:data_generation}). The fragile configuration, with its longer trajectories, totals about $93$ single-core hours, with a median of $10.5\,\mathrm{s}$ per BourginMLP trial in the main run.}
{\footnotesize
\begin{tabular}{lccc}
\toprule
\textbf{Experiment / model} & \textbf{$N$} & \textbf{Median (max) time per trial} & \textbf{Serial total time} \\
\midrule
Main run: LinearLogistic & 800 & 7.2\,s (14\,s)   & 1.6\,h \\
Main run: BourginMLP     & 800 & 2.8\,s (25\,s)   & 0.7\,h \\
Main run: ContextDepNet  & 800 & 2.4\,s (4\,s)    & 0.5\,h \\
Main run: SparseMLP      & 800 & 5.1\,s (9\,s)    & 1.2\,h \\
Main run: PsychForest    & 800 & 0.9\,s (2\,s)    & 0.2\,h \\
Main run: BEAST-GB       & 800 & 0.3\,s (0.6\,s)  & 0.1\,h \\
\midrule
Ablation~BourginMLP (9 conditions)             & 7{,}200 & 5.4\,s (63\,s)  & 13.3\,h \\
Grid-sensitivity column (3 conditions)         & 2{,}400 & 5.0\,s (22\,s)  & 3.7\,h \\
Ablation~SparseMLP (9 conditions)             & 7{,}200 & 7.0\,s (34\,s)  & 16.3\,h \\
Variance decomposition (4 NN)    & 4{,}900 & 4.8\,s (45\,s)  & 6.6\,h \\
\bottomrule
\end{tabular}}
\label{tab:methodology:training_times}
\end{table}

\subsection*{Design and machine inventory}

The replication of the fragile configuration proceeds in three layers. Six conditions were re-trained (BourginMLP at $(B{=}32, \alpha{=}10^{-3})$ and $(B{=}16, \alpha{=}10^{-4})$, SparseMLP at $(\varepsilon{=}20, \alpha{=}10^{-3})$ and $(\varepsilon{=}40, \alpha{=}10^{-4})$, ContextDepNet and BEAST-GB), with $800$ trials planned per condition, on six additional machines: five Intel systems spanning four CPU generations and three Ubuntu releases, and a Raspberry Pi 5. Four further configurations forced the \texttt{torch} CPU-capability tier below the native one. Each machine in Table~\ref{tab:appendix:machines} rebuilt the environment described above from the same locked dependency list and regenerated the seed pool locally, with no state copied between machines. The pools are generated with NumPy and are platform-independent, which means that each machine, including the ARM one, regenerates the identical pool. A fingerprint probe, cheap enough to run anywhere, then extended the coverage to $71$ public cloud sessions whose hardware we did not choose. The probe flagged one processor as distinct from all laboratory machines, an AMD Zen 2. That machine received a full sweep of $16{,}000$ trials over $20$ conditions. The three layers add $47{,}978$, $71$ and $16{,}000$ items respectively (the first is $22$ trials short of the planned $48{,}000$, with no condition missing more than five). The tier-forcing mechanism and the probe are described below.

\begin{table}[h]
\centering
\caption{Machine inventory of the cross-machine replication. The tier column is the CPU-capability tier selected by \texttt{torch} at import time. The dispatch column is the instruction set of the linear-algebra kernels the machine actually uses, which is an independent decision; it was read from the library's load-time banner on the two cloud groups and on the forced runs, and derived from the tier and the vendor on the remaining laboratory machines, whose results are bit-identical to a probed machine of the same path. The AVX-512 flag subsets differ between the three AVX512 machines, yet \texttt{torch} classifies them identically and their results are bit-identical, which is consistent with both dispatchers depending on the small subset of flags their kernels require and not on the full flag string. The last two rows are public cloud sessions whose hardware was not selected by us: the Intel one comprises $66$ sessions with distinct container hostnames, verified by fingerprint only, while the AMD one was additionally used for the full $16{,}000$-trial sweep. The host allocation behind a cloud session is not observable from inside it, so sessions are reported and not hosts.}
{\scriptsize
\begin{tabular}{lllll}
\toprule
\textbf{Role} & \textbf{CPU} & \textbf{Native tier} & \textbf{Dispatch} & \textbf{OS / kernel} \\
\midrule
Reference  & Intel i7-1165G7 (Tiger Lake)             & AVX512  & AVX512  & Ubuntu 24.04 / 6.17 \\
Comparison & Intel i7-11700 (Rocket Lake)             & AVX512  & AVX512  & Ubuntu 20.04 / 5.15 \\
Comparison & Intel i9-10900X (Cascade Lake-X)         & AVX512  & AVX512  & Ubuntu 20.04 / 5.15 \\
Comparison & Intel i5-9400F (Coffee Lake)             & AVX2    & AVX2    & Ubuntu 20.04 / 5.15 \\
Comparison & Intel i9-14900KF (Raptor Lake Refresh)   & AVX2    & AVX2    & Ubuntu 22.04 / 6.8 \\
Comparison & Intel i9-14900KF (Raptor Lake Refresh)   & AVX2    & AVX2    & Ubuntu 24.04 / 6.17 \\
Comparison & Raspberry Pi 5, Cortex-A76 (aarch64)     & DEFAULT & OpenBLAS & Ubuntu 24.04 / 6.8 \\
Cloud, fingerprint & Intel Xeon (Broadwell-EP), $66$ sessions & AVX2 & AVX2 & Linux 6.12 / glibc 2.35 \\
Cloud, full sweep  & AMD EPYC 7B12 (Zen 2)            & AVX2    & generic & Linux 6.12 / glibc 2.35 \\
\bottomrule
\end{tabular}}
\label{tab:appendix:machines}
\end{table}

\subsection*{Arithmetic paths}

The unit of exact replication is the arithmetic path, which the tier label describes only in part. On this pipeline the arithmetic path (Section~\ref{methodology:reproducibility}) is decided by two dispatchers acting independently: the dispatcher inside \texttt{torch} itself, and the one inside the linear-algebra library that computes the dense products. The CPU model does not determine either of them, and \texttt{torch} reports which library is linked but not which of its kernel paths that library selects at run time.

Machines that carry the same label can compute differently, and for this reason the study groups them by a fingerprint of what they compute. A probe script records, in about half a second, the CPU model, vendor and flags, the \texttt{torch} CPU-capability tier, the instruction set that the linear-algebra library announces when it loads, and two hashes of a BourginMLP instance. The two hashes are taken from its weights immediately after seeded initialization and from its weights after a fixed short training run. The same source file runs in the laboratory and on the cloud sessions, as two copies of the fingerprint code could drift, and a drifted fingerprint would invalidate all comparisons it feeds without warning. The training step of the probe is deliberately minimal, a couple of hundred fixed optimizer steps on synthetic inputs with no validation set and no early stopping. Matching fingerprints should therefore be considered as placing two machines in the same arithmetic path, not as certifying that an eight-hundred-trial sweep would agree between them. Table~\ref{tab:appendix:fingerprints} gives the resulting groups over the $74$ probes collected.

\begin{table}[h]
\centering
\caption{Fingerprint groups over the $74$ CPU probes. Hashes are truncated to eight hexadecimal digits.}
{\scriptsize
\begin{tabular}{lcllll}
\toprule
\textbf{Group} & \textbf{Probes} & \textbf{Vendor} & \textbf{Tier} & \textbf{Initial hash} & \textbf{Trained hash} \\
\midrule
Cloud Xeon (Broadwell-EP)   & 66 & Intel & AVX2    & \texttt{87fc1012} & \texttt{9b090c35} \\
Cloud AMD EPYC 7B12 (Zen 2) & 5  & AMD   & AVX2    & \texttt{87fc1012} & \texttt{5d99b98f} \\
i7-11700 forced to AVX2     & 1  & Intel & AVX2    & \texttt{87fc1012} & \texttt{9b090c35} \\
i7-11700 native             & 1  & Intel & AVX512  & \texttt{87fc1012} & \texttt{53d9bee6} \\
i7-11700 forced to DEFAULT  & 1  & Intel & DEFAULT & \texttt{052c32b4} & \texttt{7a68f86a} \\
\bottomrule
\end{tabular}}
\label{tab:appendix:fingerprints}
\end{table}

At import time, \texttt{torch} selects a CPU-capability tier from the instruction sets the processor offers (\texttt{AVX512}, \texttt{AVX2} or \texttt{DEFAULT} on x86, reported by \texttt{torch.\_\_config\_\_.show()}). Within a single CPU vendor, that tier, and not the physical CPU, is the unit of exact reproducibility. Machines with different CPU generations, kernels and Ubuntu releases that share a tier reproduce each trial MSE bit-identically, in all six conditions, on all shared seeds and in all pairwise comparisons within the tier. This includes a machine whose AVX-512 flag set is a reduced subset of the reference machine's, and it includes the forced runs, where a machine forced down to \texttt{AVX2} reproduces the native \texttt{AVX2} machines bit for bit. The equivalence extends well beyond the machines we control, as $66$ cloud sessions, on hardware, an operating-system image and a virtualization layer we did not choose, and on a CPU generation we do not own, reproduce the trained-weight fingerprint of the laboratory \texttt{AVX2} group exactly (Table~\ref{tab:appendix:fingerprints}).

The tier label alone, however, does not identify the arithmetic path. Five further cloud sessions ran on an AMD EPYC 7B12 (Zen 2). \texttt{torch} labels it \texttt{AVX2}, the same label as the Intel group, yet not one of its $800$ BourginMLP trials matches that group bit-exactly. The evidence localizes the divergence instead of only inferring it. The two machines produce identical \emph{initial} weights, which means that all that differs happens after initialization, and the library announces a different kernel path on each vendor, which places the divergence in the dense products. The attribution could not be closed by removing that library from the pipeline, as Section~\ref{subsec:limitations} notes. The fingerprints above and the controls described below establish this, including the check that the vendor-generic path cannot be reached on Intel silicon by lowering the instruction set. As a practical consequence, the output of \texttt{torch.\_\_config\_\_.show()} describes only one of the two dispatchers, and a research group that wants to compare trials bit for bit can record the pair, not the tier alone (Section~\ref{subsec:reproducibility_checklist}).

The tier is forced with two environment variables, which act on different halves of the pipeline. \texttt{ATEN\_CPU\_CAPABILITY} redirects \texttt{torch}'s own ATen kernels, and the reported tier follows it. \texttt{MKL\_ENABLE\_INSTRUCTIONS} redirects the MKL GEMM behind \texttt{nn.Linear}, which carries an independent CPU dispatcher. Both are set in the forced runs so that the reported tier and the arithmetic agree, but their effects separate cleanly when varied one at a time. Setting only \texttt{MKL\_ENABLE\_INSTRUCTIONS=AVX2} on an \texttt{AVX512} machine already reproduces the forced-\texttt{AVX2} trained fingerprint, while setting only \texttt{ATEN\_CPU\_CAPABILITY=avx2} leaves the trained fingerprint at its native \texttt{AVX512} value. Conversely, setting only \texttt{ATEN\_CPU\_CAPABILITY=default}, with the linear-algebra library untouched, is enough to change the initial weight hash. That change is confined to the fill used for normally distributed tensors. A uniform fill under the same seed is unaffected, and so is a normal fill shorter than the sixteen elements at which the vectorized path is taken. This means that, for these dense architectures, the GEMM dispatch determines the trained result and the ATen tier determines the initialization.

Four forced runs were produced this way: the i7-11700 forced to \texttt{AVX2} and to \texttt{DEFAULT}, and the i5-9400F and one i9-14900KF forced to \texttt{DEFAULT}. Before each forced run, the resulting tier was read back from \texttt{torch.\_\_config\_\_.show()} and recorded, together with the CPU flags, kernel and library versions, in a per-run machine-information file, and the data deposit summarizes these files in its machine inventory. Two scope notes apply. First, no machine in the study runs the x86 \texttt{DEFAULT} tier natively, so that group consists of three forced runs on three different CPUs. The check that a forced tier reproduces native results relies on the \texttt{AVX2} case described above. Second, the ARM machine shares the \texttt{DEFAULT} label but not the results, as it matches none of the forced x86 group's trials. The tier label is a within-vendor and within-instruction-set concept. Other components of the same build carry dispatchers of their own, oneDNN among them. They were left at their defaults throughout this study, and a research group that compares trials bit for bit may want to record these settings as well.

The vendor dispatch was established from the startup banner of the linear-algebra library, which names the instruction set it actually dispatches. On the Intel cloud hosts it names the \texttt{AVX2} kernel path, whereas on the AMD sessions it names the vendor-generic path even though Zen~2 provides \texttt{AVX2}, which is consistent with the library choosing its kernels from the vendor string. Two controls bound this interpretation. Sweeping \texttt{MKL\_ENABLE\_INSTRUCTIONS} on Intel silicon through \texttt{AVX512}, \texttt{AVX2}, \texttt{AVX} and \texttt{SSE4\_2}, which on this build selects three distinct kernel paths as the last two resolve to the same one, never reaches the vendor-generic path, and none of the resulting fingerprints matches the AMD one. And varying the two dispatchers one at a time separates their roles, as described above for the two environment variables. These controls can be repeated with \texttt{scripts/variance\_check/dispatcher\_controls.py} of the code repository, which also holds the results of a run on an Intel \texttt{AVX512} machine with the CPU-only \texttt{torch} build. Its native and forced cases reproduce the corresponding fingerprints of Table~\ref{tab:appendix:fingerprints}.

The initial-hash column of Table~\ref{tab:appendix:fingerprints} also isolates a mechanism that the trial-level comparison alone would not separate. The \texttt{AVX512} and \texttt{AVX2} groups, and the AMD group with them, share the initial hash, and for those groups the divergence is purely an accumulation-order effect in training. The \texttt{DEFAULT} group does not. Its models start from different weights under the same seed, because the vectorized fill used to draw normally distributed tensors is not taken on that tier, and the divergence is not only a matter of arithmetic during training.

\subsection*{Results in the stable configuration}

The stable configuration was produced on the reference machine and on the Intel i7-11700 of Table~\ref{tab:appendix:machines}, which share the reference arithmetic path. Their trials agree exactly, as re-training cells of each decomposition grid on the other machine shows (Section~\ref{methodology:decomposition}). On the i7-11700, the main run of the four networks was repeated with the \texttt{AVX2} kernels and with the \texttt{DEFAULT} tier, both forced with the two environment variables described above, and the BourginMLP decomposition grid with the \texttt{AVX2} kernels. Each trial agrees with the reference to within $4 \times 10^{-6}$ MSE\,$\times\,100$, with unchanged ranks (Spearman $1.000$), and $P_{10}$, the mean and the decomposition components are unchanged. The minimum of each test curve, the readout of the fragile configuration, agrees to the same precision. The rest of this appendix concerns the fragile configuration.

\subsection*{Per-seed results in the fragile configuration}

Across arithmetic paths, the outcome splits by architecture. BEAST-GB produces bit-identical MSE values on all machines and all shared seeds, including the ARM and AMD ones, which makes the leaderboard anchor fully portable. SparseMLP and ContextDepNet are not bit-identical across paths, matching on $9$ to $25\%$ of seeds, but where they differ they differ only at the level of floating-point rounding (maximum relative difference below $5 \times 10^{-6}$ over all pairs of paths and all seeds), which alters no reported digit and leaves their per-seed ordering intact (Spearman $\rho = 1.00$, seed-pair inversions below $0.01\%$). BourginMLP is the exception, as across paths the fraction of bit-identical trials falls to at most $0.25\%$ of the seeds in both of its conditions.

Among the six conditions re-trained on all paths the sensitivity is limited to BourginMLP, and it does not seem to be related to the length of the accumulation. SparseMLP applies its mask to a dense weight tensor (Section~\ref{methodology:models}), which means that it issues matrix products of exactly the same dimensions, and with the same reduction lengths, as BourginMLP. If the length of the accumulation were the relevant factor, the two would behave alike. They differ in how long they train and in how consistently they stop at the same epoch. BourginMLP reaches its best test MSE at a median epoch of $202$ in the main condition and $383$ in the cell $(B = 16, \alpha = 10^{-4})$, compared with $4$ and $26$ for the two SparseMLP conditions and $28$ for ContextDepNet. Across paths, the selected epoch is identical on all SparseMLP and ContextDepNet seeds, whereas it changes on about $72\%$ of BourginMLP seeds in the main condition and $34\%$ in that cell, and those seeds carry between $97$ and $100\%$ of the total squared difference between paths. This means that the proximate cause seems to be a discrete model-selection step resolving differently once the trajectory is perturbed, with the arithmetic path supplying the perturbation. The present model pool does not separate which property of the network makes a trajectory that sensitive (layer width, activation or simply the number of optimizer steps taken), and this would need a purpose-built control. This explanation does not extend to the divergent cells of the AMD sweep, as the cells with $\alpha = 10^{-2}$ select an early epoch (median of $2$ to $5$ for BourginMLP and $3$ for SparseMLP at $\varepsilon = 40$) and are the most sensitive of all (Spearman $\rho$ from $0.05$ to $0.14$). The sensitivity is therefore not tied to one architecture, and it does not come from reading the minimum of the test curve alone. In the stable configuration that same readout agrees across the paths tested and the same architectures are not sensitive, which points to the initialization of the fragile configuration.

For BourginMLP, per-seed values change across arithmetic paths while the distribution is preserved. This divergence is not a perturbation of the last digits. The per-seed differences between two paths have a standard deviation larger than the training-seed spread itself, and among the closest $10\%$ of seed pairs about $45\%$ swap order from one path to another. In the two-way decomposition of Section~\ref{methodology:decomposition}, relabeled seed $\times$ machine, that divergence falls in the seed $\times$ machine interaction and not in a systematic machine effect. A different arithmetic path does not make the model better or worse on average, but it changes which seeds produce the favorable trials.

The per-seed quantities summarized above are, for the main condition, a standard deviation of the between-path differences of $0.61$ to $0.70$ MSE\,$\times\,100$, compared with a training-seed standard deviation of $0.48$, a Spearman correlation between the paired per-seed values of $0.60$ to $0.69$, and a share of the seed $\times$ machine interaction of $39$ to $46\%$. That share is a per-seed pairwise statistic between two trials of the same model on two machines, and it is not comparable with the best-run misranking probabilities of Section~\ref{subsec:replication_comparison}, which compare different models under a best-run reference order. The systematic machine term is negligible, although its sum-of-squares share is not the statistic that shows this, as with two machines it carries a single degree of freedom and is small by construction. The informative bound is the paired mean shift reported below.

The AMD path is worth comparing with the others on this point, because it helps to clarify whether the shift has a consistent sign. The interaction share it shows with respect to the reference ($40.5\%$) is of the same size as that of a machine on a different tier ($43.8\%$ for the \texttt{AVX2} group), even though \texttt{torch} labels it identically. At the same time it moves the upper percentiles in the \emph{opposite} direction to the \texttt{AVX2} group, by $-7.1\%$ at the 90th percentile of MSE and $-12.2\%$ at the 95th, compared with $+4.3\%$ and $+19.7\%$. The two remaining paths split as well, with $-2.1\%$ and $-4.4\%$ for the forced x86 \texttt{DEFAULT} tier and $+2.3\%$ and $+3.9\%$ for the ARM one. Opposite signs across arithmetic paths seem to indicate sampling noise and not a hardware bias, and they point in the same direction as the absence of a systematic machine effect noted above. With a single comparison arithmetic path, that positive shift would have admitted the less comfortable interpretation that different hardware inflates the tail, whereas the four paths split evenly at these two percentiles.

\subsection*{Distribution-level results in the fragile configuration}

None of these per-seed differences is visible at the aggregate level. Unpaired tests detect no difference between any comparison arithmetic path and the reference in center, spread or shape (Mann--Whitney $p \ge 0.50$, Levene $p \ge 0.20$, Kolmogorov--Smirnov $p \ge 0.79$, respectively; $N = 800$ per machine). The seed-paired comparison, which removes the seed variance and is far more sensitive, does not resolve a shift either, and bounds it within $\pm 0.08$ MSE\,$\times\,100$ at $90\%$.

Across the four paths, the seed-paired comparison gives Wilcoxon $p \ge 0.33$ and paired $t$-test $p \ge 0.16$: the mean shift is at most $+0.034$ MSE\,$\times\,100$, that is, $3.3\%$ of the mean and $7\%$ of the seed standard deviation. With the two one-sided tests (TOST) of Section~\ref{subsec:replication_comparison}, which consider two results equivalent when the $90\%$ confidence interval of their paired difference stays within a margin $\delta$, equivalence holds at a $\delta = 0.10$ margin (twice the coarser margin of Section~\ref{subsec:replication_comparison}) for all four comparison arithmetic paths, and at $\delta = 0.05$ for the ARM one, while the other three intervals exceed that margin by $0.024$, $0.002$ and $0.001$. Failing to establish the finer margin is a resolution limit, not evidence of a shift, as the interaction noise ($\sigma_{\text{diff}} \approx 0.7$) widens the intervals. The BourginMLP cell $(B = 16, \alpha = 10^{-4})$ behaves the same way (mean shift at most $2.2\%$, all paired tests non-significant at $p \ge 0.10$), with intervals within $\pm 0.13$ that leave both margins unresolved at $N = 800$, as its seed spread is three times larger.

\begin{figure}[tb]
\centering
\includegraphics[width=0.98\textwidth]{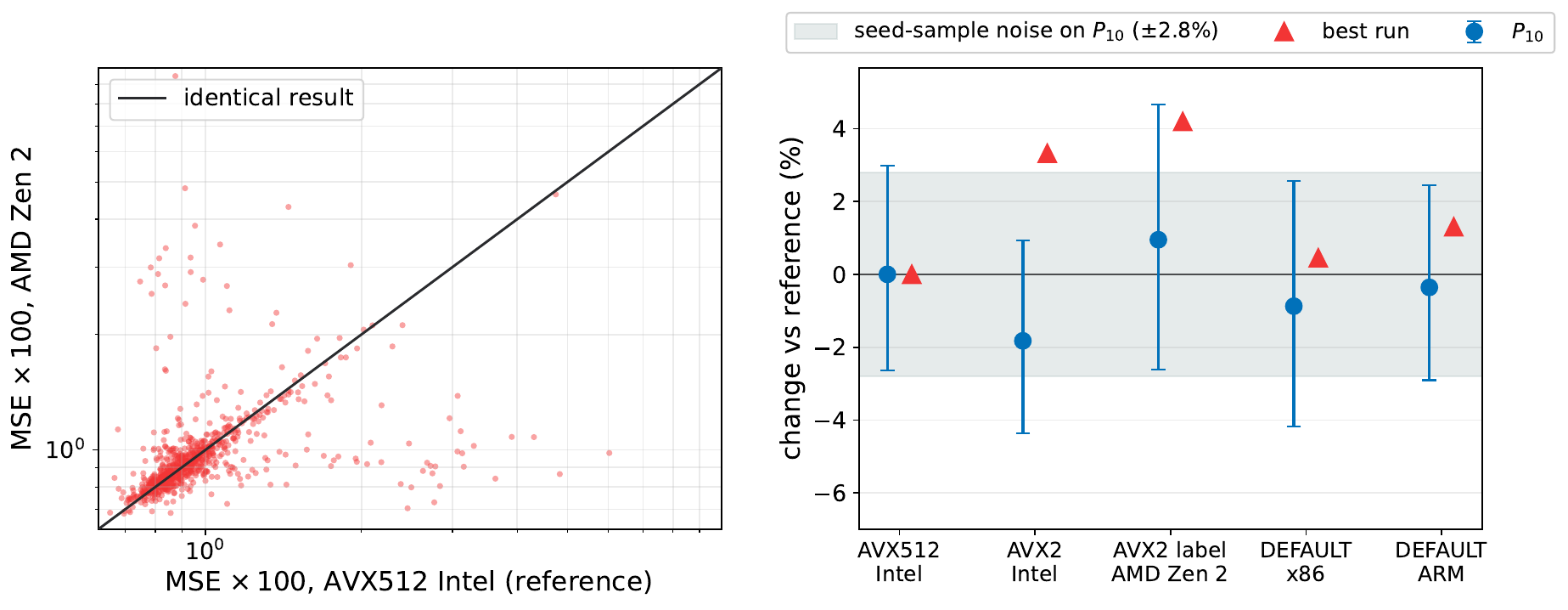}
\caption{Transfer of per-seed values and of summary statistics across arithmetic paths, for BourginMLP in its main condition in the fragile configuration ($N = 800$ shared seeds). \textbf{Left:} the MSE\,$\times\,100$ of each seed on the reference path against its value on the AMD path, with the line of equal results. A tight cloud on that line would mean the seed reproduces; instead the values scatter by more than the training-seed spread itself. \textbf{Right:} the change of $P_{10}$ and of the best run on each path, relative to the reference. The shaded band is the half-width of the bootstrap $95\%$ CI of $P_{10}$ on the reference, that is, the uncertainty the finite seed sample already contributes at this $N$. All the $P_{10}$ values lie inside that band with overlapping intervals, while the best run leaves it on two of the four paths (Intel \texttt{AVX2} and AMD Zen 2).}
\label{fig:cross_machine:transfer}
\end{figure}

The distributional summary transfers across arithmetic paths, although not all statistics transfer equally. As shown in Figure~\ref{fig:cross_machine:transfer}, on the most hardware-sensitive of the six conditions re-trained on all paths, the per-seed values scatter around the line of equal results (left), whereas $P_{10}$ stays inside the sampling band of the reference and the best run leaves it on two of the four paths (right). Table~\ref{tab:cross_machine:reporting} recomputes the variance-aware summary of Section~\ref{subsec:standardizing_comparisons} independently on each arithmetic path.

Relative to the reference, $P_{10}$ moves by at most $1.8\%$, and the bootstrap $95\%$ CIs of the five rows overlap. The same holds with far more margin for the three other architectures. This is the condition whose fit does not validate (Section~\ref{subsec:fragile_configuration}), and its target is not one a study should rely on. It is kept here because it is the most hardware-sensitive of those six conditions and, as a result, the hardest test of portability among them. The mean moves by up to $3.3\%$ and the standard deviation by up to $16\%$, both pulled by the heavy upper tail. The value of the best run moves by up to $4.2\%$ here and up to $7.3\%$ in the cell $(B = 16, \alpha = 10^{-4})$, and it usually stops being produced by the same seed. The five rows hold four distinct best seeds in this condition and three in that cell, and in both conditions the two \texttt{DEFAULT} paths disagree with all other rows and with each other. This means that, among the statistics a study reports as its result, the best run, which a single-run leaderboard publishes, depends the most on the machine that produced it ($4.2\%$, compared with $3.3\%$ for the mean), and the lower-tail percentile recommended in Section~\ref{sec:suggestions} the least ($1.8\%$).

\begin{table}[tb]
\centering
\caption{Variance-aware summary of BourginMLP in the fragile configuration (main condition, $N = 800$ shared seeds, MSE\,$\times\,100$) recomputed independently per arithmetic path. Each machine on a path reproduces its row bit-identically on the seeds it ran, so these five rows are the complete set of distinct outcomes across the eight machines, and the four forced configurations of three of them, that contributed trials. The Intel cloud sessions are not represented: they were verified by fingerprint and ran no trials of their own, so quoting figures for them would restate the laboratory \texttt{AVX2} row without adding a measurement. Brackets give the bootstrap $95\%$ CI of $P_{10}$. The last column is the seed that produced the best run of the row.}
{\footnotesize
\begin{tabular}{lccccc}
\toprule
 & \multicolumn{4}{c}{\textbf{MSE\,$\times\,100$}} & \\
\cmidrule(lr){2-5}
\textbf{Arithmetic path (runs)} & \textbf{Mean} & \textbf{Std.~dev.} & \textbf{Best} & $P_{10}$ [95\% CI] & \textbf{Best seed} \\
\midrule
\texttt{AVX512}, Intel (reference + 2 machines) & 1.032 & 0.480 & 0.654 & 0.675 [0.657--0.695] & 715389675 \\
\texttt{AVX2}, Intel (3 machines + 1 forced)      & 1.066 & 0.549 & 0.676 & 0.663 [0.646--0.681] & 715389675 \\
\texttt{AVX2} label, AMD Zen 2 (cloud) & 1.017 & 0.510 & 0.681 & 0.682 [0.658--0.707] & 1688685383 \\
\texttt{DEFAULT}, x86 (3 forced) & 1.043 & 0.556 & 0.657 & 0.669 [0.647--0.692] & 3637313944 \\
\texttt{DEFAULT}, ARM (Raspberry Pi 5) & 1.047 & 0.492 & 0.663 & 0.673 [0.656--0.692] & 1472390359 \\
\bottomrule
\end{tabular}}
\label{tab:cross_machine:reporting}
\end{table}

The practical question for a change of environment is not whether the numbers move, but whether they move enough to matter next to the uncertainty the study already declares. Table~\ref{tab:cross_machine:floor} answers it for the recommended statistic. In all six conditions the seed sample is the larger term. It is in fact the only term we can resolve. The individual shifts are of the same order as the interval of the estimate itself. For this reason, the second column can be considered a bound on an effect we cannot separate from zero, and not a measured hardware shift. Four of the six rows are zero at this precision, and the comparison carries evidence only for the two BourginMLP conditions. The full sweep on the AMD path gives the same picture in $17$ of its $20$ conditions. The exceptions are three BourginMLP cells where the shift exceeds the half-width of the reference: $-1.9$ and $+2.3\%$ in the divergent column, and $-5.0\%$ at $(B = 16, \alpha = 10^{-3})$, whose fit does not validate.

The consequence for a research group replicating the study is that the resolution of a $P_{10}$ comparison is limited, on a fixed test set, by the number of training trials and not by the machine. The half-widths in Table~\ref{tab:cross_machine:floor} belong to a single estimate at $N = 800$, so a research group reporting fewer trials cannot import them. The ordering of the two terms transfers, but the numbers do not, and the seed budget dominates the environment by more as it shrinks.

\begin{table}[tb]
\centering
\caption{The two contributions to the resolution of a $P_{10}$ comparison, at the $N = 800$ of this study. The second column is the largest absolute $P_{10}$ shift observed across the four comparison arithmetic paths (Intel \texttt{AVX2}, AMD Zen 2, forced x86 \texttt{DEFAULT} and ARM) relative to the reference; each individual shift has a paired bootstrap interval of roughly $\pm 1.5$ to $\pm 4.3\%$ that contains zero. The third column is the half-width of the bootstrap $95\%$ CI of $P_{10}$ on the reference ($5{,}000$ resamples), the uncertainty already contributed by the finite seed sample.}
{\footnotesize
\begin{tabular}{lcc}
\toprule
\textbf{Condition} & \textbf{Max.\ $|\Delta P_{10}|$ across paths} & \textbf{Seed-sample CI half-width} \\
\midrule
BourginMLP, $B = 32$, $\alpha = 10^{-3}$  & 1.8\% & 2.8\% \\
BourginMLP, $B = 16$, $\alpha = 10^{-4}$  & 0.9\% & 3.1\% \\
SparseMLP, $\varepsilon = 20$, $\alpha = 10^{-3}$   & 0.0\% & 1.2\% \\
SparseMLP, $\varepsilon = 40$, $\alpha = 10^{-4}$   & 0.0\% & 2.3\% \\
ContextDepNet                             & 0.0\% & 1.3\% \\
BEAST-GB                                  & 0.0\% & 0.1\% \\
\bottomrule
\end{tabular}}
\label{tab:cross_machine:floor}
\end{table}

The same conclusion holds for the use of $P_{10}$ as a threshold, as in Section~\ref{subsec:informed_training}. Taking the reference machine's $P_{10}$ as a fixed target and asking what fraction of another machine's trials reach it, the answer is $9.3$ to $10.4\%$ for the four conditions whose fit validates, compared with the nominal $10\%$, and identical to within a tenth of a point across the four comparison arithmetic paths. As a result, a target calibrated on one machine still selects the intended fraction on another. The two BourginMLP conditions are at $0.1$ and $6\%$ instead, which is the miscalibration of their own fit carried across unchanged and not an effect of the hardware. The same shortfall appears on the reference machine that produced the target.

The comparison also clarifies the choice of $P_{10}$. Its behavior across machines does not single it out, as no percentile shift across paths is resolvable at $N = 800$ under a paired resampling. The reason to choose it is estimability, that is, it is a favorable quantile that a handful of trials can still locate once a distribution has been fitted (Section~\ref{subsec:informed_training}), and the further into the favorable tail a target is placed, the more the fitted family, and not the data, decides where it falls. The cross-machine evidence adds only that this choice carries no detectable cost to portability, provided the family is one the metric supports.

\subsection*{Reported findings re-derived on other hardware}

The reported conclusions of the fragile configuration were also re-derived on other hardware. The statistics above describe distributions of MSE. The quantities this manuscript reports as findings are different objects: the variance shares of the two ablation ANOVAs, the cross-condition ICC, and the closest-pair misranking probabilities. To test those directly and not by proxy, both ablation grids were re-trained in full on the AMD machine, with $14{,}400$ trials over their $18$ grid cells, at $800$ unique seeds each. They sit within a sweep of $16{,}000$ trials that adds ContextDepNet and BEAST-GB as its two remaining conditions. The analysis was then re-run end to end on that machine's own data. Table~\ref{tab:cross_machine:headline} reports the comparison. The variance shares of that configuration are reproduced to within $0.4$ points: the learning-rate dominance of Ablation~BourginMLP and the interaction dominance of Ablation~SparseMLP, both produced by its divergent cells (Section~\ref{subsec:ablation_tests}), and both residual seed shares. The cross-condition ICCs remain near zero and of the same order. The closest-pair selection, which depends on the ordering of nine cell means separated by thousandths, picks the same pair on both machines in both studies, and the misranking probabilities of that pair agree to within $0.04$. These are the same seeds, and in most SparseMLP cells nearly the same trials, which means that this comparison tests the transfer of the results between machines and not their replication on new seeds. The shares also hold on new seeds, as two disjoint halves of the seeds on the reference machine give $92.04$ and $92.13\%$ for the learning rate of Ablation~BourginMLP, and $45.99$ and $45.95\%$ for the interaction of Ablation~SparseMLP.

\begin{table}[tb]
\centering
\caption{Headline statistics of the two ablations in the fragile configuration, recomputed on other hardware. Variance shares are percentages of the total sum of squares ($\eta^2$). $P(\mathrm{swap}|N{=}1)$ is given under Monte Carlo and under Bootstrap for the closest pair of each grid.}
{\footnotesize
\begin{tabular}{llcc}
\toprule
\textbf{Study} & \textbf{Statistic} & \textbf{Reference} & \textbf{AMD Zen 2} \\
\midrule
Ablation~BourginMLP & learning rate, $\eta^2$ (\%)      & 92.08 & 91.72 \\
Ablation~BourginMLP & $B \times \alpha$, $\eta^2$ (\%)  & 1.72  & 1.74  \\
Ablation~BourginMLP & batch size, $\eta^2$ (\%)         & 0.01  & 0.01  \\
Ablation~BourginMLP & residual (seed), $\eta^2$ (\%)    & 6.18  & 6.54  \\
Ablation~BourginMLP & ICC(3,1) over 9 cells     & 0.040 & 0.037 \\
Ablation~BourginMLP & $P(\mathrm{swap}|N{=}1)$, closest pair, Monte Carlo & 0.482 & 0.516 \\
Ablation~BourginMLP & $P(\mathrm{swap}|N{=}1)$, closest pair, Bootstrap & 0.301 & 0.317 \\
\midrule
Ablation~SparseMLP & $\varepsilon$, $\eta^2$ (\%)       & 31.99 & 32.01 \\
Ablation~SparseMLP & learning rate, $\eta^2$ (\%)       & 20.86 & 20.85 \\
Ablation~SparseMLP & $\varepsilon \times \alpha$, $\eta^2$ (\%) & 45.97 & 45.95 \\
Ablation~SparseMLP & residual (seed), $\eta^2$ (\%)     & 1.17  & 1.19  \\
Ablation~SparseMLP & ICC(3,1) over 9 cells      & 0.019 & 0.025 \\
Ablation~SparseMLP & $P(\mathrm{swap}|N{=}1)$, closest pair, Monte Carlo & 0.477 & 0.477 \\
Ablation~SparseMLP & $P(\mathrm{swap}|N{=}1)$, closest pair, Bootstrap & 0.475 & 0.479 \\
\bottomrule
\end{tabular}}
\label{tab:cross_machine:headline}
\end{table}

Two entries of that comparison deserve to be stated explicitly, because they mark where the agreement stops. The first is the batch-size main effect of Ablation~BourginMLP, the smallest effect in the study. It is the one entry of Table~\ref{tab:cross_machine:headline} whose agreement is an artifact of rounding. Its share of the sum of squares reads $0.01\%$ on both machines, but the underlying sum of squares halves ($50.9$ to $25.5$), its partial $\eta^2$ falls from $0.0023$ to $0.0011$, its $F$ statistic falls from $8.33$ to $3.92$ and its $p$-value rises from $2.4 \times 10^{-4}$ to $2.0 \times 10^{-2}$. It remains significant at the $0.05$ level on both machines, yet an effect whose size halves and whose $p$-value moves two orders of magnitude is not one a conclusion can rely on. This is the same boundary that Table~\ref{tab:cross_machine:floor} draws for $P_{10}$, now on an inferential statistic. Effects comfortably above the noise replicate, effects close to the floor do not, and the effects close to the floor are difficult to separate from the rest in a single-run study.

The second is the closest pair of Ablation~BourginMLP in that configuration, and it is an illustration of why the manuscript recommends distributional statistics. Its two cells, $(B{=}16, \alpha{=}10^{-3})$ and $(B{=}32, \alpha{=}10^{-3})$, exchange places between the two machines. The cell mean favors $B = 16$ on the reference ($0.990$, compared with $1.032$) and $B = 32$ on the AMD machine ($1.017$, compared with $1.063$). That mean-based ordering is not resolvable on either machine, as the paired difference is not significant in either case ($p = 0.16$ and $p = 0.27$, paired $t$ on $800$ shared seeds). All robust statistics computed on the same two columns, in contrast, agree across the two machines and are resolvable. The fraction of seeds on which $B = 16$ beats $B = 32$ is $0.775$ on the reference and $0.779$ on the AMD machine. The Hodges--Lehmann estimate of the paired difference, a median-based location estimate that is little affected by the tail, is $-0.081$ and $-0.080$, with bootstrap intervals that exclude zero on both. The Wilcoxon test identifies the same direction on both, at $p < 10^{-40}$. The heavy upper tail separates the two results. On the AMD machine the ten largest paired differences out of $800$ contribute more than the whole mean gap. A handful of trials in the upper tail is then enough to move the mean across it, while the bulk of the distribution, which the rank and median statistics measure, does not move. An ablation conclusion based on the mean of the closest pair would have been reversed by changing machines, whereas the same conclusion drawn from the rank and median statistics computed here would not.

\section*{CRediT authorship contribution statement}
\textbf{Enrique Heredia-Aguado:} Conceptualization, Data curation, Formal analysis, Investigation, Validation, Methodology, Software, Writing -- original draft, Writing -- review \& editing.
\textbf{Alejandro Rujano:} Conceptualization, Formal analysis, Investigation, Validation, Methodology, Writing -- original draft, Writing -- review \& editing.
\textbf{David Valiente:} Conceptualization, Methodology, Supervision, Writing -- review \& editing.
\textbf{Arturo Gil:} Conceptualization, Methodology, Supervision, Writing -- review \& editing, Funding acquisition, Project administration.
\textbf{Luis Payá:} Conceptualization, Methodology, Writing -- review \& editing, Funding acquisition, Project administration.

\section*{Declaration of competing interest}
The authors declare that they have no known competing financial interests or personal relationships that could have appeared to influence the work reported in this paper.

\section*{Funding}
This research work is part of the projects PID2023-149575OB-I00 and PID2024-158672OA-I00, funded by MICIU/\allowbreak AEI/\allowbreak 10.13039/\allowbreak 501100011033 and by FEDER, UE. It is also part of the project CIPROM/2024/8, funded by Generalitat Valenciana, Conselleria de Educación, Cultura, Universidades y Empleo (program PROMETEO 2025). The funding sources had no involvement in the study design, in the collection, analysis and interpretation of data, in the writing of the report, or in the decision to submit the article for publication.

\section*{Data availability}
The source code, which regenerates the seed pools from their master seeds, is available at \url{https://github.com/enheragu/cpc18-learning-playground}. The code is archived in Zenodo as release v1.1.0 at \url{https://doi.org/10.5281/zenodo.24094132}. The per-trial results of all the experiments, with the inventory of the machines and the CPU fingerprint probes, are deposited in Zenodo at \url{https://doi.org/10.5281/zenodo.23978015}~\citep{heredia2026pertrial_cpc18}. The per-trial metrics can be inspected in the companion MLV Tools application \citep{heredia2026mlv_tools}. The raw CPC18 data are available from the official Zenodo record \citep{plonsky2019cpc18data}, and the BEAST-GB reference implementation from its OSF project \citep{plonsky2025osf}.

\section*{Declaration of generative AI and AI-assisted technologies in the manuscript preparation process}
During the preparation of this work the authors used an AI assistant (Claude, Anthropic) for language editing and stylistic revision of the manuscript, for checking the consistency of the reported figures against the data and code, and for verifying bibliographic metadata. After using this tool, the authors reviewed and edited the content as needed and take full responsibility for the content of the published article.

\end{document}